\documentclass{article}

\PassOptionsToPackage{table}{xcolor}

\usepackage{microtype}
\usepackage{graphicx}
\usepackage{booktabs} 
\usepackage{hyperref}

\makeatletter
\@namedef{ver@algorithmic.sty}{}
\makeatother

\usepackage[preprint]{icml2027}

\usepackage{tikz}
\usepackage{amssymb}
\usepackage{url}
\usepackage{xurl} 
\usepackage{bbm}
\usepackage{comment}
\usepackage{amsmath}
\usepackage{mathtools}
\usepackage{algpseudocode}
\usepackage{paralist}
\usepackage{placeins}
\usepackage{subfigure}
\usepackage{multirow}
\usepackage{arydshln}
\usepackage{wrapfig}
\usepackage{varwidth}

\definecolor{symbcol}{HTML}{2F6FD0}   
\definecolor{weightcol}{HTML}{D9822B} 
\definecolor{dircol}{HTML}{1A9E8A}    
\definecolor{centrecol}{HTML}{B8478A} 
\definecolor{okred}{HTML}{D55E00}     
\definecolor{figMOSAIC}{HTML}{0B7A75}
\definecolor{figMitig}{HTML}{E08E2B}
\definecolor{figPNet}{HTML}{7F889B}

\newcommand{\cub}[3]{{\color{#1}\underbrace{\normalcolor #2}_{#3}}}
\newcommand{\wro}[1]{\textcolor{okred}{#1}}

\usepackage{amsmath,amsfonts,bm}

\newcommand{\digit}[1]{\vcenter{\hbox{\includegraphics[height=10pt]{#1}}}}

\newtheorem{theorem}{Theorem}[section]
\newtheorem{lemma}[theorem]{Lemma}
\newtheorem{proposition}[theorem]{Proposition}
\newtheorem{corollary}[theorem]{Corollary}

\newtheorem{example}{Example}

\newtheorem{definition}[theorem]{Definition}

\definecolor{crimsonred}{rgb}{0.86, 0.08, 0.24} 
\definecolor{darkgreen}{rgb}{0.0, 0.5, 0.0}
\definecolor{chromeyellow}{rgb}{1.0, 0.65, 0.0}

\def\eqref#1{\textup{(\ref{#1})}}

\def\1{\bm{1}}

\DeclareMathOperator{\logsumexp}{logsumexp}

\newcommand{\im}{\mathrm{im}}

\def\rvb{{\mathbf{b}}}
\def\rvc{{\mathbf{c}}}
\def\rvd{{\mathbf{d}}}

\def\rvg{{\mathbf{g}}}

\def\rvm{{\mathbf{m}}}

\def\rvs{{\mathbf{s}}}

\def\rvv{{\mathbf{v}}}
\def\rvw{{\mathbf{w}}}
\def\rvx{{\mathbf{x}}}
\def\rvy{{\mathbf{y}}}
\def\rvz{{\mathbf{z}}}

\def\rmC{{\mathbf{C}}}

\def\rmG{{\mathbf{G}}}

\def\rmI{{\mathbf{I}}}

\def\rmL{{\mathbf{L}}}
\def\rmM{{\mathbf{M}}}

\def\rmS{{\mathbf{S}}}

\def\rmX{{\mathbf{X}}}
\def\rmY{{\mathbf{Y}}}

\DeclareMathAlphabet{\mathsfit}{\encodingdefault}{\sfdefault}{m}{sl}
\SetMathAlphabet{\mathsfit}{bold}{\encodingdefault}{\sfdefault}{bx}{n}

\def\gA{{\mathcal{A}}}
\def\gB{{\mathcal{B}}}
\def\gC{{\mathcal{C}}}
\def\gD{{\mathcal{D}}}
\def\gE{{\mathcal{E}}}

\def\gG{{\mathcal{G}}}
\def\gH{{\mathcal{H}}}

\def\gL{{\mathcal{L}}}
\def\gM{{\mathcal{M}}}
\def\gN{{\mathcal{N}}}
\def\gO{{\mathcal{O}}}

\def\gQ{{\mathcal{Q}}}

\def\gS{{\mathcal{S}}}

\def\gX{{\mathcal{X}}}
\def\gY{{\mathcal{Y}}}

\newcommand{\know}{\textsc{K}}

\DeclareMathOperator*{\argmax}{arg\,max}
\DeclareMathOperator*{\argmin}{arg\,min}

\makeatletter
\def\@opargbegintheorem#1#2#3{\trivlist
  \item[\hskip \labelsep{\bfseries #1\ #2}]{\bfseries (#3)}\ \itshape}
\makeatother
\usetikzlibrary{arrows.meta, positioning}
\definecolor{colLatent}  {RGB}{74, 130,  74}    
\definecolor{colObserved}{RGB}{65, 105,  225}   
\definecolor{colMode}    {RGB}{210, 60,  60}    
\definecolor{colS}       {RGB}{211, 211, 211}   
\colorlet{colArrow}{black}
\hypersetup{
    colorlinks=true,
    citecolor=orange
}

\newcommand{\mosaicpanelfile}{images/mosaic_panel_r.pdf}
\newcommand{\mosaicscale}{1.5} 
\newlength{\mosaicH}
\newlength{\mosaicblock}
\newlength{\mosaicgap}
\newlength{\mosaicraise}
\newcommand{\mosaictitle}[1]{%
  \setlength{\mosaicblock}{\dimexpr\fontcharht\font`M+\baselineskip\relax}%
  \setlength{\mosaicH}{\mosaicscale\mosaicblock}%
  \raisebox{\dimexpr(\fontcharht\font`M-\baselineskip-\mosaicH)/2+\mosaicraise\relax}{\includegraphics[height=\mosaicH]{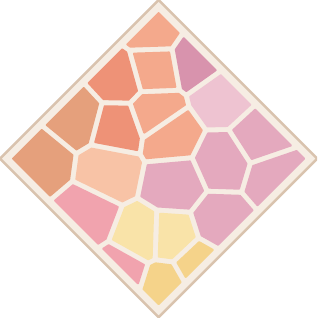}}%
  \hspace{\mosaicgap}%
  \begin{varwidth}[t]{0.75\textwidth}\centering #1\end{varwidth}}

\newcommand{\mosaicicon}{\raisebox{-0.22em}{\includegraphics[height=1.15em]{\mosaicpanelfile}}}

\newcommand\msmall[1]{\mbox{\scriptsize\ensuremath{#1}}}

\icmltitlerunning{MOSAIC: Mode-Aware Prototypical NeuroSymbolic AI for Concept Learning}

\begin{document}

\twocolumn[
  \icmltitle{\texorpdfstring{\mosaictitle{\textbf{MOSAIC}: \textbf{M}ode-Aware Pr\textbf{O}totypical Neuro\textbf{S}ymbolic \textbf{AI} for \textbf{C}oncept Learning}}{MOSAIC: Mode-Aware Prototypical NeuroSymbolic AI for Concept Learning}}

  \begin{icmlauthorlist}
    \icmlauthor{Luca Andolfi}{imp}
    \icmlauthor{Lol\'ezio Viora Marquet}{imp}
    \icmlauthor{Eleonora Giunchiglia}{imp}
  \end{icmlauthorlist}

  \icmlaffiliation{imp}{Department of Electrical and Electronic Engineering, Imperial College London, London, UK}

  \icmlcorrespondingauthor{Luca Andolfi}{l.andolfi24@imperial.ac.uk}
  \icmlcorrespondingauthor{Lol\'ezio Viora Marquet}{lolezio.viora-marquet22@imperial.ac.uk}
  \icmlcorrespondingauthor{Eleonora Giunchiglia}{e.giunchiglia@imperial.ac.uk}

  \icmlkeywords{NeuroSymbolic AI, Reasoning Shortcuts, Prototypical Networks, Disentanglement, Identifiability, Concept Learning}

  \vskip 0.3in
]

\printAffiliationsAndNotice{}  

\begin{abstract}
NeuroSymbolic (NeSy) predictors need disentangled concepts to generalise robustly, yet under knowledge supervision alone they are prone to reasoning shortcuts (RSs): concept mappings that satisfy the knowledge with unintended semantics. Prototypical NeSy predictors mitigate RSs with minimal concept annotations, but ground each concept with a single prototype, which is limiting when a concept has several realisations, or \emph{modes}, unknown a priori. We formalise a NeSy data-generation process with multiple latent modes per concept and propose \textbf{M}ode-Aware Pr\textbf{O}totypical Neuro\textbf{S}ymbolic \textbf{AI} for \textbf{C}oncept Learning (\textbf{MOSAIC}), which discovers anonymous modes from concept-level annotations alone using infinite mixtures and couples them with \emph{any} NeSy reasoner. We derive its embedding update and prove that optimal mode-aware predictors ground the concepts and recover their modes up to a permutation, that query-to-prototype distances identify these predictors up to Euclidean transformations, and that mode-blind predictors instead remain mode-entangled even under full concept supervision. Empirically, MOSAIC improves concept grounding over existing RS mitigation strategies on the new \texttt{Omniglot-EvenOdd} benchmark and on the real-world, high-stakes autonomous driving \texttt{BDD-OIA} task.
\end{abstract}

\vspace{-0.6cm}
\section{Introduction}\label{sec:introduction}
Learning disentangled representations that separate the underlying factors of variation in the data is a long-standing goal of representation learning~\citep{DBLP:journals/corr/abs-1812-02230, DBLP:journals/pami/WangCTWZ24}. It is especially important when learning NeuroSymbolic (NeSy)~\citep{third_wave, raedt_survey} \emph{concepts}, namely predicates extracted through neural networks from sub-symbolic inputs, that symbolic reasoners use to infer downstream labels. Indeed, guaranteeing the reasoner can work with disentangled factors is paramount to deploy models with better interpretability, compliance with prior knowledge and robust generalisation~\citep{giunchiglia2023manifesto}. 
\begin{figure}[t]
    \centering
    \subfigure{\includegraphics[width=0.47\linewidth,trim={2.5cm 1.0cm 1.0cm 0.0cm},clip]{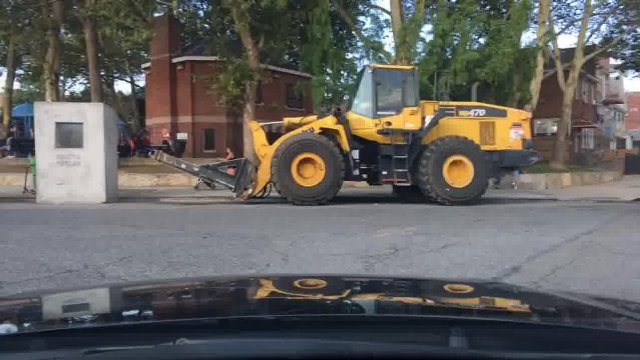}}
    \subfigure{\includegraphics[width=0.47\linewidth,trim={2.5cm 1.0cm 0.77cm 1.58cm},clip]{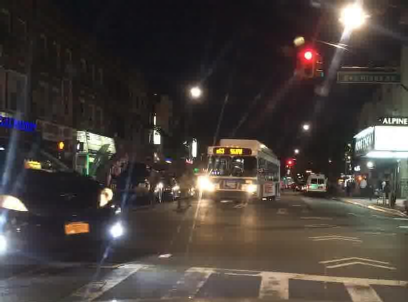}}  
    \caption{\textit{``Obstacle:other''} examples in \texttt{BDD-OIA}.\label{fig:BDDOIA-obstacles}}
\end{figure}
However, training under the distant knowledge supervision comes with the perils of reasoning shortcuts (RSs)~\citep{rs_overview}: a model acquires unintended input-to-concept mappings vacuously satisfying the knowledge constraints, while failing to learn the intended meaning of the concepts, often by  collapsing their representations, i.e., \emph{entangling} them. Classical mitigation strategies~\citep{not-all-neuro-symbolic-concepts} are generally expensive, as they require dense annotations for the concepts or an additional reconstruction network supervising them. Conversely, prototypical NeSy predictors~\citep{r4rr} use a small annotated support set to mitigate RSs by grounding each concept into a learned \emph{prototype}, namely an anchor computed as the mean of the embeddings associated to each concept support datapoint. Nevertheless, these models cluster concept representations around a single prototype and, when a concept has several, heterogeneous realisations unknown a priori (\emph{modes}), this assumption is limiting. A single prototype averages the modes away, (i) hindering their disentanglement and (ii) causing a degradation of the overall concepts accuracy. We call this failure \emph{mode-entanglement}: Examples~\ref{ex:lesion-count} and~\ref{ex:lesion-count-contd} show the harms of (i) emerge when modes hide clinically meaningful subclasses for which no annotation is available — known as hidden stratification~\citep{DBLP:conf/chil/Oakden-RaynerDC20, no_subclass_george}. As for (ii), we show how latent modes modeling over the autonomous driving dataset \texttt{BDD-OIA} (cf. Figure~\ref{fig:BDDOIA-obstacles} on different modes for the \textit{Obstacle:other} class) improves the overall grounding of the concept, while deep encoders do not generalise under minimal supervision.

In this paper we tackle the problem of learning all the underlying discrete factors of variation for each NeSy concept in the challenging training setting where modes are completely unsupervised and the knowledge admits RSs. Following~\citep{DBLP:conf/icml/LocatelloBLRGSB19}, proving that unsupervised disentanglement is impossible without inductive biases on both models and data, we provide such biases resp. through the data generation process we introduce in Section~\ref{sec:statement} and our approach \textbf{M}ode-Aware Pr\textbf{O}totypical Neuro\textbf{S}ymbolic \textbf{AI} for \textbf{C}oncept Learning (\textbf{MOSAIC}) to learn it. We adopt the lens of identifiability theory along two complementary axes: at the \emph{modes-level}, to identify disentangled factors of variations up to a known class of harmless transformations~\citep{DBLP:journals/patterns/HyvarinenKM23}; at the \emph{model-level}, to pin down the class of predictors provably learning their representation, assuming we can only observe Euclidean distances between prototypes and datapoints. Our contributions are:
\textbf{(a) Formalisation.} Previous work on NeSy concept learning~\citep{not-all-neuro-symbolic-concepts, on-learning-latent, NEURIPS2025_fcdccd41, DBLP:conf/kr/TakemuraIN26} only targeted the named concepts relevant for reasoning: to the best of our knowledge, we are the first to study the disentanglement of the latent structure beneath the intermediate NeSy concepts (Section~\ref{sec:statement});
\textbf{(b) Method.} Our solution, MOSAIC, builds on~\citet{imp} to automatically disentangle anonymous latent modes from a handful of concept-level annotations, and couples them with any NeSy reasoning layer in a principled integration (Section~\ref{sec:mode-aware-protonesy}, Theorem~\ref{thm:embedding-update});
\textbf{(c) Modes identifiability.} We establish the conditions under which an optimal prototypical predictor attains the intended semantics, i.e., it avoids RSs and disentangles the modes up to a permutation thereof (Definition~\ref{def:intended-semantics}). We also show that mode-blind predictors are always mode-entangled, even under full concept supervision and this failure mode leaves no trace in concept or task metrics (Section~\ref{sec:identifiability}, Theorem~\ref{thm:intended-semantics}, Corollary~\ref{cor:unidentifiability});
 \textbf{(d) Model identifiability.} Query-to-centroid distances identify prototypical NeSy predictors up to Euclidean transformations: every model in this class learns the same concepts, and modes up to their permutation (Theorem~\ref{thm:ident}, Lemma~\ref{lemma:detopt});
 \textbf{(e) Benchmark and experiments.} We introduce \texttt{Omniglot-EvenOdd} and show that MOSAIC substantially improves concept accuracy over existing mitigation strategies there and on \texttt{BDD-OIA} (Section~\ref{sec:experiments}).
\section{Problem Statement}\label{sec:statement}
%
\textbf{Notation.} We denote scalar constants in lower-case $x$, 
random variables (RVs) $X$ in upper case, their support \texttt{supp}($X$), 
and ordered sets of constants $\rvx$ and RVs $\rmX$ in bold typeface. 
We also will denote the set $[1, \ldots n]$ as $[n]$ and the {\sl prior knowledge} as $\know$.


\begin{wrapfigure}[15]{r}{0.5\columnwidth}
\vspace{-12pt}
\centering
\begin{tikzpicture}[scale=0.72, transform shape,
  > = {Stealth[length=6pt, width=4.5pt]},
  thick,
  my_style/.style         = {circle, draw=black, fill=colS,
                     minimum size=0.95cm, font=\large\bfseries\color{black}},
  latent/.style   = {circle, draw=black, fill=colLatent,
                     minimum size=0.95cm, font=\large\bfseries\color{white}},
  observed/.style = {circle, draw=black, fill=colObserved,
                     minimum size=0.95cm, font=\large\bfseries\color{white}},
  mode/.style     = {circle, draw=black, fill=colMode,
                     minimum size=0.95cm, font=\large\bfseries\color{white}},
  predmode/.style = {circle, draw=colMode, fill=white,
                     minimum size=0.95cm,
                     font=\large\bfseries\color{colMode}},
  predlabel/.style = {circle, draw=colObserved, fill=white,
                     minimum size=0.95cm,
                     font=\large\bfseries\color{colObserved}},
  classvar/.style = {circle, draw=colLatent, fill=white,
                     minimum size=0.95cm,
                     font=\large\bfseries\color{colLatent}},
]
%
\node[my_style]   (S) at (1.8,  0)   {$\mathbf{S}$};
\node[latent]   (G) at (3.5,  0)   {$\mathbf{G}$};

\node[observed] (X) at (0.3,   -2.0) {$\mathbf{X}$};
\node[mode]     (M) at (2.0, -2.0) {$\mathbf{M}$};
\node[predlabel] (Y) at (3.5, -2.0) {$\mathbf{Y}$};

\node[predmode] (L) at (2.0, -3.8) {$\mathbf{L}$};  
\node[classvar] (C) at (3.5, -3.8) {$\mathbf{C}$};  

\draw[->, colArrow] (S) -- (X);
\draw[->, colArrow] (G) -- (M);
\draw[->, colArrow] (G) -- (Y);
\draw[->, colArrow] (M) -- (X);

\draw[->, dashed, colArrow] (C) -- (Y);

\draw[->, dashed, colArrow] (X) -- (L);
\draw[->, dashed, colArrow] (L) -- (C);
\end{tikzpicture}
\vspace{-4pt}
\caption{
 Mode-aware Data Generation Process. 
 Filled nodes and solid arrows denote ground-truth variables and dependencies; empty nodes and dashed arrows denote their predicted counterparts.
Colors indicate: \textcolor{colLatent}{concepts}, \textcolor{colMode}{modes}, \textcolor{colObserved}{observed data}.}
\label{fig:data_generation}
\vspace{-10pt}
\end{wrapfigure}
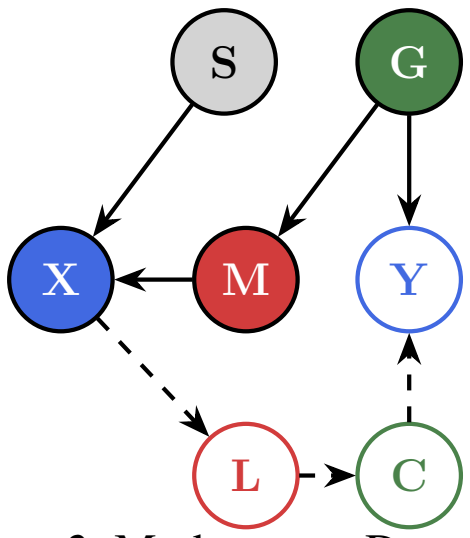
\textbf{Setting.} We extend the underlying ground-truth data generation process 
$p^*(\rmX, \rmY; \know)$ from \citet{marconato2023_concept_reharsal, not-all-neuro-symbolic-concepts} by introducing latent modes underlying each concept, as illustrated in Figure~\ref{fig:data_generation}:
(i) \textcolor{colObserved}{$\rmX$} is the ordered set of RVs with domain $\gX$, representing the \emph{input} data \emph{observed} in the learning problem;
(ii) \textcolor{colObserved}{$\rmY$} is the ordered set of $r$ discrete RVs with domain $\gY$, representing the \emph{observed} ground truth labels for \textcolor{colObserved}{$\rmX$} to be predicted;
(iii) $\rmS$ is a finite ordered set of RVs influencing the style of the observed data \textcolor{colObserved}{$\rmX$} but not their ground truth labels; 
(iv) \textcolor{colLatent}{$\rmG$} is the ordered set of $k$ \emph{unobserved} discrete RVs ranging in $\gG = [h_1]\times \ldots \times [h_k]$, determining the ground truth concept labels; 
(v) \textcolor{colMode}{$\rmM$} is the ordered set of $k$ \emph{unobserved} discrete RVs ranging in $\gM = [m_1]\times \ldots \times [m_k]$, called the \emph{modes} which specify latent fine-grained classes underlying the coarse-grained concepts $\rmG$~\citep{no_subclass_george, flamingo, fine_grained_nlp}. Together with the style $\rmS$, they generate the observed data $\textcolor{colObserved}{\rmX}$ and the concepts influence $\textcolor{colObserved}{\rmX}$ solely through \textcolor{colMode}{$\rmM$} (i.e., $\textcolor{colObserved}{\rmX} \bot \textcolor{colLatent}{\rmG} \mid ( \textcolor{colMode}{\rmM}, \rmS)$).
We assume the data generation process defines a taxonomy, given by a known deterministic surjection $\tau: \gM \rightarrow \gG$, which maps each mode vector \(\rvm=(\mu_1,\ldots,\mu_k)\) to its concept vector 
$\tau(\rvm) = (\tau_1(\mu_1),\dots,\tau_k(\mu_k)) = \rvg$, 
where \(\tau_i:[m_i]\rightarrow[h_i]\) maps the \(i\)-th mode to its corresponding concept. 
Given $c \in [h_i]$, we call the set $\tau^{-1}(c)$ the \textit{mode-lift} of $c$.
Without prior information, modes remain \emph{anonymous} latent variables of the data generation process~\citep{pmlr-v108-khemakhem20a, NEURIPS2020_962e56a8, NEURIPS2025_fcdccd41}, 
recovered up to permutation within each mode-lift $\tau^{-1}(\mathbf{c})$. Following \citet{not-all-neuro-symbolic-concepts}, we assume \emph{deterministic knowledge} [\textbf{A1}] and \emph{extrapolability} [\textbf{A2}], specialised at the modes-level. [\textbf{A1}] considers a deterministic mapping $\beta_\know: \mathcal{G} \to \mathcal{Y}$ inducing $p^\star(\mathbf{Y \mid G; \know}) = \mathbbm{1}(\mathbf{Y} = \beta_\know(\mathbf{G}))$. The joint distribution for the mode-aware data generation process can then be written as
$p^\star(\mathbf{X},\mathbf{Y},\mathbf{G},\mathbf{M},\mathbf{S} \mid \know) = p^\star(\mathbf{X} \mid \mathbf{M},\mathbf{S}) \cdot p^\star(\mathbf{S}) \cdot
p^\star(\mathbf{G}) \cdot p^\star(\mathbf{M} \mid \mathbf{G}) \cdot \mathbbm{1}(\mathbf{Y} = \beta_\know(\mathbf{G}))$.
Conversely, [\textbf{A2}] induces the distribution 
$p^*(\rmX \mid \rmG, \rmM, \rmS) = p^*(\rmX \mid \rmM, \rmS) = \delta \{\rmX = \phi_{\tau}(\rvm, \rvs) \}$ 
through a map $\phi_{\tau} \colon (\rvm,\rvs) \mapsto \rvx$, where $\phi_\tau$ is invertible, and smooth over $\rvs$.
For each mode $\rvm$ whose support is connected, smoothness implies that the set of inputs it generates, $\gX_{m} = \{ \phi_\tau(\rvm, \rvs)\mid \rvs\in\mathrm{supp}(\rmS) \}$ 
is connected. By invertibility $\gX_{m} \cap \gX_{m^{'}} = \emptyset $ for $\rvm \neq \rvm^{\prime}$.  
Hence $\rmS$ captures continuous changes within a fine-grained category, whereas $\rmM$ encodes discrete factors of variation that cannot be reproduced by changes in style~\citep{DBLP:conf/nips/KugelgenSGBSBL21}. Notice [\textbf{A1}], [\textbf{A2}] and $\tau$ are inductive biases over the data and that whenever $|\tau^{-1}(c)| = 1, \forall c \in [h_i]$ and $i \in [k]$, we recover the single mode generation process from~\citet{marconato2023_concept_reharsal, not-all-neuro-symbolic-concepts}. Indeed, $\tau$ becomes a bijection identifying \textcolor{colLatent}{$\rmG$} from \textcolor{colMode}{$\rmM$} and the predicted pathway $\textcolor{colObserved}{\rmX} \rightarrow \textcolor{colMode}{\rmL} \rightarrow \textcolor{colLatent}{\rmC}$ collapses to $\textcolor{colObserved}{\rmX} \rightarrow \textcolor{colLatent}{\rmC}$ as in the single mode setting.
We call a {\sl NeSy predictor} a model that infers the labels \textcolor{colObserved}{$\rmY$} by reasoning over the knowledge $\know$ and a set of $k$ discrete concepts \textcolor{colLatent}{$\rmC$}, derived from a set of $k$ discrete latent concepts \textcolor{colMode}{$\rmL$} predicted from the input \textcolor{colObserved}{$\rmX$}. We assume $\know$ is known, $(\rvg, \rvy) \nvDash \know$ entails $p^*(\rvy \mid \rvg ; \know) = 0$ and \textcolor{colLatent}{$\rmC$}, \textcolor{colMode}{$\rmL$} take values in $\gC = \gG$ and $\gL = \gM$ respectively.
\begin{example}\label{ex:lesion-count}(Skin-lesion diagnosis) 
Consider dermoscopic images whose concepts are lesion lineages, e.g.,\ melanocytic ($\mathsf{MC}$), vascular ($\mathsf{VS}$), keratinocytic ($\mathsf{KC}$), and 
modes the diagnoses underlying them, e.g.,\ $\tau^{-1}(\mathsf{MC}) = \{\mathrm{nv}, \mathrm{mel}\}$ groups resp. benign naevi and melanomas and $\tau^{-1}(\mathsf{KC}) = \{\mathrm{bkl}, \mathrm{bcc}\}$ benign keratoses and basal cell carcinomas.
For a pair $\rvx = (\digit{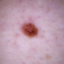}, \digit{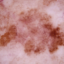})$ from the same patient, $\rvm = (\mathrm{nv}, \mathrm{mel})$ and $\rvg = (\tau(\mathrm{nv}) \tau(\mathrm{mel})) = (\mathsf{MC}, \mathsf{MC})$ 
determines the final label $\rvy = 2$, with $\know = (Y = \mathbb{I}[G_1 = \mathsf{MC}] + \mathbb{I}[G_2 = \mathsf{MC}])$, i.e., the lesion count prior used in melanoma risk assessment~\citep{naevus-count}. Variations such as skin tone are modeled as style $\rvs$, while the diagnosis determines the mode: changing $\rvs$ for a naevus gives other naevi, never a melanoma. A model representing both lesions $\mathrm{nv}$ and $\mathrm{mel}$ as $\mathsf{MC}$ in one mode makes an error invisible through $\rvg$,$\rvy$. Yet it confounds a lesion requiring no intervention with another that does.
\footnote{Diagnoses are illustrative: modes are determined by the data-generating process, and need not be human-interpretable, or known a priori (e.g., diagnoses require histopathological confirmation).}
\end{example}
In Example~\ref{ex:lesion-count} mode labels are expensive to obtain, as they require specialised medical investigation.
Our goal is to learn the parameters $\theta$ of a NeSy predictor attaining the intended semantics of the data.
\begin{definition}[Intended Semantics]\label{def:intended-semantics}
    Let $p_\theta$ be a NeSy predictor attaining maximal log-likelihood $\ell$ on a training dataset $\gD = \{(\rvx_i,\rvy_i)\}_{i=1}^n$, that is $\ell(p_\theta,\gD,\know) = \max_{\theta' \in \Theta} \ell(p_{\theta'},\gD,\know)$. We say that $p_\theta$ learns the intended semantics of the data generation process in Figure~\ref{fig:data_generation} if it is concept-grounded and mode-disentangled, namely if $p_\theta(\mathbf{C} \mid \mathbf{X}) = p^{\star}(\mathbf{G} \mid \mathbf{X})$ and 
    $p_\theta(\rmL\mid\rmX) = p^\star(\varrho(\rmM)\mid\rmX)$ resp., where \(\varrho=(\varrho_1,\ldots,\varrho_k)\)
    and \(\varrho_i\) is a permutation of \([m_i]\) such that $\tau_i\circ\varrho_i=\tau_i$.
\end{definition}
As in~\citet{not-all-neuro-symbolic-concepts}, $p_\theta(\mathbf{C} \mid \mathbf{X}) \neq p^{\star}(\mathbf{G} \mid \mathbf{X})$ implies the predictor is affected by a \emph{reasoning shortcut} (RS). At the concept level, Definition~\ref{def:intended-semantics} specialises~\citet[Definition 3.3]{NEURIPS2025_fcdccd41} to the case of a given $\know$, for which concepts cannot be renamed and need to be recovered exactly. Conversely, we extend intended semantics at the level of the latent modes $\rmM$ for which it suffices to achieve disentanglement, up to the unavoidable permutation indeterminacy~\citep{id_parameters}. This ambiguity class is harmless, as neither concept supervision nor $\know$ refers to them. In other words, disentanglement is a necessary and sufficient condition for intended semantics at the mode-level, but only necessary at the concept level. When there is no family of modes permutation $\varrho$ for which 
$p_\theta(\rmL\mid\rmX) = p^\star(\varrho(\rmM)\mid\rmX)$, we say that 
$p_{\theta}$ is \emph{mode-entangled} (MEnt). Example~\ref{ex:lesion-count-contd} contrasts models affected by RS and MEnt: in both cases the intended semantics is not recovered.
\begin{example}(Ex.~\ref{ex:lesion-count} Cont'd.)\label{ex:lesion-count-contd} Assume $\gD$ contains lesion pairs with modes in
$\{(\mathrm{nv}, \mathrm{mel}),\allowbreak (\mathrm{nv}, \mathrm{nv}),\allowbreak (\mathrm{bcc}, \mathrm{vasc}),\allowbreak (\mathrm{bkl}, \mathrm{vasc})\}$, so $\rvg = (\mathsf{MC}, \mathsf{MC})$ and $\rvg' = (\mathsf{KC}, \mathsf{VS})$ are the only concepts in $\gD$. Below, subscripts give the ground truth and wrong predictions are in \wro{red}. A NeSy predictor $p_\theta$ is affected by a RS if it swaps $\mathsf{KC}$ and $\mathsf{VS}$, i.e.,
$p_\theta((\wro{\mathsf{VS}}, \wro{\mathsf{KC}}) \mid \digit{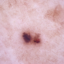}_{\mathsf{KC}}, \digit{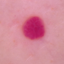}_{\mathsf{VS}}) \approx p_\theta((\wro{\mathsf{KC}}, \wro{\mathsf{VS}}) \mid  \digit{images/dermamnist/vasc_449.png}_{\mathsf{VS}},
\digit{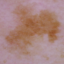}_{\mathsf{KC}}) \approx 1$, which preserves $Y = 0$ under $\know$, as only $(\mathsf{MC}, \mathsf{MC})$ yields $Y = 2$; $p_{\theta'}$ is MEnt if $p_{\theta'}((\mathrm{nv}, \wro{\mathrm{nv}}) \mid \digit{images/dermamnist/nv_4.png}_{\mathrm{nv}}, \digit{images/dermamnist/mel_32.png}_{\mathrm{mel}}) \approx p_{\theta'}((\mathrm{nv}, \mathrm{nv}) \mid \digit{images/dermamnist/nv_4.png}_{\mathrm{nv}}, \digit{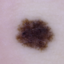}_{\mathrm{nv}}) \approx 1$: $\rmC$ and $Y$ are correct, but the mode mapping is non-injective and no permutation between a melanoma and a naevus can make them distinguishable.
\end{example}
\section{\mosaicicon\, MOSAIC}\label{sec:mode-aware-protonesy}

\textbf{Mode-blind Setting.} Given a finite dataset $\gD$, prototypical NeSy predictors~\citep{r4rr} use, for each $i \in [k]$, a \emph{prototype extractor} $f^i_\mathbf{\theta}: \mathbb{R}^{d} \to \mathbb{R}^{\eta_i}$ to form the prototype of each concept $c$ as the mean of its labelled \emph{support} datapoints:
\begin{equation}\label{eq:init-clusters}
\begin{split}
    \rvc_c &= \frac{1}{|\hat{\gS}_c|} \sum_{\rvx \in \hat{\gS}_c}{f^i_{\theta}(\rvx)}, \text{\quad for } i \in [k],\\
    &\text{given } \hat{\gS_c} \subset \gS_c = \{\rvx \mid (\rvx, \rvv, \rvy) \in \gD, c \in \rvv \},
\end{split}
\end{equation}
where $\rvv$ is (a partially specified) vector of concept-level labels for $\rvx$.
A predictor is \emph{mode-aware} if it associates a distinct prototype with each mode, and \emph{mode-blind} if it associates a single prototype with each concept, as in Eq.(\ref{eq:init-clusters}) (Appendix~\ref{app:mode-blind-setting}).

\textbf{MOSAIC.} To lift mode-blind prototypical predictors to the mode-aware data generation process, MOSAIC employs infinite mixtures, following the approach in~\citet{imp}. Supports are first clustered by the mode-blind initialisation in~Eq.(\ref{eq:init-clusters}) and new centroids representing the modes are dynamically discovered from the data: for each support point $\rvx$, the minimum distance of $\rvz_i=f_{\theta}^{i}(\rvx)$ to all clusters for the same class $c$ is computed and, whenever it exceeds a threshold $\lambda$, a new cluster is generated whose mean is $\rvz_i$. Thus, MOSAIC requires no annotations for the modes. Under squared Euclidean distance, the prototype for mode $\mu$ can be seen as the mean $\rvc_\mu$ of a Gaussian mixture with isotropic covariance \(\sigma_i^2\mathbf I\); hence, the mode-conditional likelihood is $p_\theta(\rvz_i \mid L_i = \mu) = \gN(\rvz_i \mid \rvc_\mu, \sigma_i^2 \rmI)$. 
As in~\citet{imp}, we compute the threshold $\lambda$ as:
\begin{equation}\label{eq:lambda}
\resizebox{0.9\linewidth}{!}{$\displaystyle
-2\sigma_{i}^2 \log\upsilon + \eta_i\,\sigma_{i}^2\log\!\Big(1+\frac{\rho}{\sigma_{i}^2}\Big) = 2\sigma_{i}^2\log\!\Big(\frac{(1+\rho/\sigma_{i}^2)^{\eta_i/2}}{\upsilon}\Big),$}
\end{equation}
where $\upsilon$ is the concentration parameter for the Chinese restaurant process (CRP)~\citep{aldous1985exchangeability} and $\rho$ the variance of the base distribution from which clusters are drawn in the CRP.
Given the prior $\pi_\mu$ for each centroid, MOSAIC produces a distribution over the modes based on the softmax over distances between $\rvz_i$ and mode centroids (sums always range over the discovered modes):
\begin{equation}\label{eq:implicit-distribution}
    \resizebox{.9\linewidth}{!}{$p_\theta(L_i = \mu \in [m_i] \mid \rvx) = \dfrac{\pi_\mu \exp(-||\rvz_i - \rvc_\mu||^2_2/2 \sigma_i^2)}{\sum_{\mu^{\prime} \in [m_i]} \pi_{\mu^{\prime}} \exp(-||\rvz_i - \rvc_{\mu^{\prime}}||^2_2/2 \sigma_i^2)}$}
\end{equation}
From the per-mode soft assignments in~Eq.(\ref{eq:implicit-distribution}) the concept distribution is obtained through $\tau_i$ as: 
\begin{equation}\label{eq:explicit-distribution}
    \resizebox{.9\linewidth}{!}{$p_\theta(C_i = c \in [h_i] \mid \rvx) = \dfrac{\sum_{\mu \in \tau_i^{-1}(c)} \pi_\mu \exp(-||\rvz_i - \rvc_\mu||^2_2/2 \sigma_i^2)}{\sum_{\mu^{\prime} \in [m_i]} \pi_{\mu^{\prime}} \exp(-||\rvz_i - \rvc_{\mu^{\prime}}||^2_2/2 \sigma_i^2)}$}
\end{equation}
Differently from~\citet{imp}, the concept distribution MOSAIC hands to the inference layer is not the softmax over distances to the \emph{closest} centroid cluster in each class, but rather a soft marginalization over the possible mode-lifts of
$c$ wrt $\tau_i$. 
Given $i \in [k]$ and $c \in [h_i]$, by setting $\pi_{\mu \in \tau^{-1}(c)} = \frac{1}{h_i |\tau^{-1}(c)|}$ and taking the logarithms we can equivalently express 
$\log p_\theta(C_i = c \in [h_i] \mid \rvx)$ as:
\begin{equation}\label{eq:explicit-distribution-logsumexp}
    \logsumexp_{\mu \in \tau_i^{-1}(c)}(-||\rvz_i - \rvc_\mu||^2_2/2 \sigma_i^2) - \log Z_{c}^i - b
\end{equation}
where $Z_{c}^{i} = |\tau^{-1}(c)|$ and $b$ denotes the constant across $c$ expressing the shared log-denominator. 
The complete derivation of~Eq.(\ref{eq:implicit-distribution}, \ref{eq:explicit-distribution}, \ref{eq:explicit-distribution-logsumexp}) is reported in Appendix~\ref{app:concept-distro}. Figure~\ref{fig:mosaic-vs-pnet} compares the concept decision boundaries in \texttt{Omniglot-EvenOdd} for mode-blind and aware prototypical predictors.
Following~\citep{r4rr}, prototype extractors in MOSAIC are trained to (i) correctly classify annotated query points in so-called \emph{episodes} and (ii) make predictions compliant with the constraints for all $\rvx \in \gD$ (cf. Algorithm~\ref{alg:mosaic-training}). 

\begin{theorem}[MOSAIC Embedding Update]\label{thm:embedding-update}
Let $\gG = [h_1]\!\times\!\ldots\!\times\![h_k]$ and $\gM = [m_1]\!\times\!\ldots\!\times\![m_k]$ be the sets of concepts and modes
related through the surjection $\tau: \gM \rightarrow \gG$. Consider a mode-aware prototypical NeSy predictor with output $\hat\rvy$ trained using $\gL^{\text{\rm{NeSy}}}(\hat{\rvy}, \know)$ encoding the satisfaction of knowledge \(\know\) by \(\hat{\rvy}\).
For every $i \in [k]$ the gradient of the loss calculated wrt. the embedding $\rvz_i$ is:
\begin{gather*}
\resizebox{\linewidth}{!}{$\displaystyle
\nabla_{\mathbf z_i}
\mathcal L^{\mathrm{NeSy}}(\hat{\rvy}, \know)
=
\frac{1}{\sigma_i^2}
\sum_{c\in[h_i]}
\cub{symbcol}{
  \frac{\partial \mathcal L^{\mathrm{NeSy}}}{\partial \hat y_{c}}
}{\substack{\text{symbolic}\\\text{signal}}}
\sum_{\mu\in\tau_i^{-1}(c)}
\cub{weightcol}{\hat y_\mu}{\substack{\text{mode}\\\text{weight}}}
\,
\cub{dircol}{(\mathbf c_\mu-\bar{\mathbf c}_i)}{\substack{\text{mode-specific}\\\text{direction}}},$}
\\
\bar{\mathbf c}_i
=
\cub{centrecol}{\sum_{\mu'\in[m_i]} \hat y_{\mu'}\mathbf c_{\mu'}}{\text{mode-aware belief centre}}
\end{gather*}
where $\hat{y}_\mu = p_{\theta}(L_i = \mu \mid \rvz_i)$ is the softmax over the distances and $\hat y_{c} = \sum_{\mu\in\tau_i^{-1}(c)} \hat y_\mu$. 
\end{theorem}
Proof in Appendix~\ref{app:embedding-update}. Theorem~\ref{thm:embedding-update} shows how concept-level supervision produces mode disentanglement. Indeed,
even though the supervision is provided at the concept level, the resulting gradient induces mode-specific embedding updates: the mode-aware belief centre (MBC) $\bar{\mathbf c}_i = \mathbb{E}_{\mu' \sim p_\theta(L_i \mid \rvz_i)}[\rvc_{\mu'}]$ is the expected prototype under the predictor's posterior over modes, and the concept-level symbolic signal is distributed across its modes according to the model's confidence \(\hat y_\mu\) in each mode. Every contribution is directed by the displacement of the corresponding prototype from the MBC $\bar{\mathbf c}_i$.

\section{Concepts, Modes and Prototypical Predictors Identifiability}\label{sec:identifiability}
We now study which concept and mode assignments can be recovered from the available supervision. We show that the latent modes are identifiable, up to a permutation within each explicit concept, without ever being annotated: explicit-concept annotations covering each mode suffice, provided the predictor is mode-aware. This guarantee comes in two parts: first, it extends to every predictor whose prototype extractor agrees with the optimal one up to a Euclidean transformation (Theorem~\ref{thm:intended-semantics}). Second, this class is exactly what the query-to-centroid distances can resolve: under mild spanning conditions, two extractors induce the same distances to the support centroids if and only if they are equivalent up to a Euclidean transformation (Theorem~\ref{thm:ident}). Hence, the concept and mode guarantees depend on the extractor only through these distances.
%
%
For the rest of this section, we work under \emph{modes clusterability} [\textbf{A3}]: for every $i \in [k]$ all datapoints generated from a given mode \(\mu_i\) share the same nearest prototype, and every prototype is nearest to datapoints from at least one mode. Distinct modes may nevertheless share the same prototype.
Equivalently,
\begin{equation}
  \mathbf{x} \mapsto \argmin_{j} \big\| f^i_\theta(\mathbf{x}) - \mathbf{c}_j \big\|_2^2
\end{equation}
depends on $\rvx = \phi_\tau(\rvm,\rvs)$ only through $\mu_i$. In the deterministic limit $\sigma_i \rightarrow 0$, $p_{\theta}(L_i \mid \rvx)$ concentrates on the index of the nearest
prototype. We write $\gamma_i:[m_i]\to[m_i]$ for the resulting mapping,
where $\gamma_i(\mu_i)=j$ whenever $\rvc_j$ is nearest to datapoints
generated from mode $\mu_i$. 
[\textbf{A3}] asks only that all inputs of a mode share a nearest prototype, and lets distinct modes share one ($\gamma_i$ need not be injective). It is strictly weaker than the concept-level clusterability of~\citet{r4rr}, and it can be checked empirically through mode purity (see Section~\ref{sec:experiments}).
\begin{proposition}[Number of Deterministic Optima]\label{prop:number-deterministic-optima} 
Consider a mode-aware NeSy predictor inducing $p_\theta(\rmY \mid \rmX, \know)$. Let
$\gG = [h_1]\!\times\!\ldots\!\times\![h_k]$, $\gM = [m_1]\!\times\!\ldots\!\times\![m_k]$
and $\gD$ be a dataset realising every $\rvm \in \texttt{supp}(\rmM)$. Under \textbf{[A1,2,3]} the number of deterministic optima for $p_\theta(\rmL \mid \rmX)$ is:
\begin{equation*}
\resizebox{\linewidth}{!}{$\begin{aligned}
&\sum_{\gamma \in \Gamma} \mathbbm{1}\Big(
  \bigwedge_{\substack{\rvm \in\\ \texttt{supp}(\rmM)}} \Big[
    \Big( \bigwedge_{i \in [k]} \big( \mu_i \in \gS^{\mathrm{sup}}_i \Rightarrow
      \tau_i(\gamma_i(\mu_i)) = \tau_i(\mu_i) \big) \Big) \\
&\qquad\qquad \wedge\
    \big( (\beta_\know \circ \tau \circ \gamma)(\rvm)    = (\beta_\know \circ \tau)(\rvm) \big) \Big] \Big),
\end{aligned}$}
\end{equation*}
where $\gS^{\mathrm{sup}}_i $
denotes the set of modes occurring in at least one concept-annotated datapoint in $\gD$ and $\Gamma \subseteq \prod_{i \in [k]} \{ \gamma_i : [m_i] \to [m_i] \}$ is the set of coordinate-wise assignments induced by the deterministic 
distributions $p_{\theta}(\rmL\mid\rmX)$ the predictor can express, acting as $\gamma(\rvm) = (\gamma_1(\mu_1), \ldots, \gamma_k(\mu_k))$.
\end{proposition}
Proof in Appendix~\ref{app:detopt}. Proposition~\ref{prop:number-deterministic-optima} shows that one concept-level label per mode suffices for concept identifiability, with no mode label ever given.
If $|\tau_i^{-1}(c)|=1$, for all $i\in[k]$ and $c\in[h_i]$, $\tau_i$ is a bijection and hence mode and concept-level clusterability coincide.
Setting $\alpha_i = \tau_i \circ \gamma_i \circ \tau_i^{-1}$ turns Proposition~\ref{prop:number-deterministic-optima} into the shortcut count
of~\citet{r4rr}, with $\gS^{\mathrm{sup}}_i$ and $\Gamma$ resp. in the role of their $\gH_i$ and $\gA$. A mode-blind predictor exposes only \(p_\theta(\rmC\mid\rmX)\), making mode entanglement that preserves the concept assignments invisible. Mode-aware predictors can instead distinguish such latent assignments, provided the corresponding modes are represented in the support set.
\begin{definition}[Mode Covering Set]\label{def:mode-coverage}
Let $\gS$ be the subset of datapoints in $\gD$ receiving concept-level
supervision and used to construct the prototypes. For each $\rvx\in\gS$,
let $\rvm(\rvx)=\bigl(\mu_1(\rvx),\!\dots,\!\mu_k(\rvx)\bigr)$
be its mode vector, uniquely determined under \textbf{[A2]}.
The \emph{mode covering set} of $\gS$ at $i\in[k]$ is
  $\textsc{Cov}_i(\gS) \;=\; \bigl\{\, \mu_i(\rvx) \;\bigm|\; \rvx \in \gS \,\bigr\} \;\subseteq\; [m_i].$
\end{definition}
We call the \emph{mode coverage} of $\gS$, $\lvert \textsc{Cov}(\gS) \rvert = \lvert \bigsqcup_{i \in [k]} \textsc{Cov}_i(\gS) \rvert= \sum_{i \in [k]} \lvert \textsc{Cov}_i(\gS) \rvert$. A support set $\gS$ achieves \emph{complete mode coverage} whenever $\textsc{Cov}_i(\gS) = [m_i]$ for every $i \in [k]$. 
The latter is necessary for mode-awareness: prototypes are created only from support datapoints (cf. steps (a), (b) in Algorithm~\ref{alg:mosaic-training}), and hence $|\im(\gamma_i)| \le |\mathrm{Cov}_i(\gS)|$. Nevertheless, complete mode coverage is only required later on to achieve the strongest intended semantics guarantee (see Theorem~\ref{thm:intended-semantics}).
%
\begin{definition}[Equivalence up to Euclidean Transformations]\label{def:orthogonal-equivalence}
Given two prototype extractors $f_\theta^i$ and $f_{\theta'}^i$ with embedding dimension $\eta$, let $\gO(\eta)$ and $\gE(\eta)$ be the orthogonal and Euclidean groups on $\mathbb{R}^\eta$, respectively. 
    We say that $f_{\theta}^{i}$ and $f_{\theta^{\prime}}^{i}$ are \emph{equivalent up to a Euclidean 
    transformation}, written as $f_{\theta}^i \sim_{\gE(\eta)} f_{\theta^{\prime}}^i$, if
    there exist $U \in \gO(\eta)$ and $t \in \mathbb{R}^{\eta}$ such that $f_{\theta'}^i(\rvx)=U f_\theta^i(\rvx)+t, \forall \rvx\in\gX.$
\end{definition}
Given a NeSy prototypical predictor $p_\theta$, let $f_\theta = (f_\theta^1,\ldots,f_\theta^k)$ be its \emph{joint prototype extractor}, whose $i$-th component $f_\theta^i$ induces the embedding space associated with the $i$-th concept coordinate. We say that two joint extractors $f_\theta$ and
$f_{\theta'}$ are \emph{equivalent up to coordinate-wise Euclidean
transformations}, written $f_\theta \sim_{\gE(\eta)} f_{\theta'},$ if $f_\theta^i \sim_{\gE(\eta)} f_{\theta'}^i, \forall i\in[k].$
Given $B\subseteq\mathcal{X}$ non-empty and finite, we characterise each extractor through its \emph{query-to-centroid distance profile}:
\begin{equation*}
\resizebox{.98\linewidth}{!}{$\displaystyle
\Phi(f^i_\theta)(\rvx,B)=\big\|f^i_\theta(\rvx)-\rvc_B(f^i_\theta)\big\|_2^2, \quad
\rvc_B(f)=\tfrac{1}{|B|}\textstyle\sum_{\mathbf{b}\in B}f(\rvb)$}
\end{equation*}
\begin{table*}[t]
  \caption{MOSAIC vs. mode-blind prototypical predictors (PNet) and mode-aware baselines on \texttt{Omniglot-EvenOdd} 
  --- 2 held-out labelled images per character -- and on \texttt{BDD-OIA} --- $20$ held-out positively annotated supports per concept
  (1.63\% of the dataset).}
  \label{tab:rq1-main}
  \centering
  \definecolor{softblue}{RGB}{179, 235, 242}
  \definecolor{softyellow}{RGB}{255, 248, 221}
  \definecolor{textblue}{RGB}{30, 144, 255}
  \definecolor{textyellow}{RGB}{218, 165, 32}
  \scriptsize
  \setlength{\tabcolsep}{2pt}
  \renewcommand{\arraystretch}{0.9}
  \resizebox{\textwidth}{!}{%
  \begin{tabular}{l ccc c ccc c ccc}
  \toprule
  & \multicolumn{3}{c}{\texttt{Omniglot-EvenOdd} (10 Alphabets)} && \multicolumn{3}{c}{\texttt{Omniglot-EvenOdd} (40 Alphabets)} && \multicolumn{3}{c}{\texttt{BDD-OIA}} \\
  \cmidrule{2-4}\cmidrule{6-8}\cmidrule{10-12}
  \multicolumn{1}{c}{\bf Model} & \multicolumn{1}{c}{\bf Acc(C)\%$\uparrow$} & \multicolumn{1}{c}{\bf F1(C)\%$\uparrow$} & \multicolumn{1}{c}{\bf Cls(C)$\downarrow$} & & \multicolumn{1}{c}{\bf
  Acc(C)\%$\uparrow$} & \multicolumn{1}{c}{\bf F1(C)\%$\uparrow$} & \multicolumn{1}{c}{\bf Cls(C)$\downarrow$} & & \multicolumn{1}{c}{\bf Acc(C)\%$\uparrow$} & \multicolumn{1}{c}{\bf
  F1(C)\%$\uparrow$} & \multicolumn{1}{c}{\bf Cls(C)$\downarrow$} \\ \hline \\
  \cellcolor{softblue}DPL & \cellcolor{softblue}9.18$\pm$6.36 & \cellcolor{softblue}3.72$\pm$2.94 &
  \cellcolor{softblue}0.70$\pm$0.00 & & \cellcolor{softblue}15.76$\pm$2.94 &
  \cellcolor{softblue}4.34$\pm$2.39 & \cellcolor{softblue}0.74$\pm$0.07 & & \cellcolor{softblue}59.21$\pm$0.55 &
  \cellcolor{softblue}38.90$\pm$0.38 & \cellcolor{softblue}0.19$\pm$0.03 \\
  +PNet & 61.00$\pm$1.05 & 57.09$\pm$1.21 & \textbf{0.00$\pm$0.00} & & 34.42$\pm$0.70 & 32.12$\pm$0.68 & \textbf{0.00$\pm$0.00} & & 75.05$\pm$0.61 & 55.81$\pm$0.19 & \textbf{0.00$\pm$0.00} \\
  +\bf MOSAIC & \textbf{80.70$\pm$1.05} & \textbf{77.47$\pm$1.12} & \textbf{0.00$\pm$0.00} & & \textbf{63.46$\pm$0.79} & \textbf{62.01$\pm$0.79} & \textbf{0.00$\pm$0.00} & & \textbf{78.99$\pm$1.81}
  & \textbf{56.32$\pm$0.52} & \textbf{0.00$\pm$0.00} \\ \hline \\
  \cellcolor{softblue}CCN+ & \cellcolor{softblue}9.93$\pm$3.91 & \cellcolor{softblue}2.76$\pm$1.36 &
  \cellcolor{softblue}0.73$\pm$0.11 & & \cellcolor{softblue}11.39$\pm$2.99 &
  \cellcolor{softblue}3.14$\pm$1.50 & \cellcolor{softblue}0.71$\pm$0.13 & & \cellcolor{softblue}52.96$\pm$10.45 &
  \cellcolor{softblue}31.98$\pm$5.50 & \cellcolor{softblue}0.34$\pm$0.07 \\
  +PNet & 67.86$\pm$0.82 & 64.24$\pm$1.07 & \textbf{0.00$\pm$0.00} & & 42.29$\pm$3.99 & 40.66$\pm$3.31 & \textbf{0.00$\pm$0.00} & & 74.52$\pm$0.79 & 55.76$\pm$0.43 & \textbf{0.00$\pm$0.00} \\
  +\bf MOSAIC & \textbf{80.57$\pm$1.67} & \textbf{77.40$\pm$1.80} & \textbf{0.00$\pm$0.00} & & \textbf{63.59$\pm$0.87} & \textbf{62.22$\pm$0.86} & \textbf{0.00$\pm$0.00} & & \textbf{80.03$\pm$3.15}
  & \textbf{56.95$\pm$1.48} & \textbf{0.00$\pm$0.00} \\ \hline \\
  \cellcolor{softyellow}SL & \cellcolor{softyellow}6.24$\pm$0.42 & \cellcolor{softyellow}2.34$\pm$0.16 & \cellcolor{softyellow}0.70$\pm$0.00 & & \cellcolor{softyellow}18.89$\pm$4.18 &
  \cellcolor{softyellow}8.36$\pm$2.04 & \cellcolor{softyellow}0.68$\pm$0.04 & & \multicolumn{3}{c}{\multirow{9}{4.0cm}{\centering\scriptsize \textcolor{textblue}{Blue}: exact methods ($\know$
  always satisfied) for \texttt{Omniglot-EvenOdd} and \texttt{BDD-OIA} \\ [6pt] \textcolor{textyellow}{Yellow}: approximate methods ($\know$ likely satisfied) for \texttt{Omniglot-EvenOdd}}} \\
  +PNet & 68.74$\pm$0.73 & 65.17$\pm$0.74 & \textbf{0.00$\pm$0.00} & & 45.41$\pm$0.79 & 43.63$\pm$0.97 & \textbf{0.00$\pm$0.00} & & & & \\
  +\bf MOSAIC & \textbf{81.06$\pm$0.98} & \textbf{77.85$\pm$0.99} & \textbf{0.00$\pm$0.00} & & \textbf{63.29$\pm$0.38} & \textbf{61.90$\pm$0.39} & \textbf{0.00$\pm$0.00} & & & & \\ \cline{1-7} \\
  \cellcolor{softyellow}Scallop & \cellcolor{softyellow}8.58$\pm$4.61 & \cellcolor{softyellow}3.03$\pm$1.43 & \cellcolor{softyellow}0.75$\pm$0.05 & & \cellcolor{softyellow}7.40$\pm$1.16 &
  \cellcolor{softyellow}2.11$\pm$0.68 & \cellcolor{softyellow}0.75$\pm$0.07 & & & & \\
  +PNet & 68.65$\pm$1.18 & 65.16$\pm$1.31 & \textbf{0.00$\pm$0.00} & & 45.68$\pm$0.83 & 43.84$\pm$0.92 & \textbf{0.00$\pm$0.00} & & & & \\
  +\bf MOSAIC & \textbf{80.94$\pm$1.17} & \textbf{77.74$\pm$1.20} & \textbf{0.00$\pm$0.00} & & \textbf{63.29$\pm$0.55} & \textbf{61.90$\pm$0.53} & \textbf{0.00$\pm$0.00} & & & & \\ \cline{1-7} \\
  \cellcolor{softyellow}CTSketch & \cellcolor{softyellow}9.22$\pm$6.28 & \cellcolor{softyellow}3.70$\pm$2.84 & \cellcolor{softyellow}0.70$\pm$0.00 & & \cellcolor{softyellow}15.27$\pm$2.48 &
  \cellcolor{softyellow}3.77$\pm$1.77 & \cellcolor{softyellow}0.74$\pm$0.07 & & & & \\
  +PNet & 69.00$\pm$0.85 & 65.56$\pm$0.94 & \textbf{0.00$\pm$0.00} & & 45.44$\pm$0.54 & 43.73$\pm$0.55 & \textbf{0.00$\pm$0.00} & & & & \\
  +\bf MOSAIC & \textbf{80.07$\pm$1.46} & \textbf{76.81$\pm$1.50} & \textbf{0.00$\pm$0.00} & & \textbf{63.01$\pm$0.52} & \textbf{61.59$\pm$0.52} & \textbf{0.00$\pm$0.00} & & & & \\
  \bottomrule
  \end{tabular}}
\end{table*}
%
\vspace{-0.65cm}
\begin{theorem}[Identifiability of Prototype Extractors]\label{thm:proto-identifiability}
\label{thm:ident}
For any pair of joint prototype extractors $f_{\theta}$ and $f_{\theta'}$ it holds that:
$f_{\theta}\sim_{\gE(\eta)}f_{\theta'} \;\Longrightarrow\; \Phi(f^{i}_{\theta})(\rvx,B)=\Phi(f^{i}_{\theta'})(\rvx,B)$
for all $i\in[k],\ \rvx\in\gX$ and all finite $B\subseteq\gX.$ Conversely, if for every $i\in[k]$ there is a finite
$\gB_i\subset\gX$ and an integer $s_i \in [|\gB_{i}|-1]$ so that: \textbf{(C1)} $\Phi(f^{i}_{\theta})(\rvx,B)=\Phi(f^{i}_{\theta'})(\rvx,B)$
for every $\rvx\in\gX$ and every $B\subseteq\gB_i$ with $|B|=s_i$ and
\textbf{(C2)} $f^{i}_{\theta}(\gX)\subseteq \mathtt{aff}\big(f^{i}_{\theta}(\gB_i)\big)$, where $\mathtt{aff}(\cdot)$ is the affine hull.
Then $f_{\theta}\sim_{\gE(\eta)}f_{\theta'}$.
\end{theorem}
Proof in Appendix~\ref{app:id_result}. Theorem 4.4 is a model-to-model identifiability result in the line of 
\citet{pmlr-v108-khemakhem20a, pmlr-v139-roeder21a, nielsen2025when}. In the converse statement, \textbf{(C1)} ranges over all $s_i$-subsets of $\gB_i$, not only those an episode returns; \textbf{(C2)}, similar in spirit to the diversity conditions of \citet{pmlr-v139-roeder21a, nielsen2025when}, asks that $f^i_\theta(\gB_i)$ affinely span $f^i_\theta(\gX)$: such $\gB_i$ always exists with at most
$\eta+1$ points, and without it the two extractors may differ off $\mathtt{aff}(f^i_\theta(\gB_i))$ while leaving distances in \textbf{(C1)} unchanged. To lift the geometric equivalence of Theorem~\ref{thm:proto-identifiability} to the distributions induced by the predictors, we compare predictors with equal $\upsilon$, $\sigma_i$, and episode stream. Otherwise, two predictors with identical joint extractors could induce different mode distributions. We denote by $[p_\theta]_{\gE(\eta)}
=
\left\{
p_{\theta'}
\;\middle|\;
f_\theta \sim_{\gE(\eta)} f_{\theta'}
\right\}$
the class of predictors whose joint extractors are equivalent up to coordinate-wise Euclidean transformations to $f_\theta$.
\begin{lemma}[Distribution Equivalence over Equivalence Class]\label{lemma:detopt}
Let $p_{\theta}$ and $p_{\theta'}$ be prototypical NeSy predictors. If
$f_{\theta}\sim_{\gE(\eta)}f_{\theta'}$, then there is a family of permutations $\varrho_i$ of $[m_i]$
with $\tau_i\circ\varrho_i=\tau_i$ such that $p_{\theta}(L_i=\mu\mid\rvx)=p_{\theta'}\big(L_i=\varrho_i(\mu)\mid\rvx\big)$
for every $i\in[k]$, $\mu\in[m_i]$, $\rvx\in\gX$, and hence $p_{\theta}(\rmL=\rvm\mid\rmX)=p_{\theta'}(\rmL=\varrho(\rvm)\mid\rmX)$ with
$\varrho=(\varrho_1,\ldots,\varrho_k)$.
\end{lemma}
Proof in Appendix~\ref{app:lemma_detopt}. A consequence of Lemma~\ref{lemma:detopt} is that two prototypical NeSy predictors also share the same deterministic optima up to mode permutation when their embeddings agree up to an element of the Euclidean group $\gE(\eta)$. The proofs for the next results are deferred to Appendix~\ref{app:intended-semantics}.
\begin{theorem}[Identifiable Class Learning the Intended Semantics]\label{thm:intended-semantics} 
Given a dataset $\gD$ and a support set $\gS$ with complete mode coverage, 
let $p_{\theta}$ be a prototypical NeSy predictor attaining maximal log-likelihood on $\gD$.
Under [\textbf{A1,2,3}], the predictor $p_{\theta}$ is mode-aware if and only if every predictor in $[p_{\theta}]_{\gE(\eta)}$ learns the intended semantics of the data-generation process in Figure~\ref{fig:data_generation}.
\end{theorem}
Unsupervised disentanglement is impossible without model inductive biases~\citep{DBLP:conf/icml/LocatelloBLRGSB19}:
Corollary~\ref{cor:unidentifiability} provides the same reading for the case of mode-blind prototypical predictors.
Notably, MEnt optima remain undetectable under standard concept and downstream task metrics.
\begin{corollary}[Mode Entanglement of mode-blind Predictors]\label{cor:unidentifiability}
In the same settings of Theorem~\ref{thm:intended-semantics}, assume the taxonomy to be \emph{non-degenerate}, 
that is $|\tau_i^{-1}(c)| \ge 2$ for at least one $i \in [k]$ and one $c \in [h_i]$. Under \textbf{[A1,2,3]}, 
if $p_\theta$ is mode-blind then its set of deterministic optima has cardinality $\prod_{i \in [k]} \prod_{c \in [h_i]} |\tau_i^{-1}(c)|$, and every one of them is mode-entangled,
regardless of the mode coverage.
\end{corollary}

\section{Experimental Analysis}\label{sec:experiments}

\textbf{Models.} We couple MOSAIC with five NeSy reasoning layers, DeepProbLog (DPL)~\citep{manhaeve2018deepproblog}, Semantic Loss (SL)~\citep{xu2018semantic}, Scallop~\citep{scallop}, CTSketch~\citep{ctsketch} and CCN+~\citep{giunchiglia2024ccn+}, and compare it with the same layers alone, with mode-blind prototypes (PNet), and with existing RS mitigation strategies.
\textbf{Tasks.} (i) \texttt{Omniglot-EvenOdd}, the mode-aware variant of \texttt{MNIST-EvenOdd}~\citep{rs-bench} we introduce, where \texttt{Omniglot}~\citep{omniglot} characters (modes) realise the digits associated to their alphabets (concepts); (ii) \texttt{BDD-OIA}~\citep{Xu_2020_CVPR}, an autonomous driving task whose concept modes are unknown. Only a handful of training examples carry concept labels, i.e., the RS-prone setting.
\textbf{Metrics.} We report accuracy and macro F1 on concepts and labels, the concept collapse Cls(C) and, to quantify MEnt, the mode purity, MEnt-rate and CY-MEnt. Full details are deferred to Appendix~\ref{app:experimental_setup}.

\begin{figure*}[t]
  \centering
  \begin{minipage}[t]{0.69\textwidth}
  \vspace{0pt}
  \centering
   \captionof{table}{F1(C) across mitigation strategies shared on both \texttt{Omniglot-EvenOdd} (10-alphabet split) and
  \texttt{BDD-OIA}. C denotes \emph{concept supervision}, E \emph{mode-entropy} and PRE \emph{pretraining}.}
  \label{tab:rq2-main}
  \setlength{\tabcolsep}{3pt}
  \resizebox{\linewidth}{!}{%
  \begin{tabular}{lcccccccc}
  \toprule
  & \multicolumn{5}{c}{\texttt{Omniglot-EvenOdd}} && \multicolumn{2}{c}{\texttt{BDD-OIA}} \\
   \cmidrule{2-6}\cmidrule{8-9}
  \multicolumn{1}{c}{\bf Mitigation} & \multicolumn{1}{c}{\bf DPL} & \multicolumn{1}{c}{\bf SL} & \multicolumn{1}{c}{\bf Scallop} & \multicolumn{1}{c}{\bf CTSketch} & \multicolumn{1}{c}{\bf CCN+}
  && \multicolumn{1}{c}{\bf DPL} & \multicolumn{1}{c}{\bf CCN+} \\ \midrule
  +C & $3.08 \msmall{\pm 1.01}$ & $13.42 \msmall{\pm 3.11}$ & $2.77 \msmall{\pm 0.74}$ & $4.49 \msmall{\pm 2.99}$ & $6.37 \msmall{\pm 4.48}$ && $41.10 \msmall{\pm 0.52}$ & $35.54 \msmall{\pm 2.29}$ \\
  +E & $3.82 \msmall{\pm 1.15}$ & $7.75 \msmall{\pm 1.15}$ & $2.48 \msmall{\pm 1.22}$ & $4.64 \msmall{\pm 1.45}$ & $2.21 \msmall{\pm 0.74}$ && $47.73 \msmall{\pm 0.20}$ & $43.93 \msmall{\pm 0.38}$ \\
  +PRE & $9.63 \msmall{\pm 0.22}$ & $10.46 \msmall{\pm 1.30}$ & $9.86 \msmall{\pm 0.75}$ & $9.78 \msmall{\pm 0.70}$ & $11.83 \msmall{\pm 7.74}$ && $45.57 \msmall{\pm 2.08}$ & $50.49 \msmall{\pm 1.47}$ \\
  +C+E & $20.41 \msmall{\pm 0.61}$ & $24.51 \msmall{\pm 5.54}$ & $20.75 \msmall{\pm 7.11}$ & $20.26 \msmall{\pm 0.38}$ & $7.64 \msmall{\pm 3.66}$ && $49.96 \msmall{\pm 0.32}$ & $46.54 \msmall{\pm 0.57}$ \\
  +C+PRE & $8.09 \msmall{\pm 2.46}$ & $23.73 \msmall{\pm 9.89}$ & $9.98 \msmall{\pm 2.47}$ & $7.70 \msmall{\pm 2.34}$ & $14.21 \msmall{\pm 4.53}$ && $47.28 \msmall{\pm 1.83}$ & $52.62 \msmall{\pm 0.68}$ \\
  +E+PRE & $12.26 \msmall{\pm 5.98}$ & $4.72 \msmall{\pm 3.01}$ & $15.03 \msmall{\pm 8.29}$ & $12.43 \msmall{\pm 6.16}$ & $3.77 \msmall{\pm 2.56}$ && $51.30 \msmall{\pm 0.11}$ & $48.59 \msmall{\pm 0.41}$ \\
  +C+E+PRE & $50.76 \msmall{\pm 5.45}$ & $37.92 \msmall{\pm 3.45}$ & $48.94 \msmall{\pm 1.35}$ & $51.94 \msmall{\pm 3.20}$ & $14.74 \msmall{\pm 4.01}$ && $52.41 \msmall{\pm 0.47}$ & $50.79 \msmall{\pm 0.61}$ \\ \midrule
  \bf +MOSAIC & $\textbf{77.47 \msmall{\pm 1.12}}$ & $\textbf{77.85 \msmall{\pm 0.99}}$ & $\textbf{77.74 \msmall{\pm 1.20}}$ & $\textbf{76.81 \msmall{\pm 1.50}}$ & $\textbf{77.40 \msmall{\pm
  1.80}}$ && $\textbf{56.32 \msmall{\pm 0.52}}$ & $\textbf{56.95 \msmall{\pm 1.48}}$ \\
  \bottomrule
  \end{tabular}}
  \end{minipage}\hfill
   \begin{minipage}[t]{0.30\textwidth}
  \vspace{0pt}
  \centering
  \captionsetup{justification=raggedright,singlelinecheck=false}
  \includegraphics[width=\linewidth]{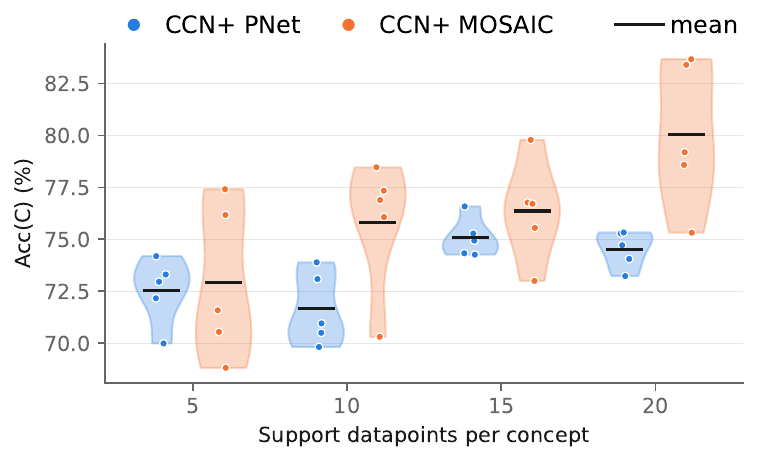}
  \captionof{figure}{\texttt{BDD-OIA} Acc(C) comparison of CCN+MOSAIC and CCN+PNet at increasing support set size per concept.}
  \label{fig:bddoia_f1(c)}
  \end{minipage}
\end{figure*}

\subsection{RQ.1: Can MOSAIC avoid Reasoning Shortcuts and Mode Entanglement?}\label{rq:1}

For \texttt{Omniglot-EvenOdd}, we randomly label with the corresponding alphabet digit \textbf{just two} images per character and then use rotation for data augmentation~\citep{imp}. This per-character selection is part of the evaluation protocol only: it guarantees that complete mode coverage holds, so that Theorem~\ref{thm:intended-semantics} can be tested empirically. We then train both mode-blind and mode-aware NeSy prototypical models with support set size $500$ to ensure complete coverage (Definition~\ref{def:mode-coverage}). During training, each annotated image carries only its explicit concept (the digit), never its character identity, and supports and queries are \emph{sampled uniformly} among the images annotated with each explicit concept. Section~\ref{rq:3} studies the regime in which coverage is not guaranteed.
For \texttt{BDD-OIA} --- where no mode-level information is available at all --- we provide $20$ \emph{positive} annotations for each of the $21$ concepts, then sample the \emph{negative} ones for each concept automatically within the same aggregated pool. We compare our method with the NeSy baselines with neural backbones and the single prototype models. The results are shown in Table~\ref{tab:rq1-main}. The \emph{single} concept-prototype constructed by PNet is generally limiting the model ability to correctly ground the concepts, as it conflates different modes 
within a more noisy average. Conversely, MOSAIC correctly learns the concepts, with Acc(C) of $\approx 80\%$ across \texttt{Omniglot-EvenOdd}(10a) and \texttt{BDD-OIA}. 
\begin{figure*}[t]
    \centering
    \includegraphics[width=0.65\textwidth,trim={0.2cm 0.2cm 0.1cm 0.2cm},clip]{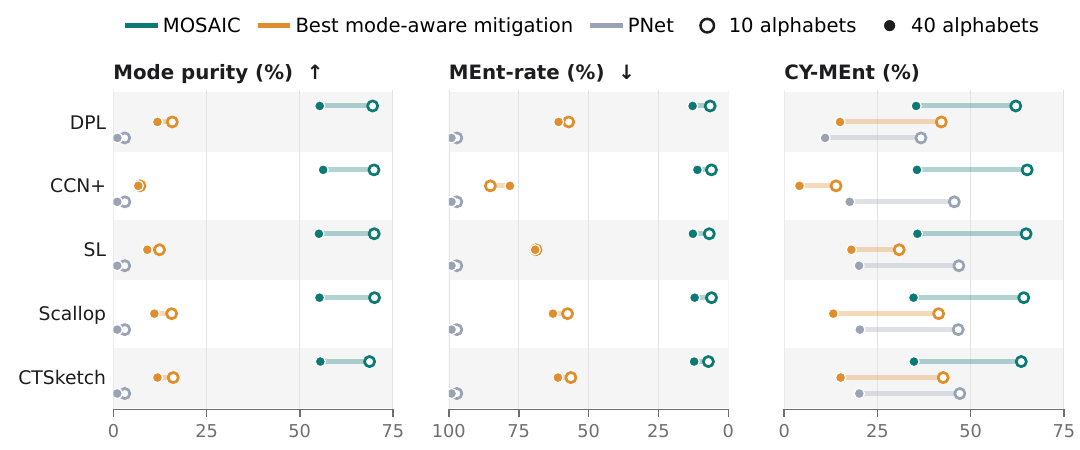}
    \caption{Mode purity, MEnt-rate and CY-MEnt on \texttt{Omniglot-EvenOdd} for
    \textcolor{figMOSAIC}{\textbf{MOSAIC}}, \textcolor{figPNet}{\textbf{PNet}} and
    the \textcolor{figMitig}{\textbf{best mode-aware mitigations}}.}
    \label{fig:ment-main}
\end{figure*}
Figure~\ref{fig:ment-main} shows that MOSAIC prototypes over \texttt{Omniglot-EvenOdd} are largely mode-pure ($\approx 70\%$ purity with 10 alphabets, $\approx 55\%$ with 40), whereas PNet, collapsing all modes into a single prototype, has very low purity (purity for 10 and 40 alphabets resp. $\approx 3\%/1\%)$. As a result, the MEnt-rate of PNet's test images is around $97–99\%$, meaning they almost all fall in MEnt (Corollary~\ref{cor:unidentifiability}). Crucially, on up to $\approx47\%$ of them PNet still has correct concepts and labels (CY-MEnt), so, as in Example~\ref{ex:lesion-count-contd}, the error is undetectable under standard task metrics. In contrast, the MEnt rate of MOSAIC remains contained between $6\%$ and $13\%$ regardless of whether we consider the 10 or 40 alphabet split. Complete results in Appendix~\ref{app:rq1}.
\subsection{RQ.2: How does MOSAIC compare with other mitigation strategies?}\label{rq:2}
We consider the mitigation strategies, and combinations thereof, proposed in~\citet{not-all-neuro-symbolic-concepts, r4rr}.  
We apply at the concept level \emph{concept supervision} (C) and \emph{pretraining} (PRE).
C adds a cross-entropy loss over a subset of densely annotated concepts: as in~\citet{not-all-neuro-symbolic-concepts}, we label in \texttt{Omniglot-EvenOdd} \emph{all} the concepts ``\textit{4}" and ``\textit{9}", while for \texttt{BDD-OIA} \textit{``Green light"}, 
\textit{``Red light"}, \textit{``Car"} and \textit{``Pedestrian"} on 50\% of the training
images. PRE trains the encoder on the labelled datapoints of the support set $\gS$ of prototypical models before learning the final task.
Conversely, we apply at the modes level \emph{mode-entropy regularisation} (E), where Shannon-entropy regularisation spreads 
the predictions across mode slots. We compare these with MOSAIC in Table~\ref{tab:rq2-main}, with RQ1's settings.
On \texttt{Omniglot-EvenOdd}, no single mitigation exceeds $14\%$ F1(C), and the benefits of each strategy are not additive.
Only the full C+E+PRE combination becomes competitive ($38$--$52\%$; $15\%$ for CCN+), still at least ${\approx}25$ points below MOSAIC,
which reaches ${\approx}77\%$ uniformly across all reasoning heads. 
On \texttt{BDD-OIA} the gap with MOSAIC F1(C) is at $56.3$/$57.0$ vs.\ $52.4$/$52.6$ of the best mitigation shared by both tasks.
Appendix~\ref{app:rq2} also reports the MEnt comparison with MOSAIC, and mode-level \emph{reconstruction loss}. 
\subsection{RQ.3: How robust is MOSAIC's mode discovery to incomplete mode coverage?}\label{rq:3}
\begin{figure*}[t] 
    \centering
    \subfigure[10]{%
        \includegraphics[width=0.19\textwidth]{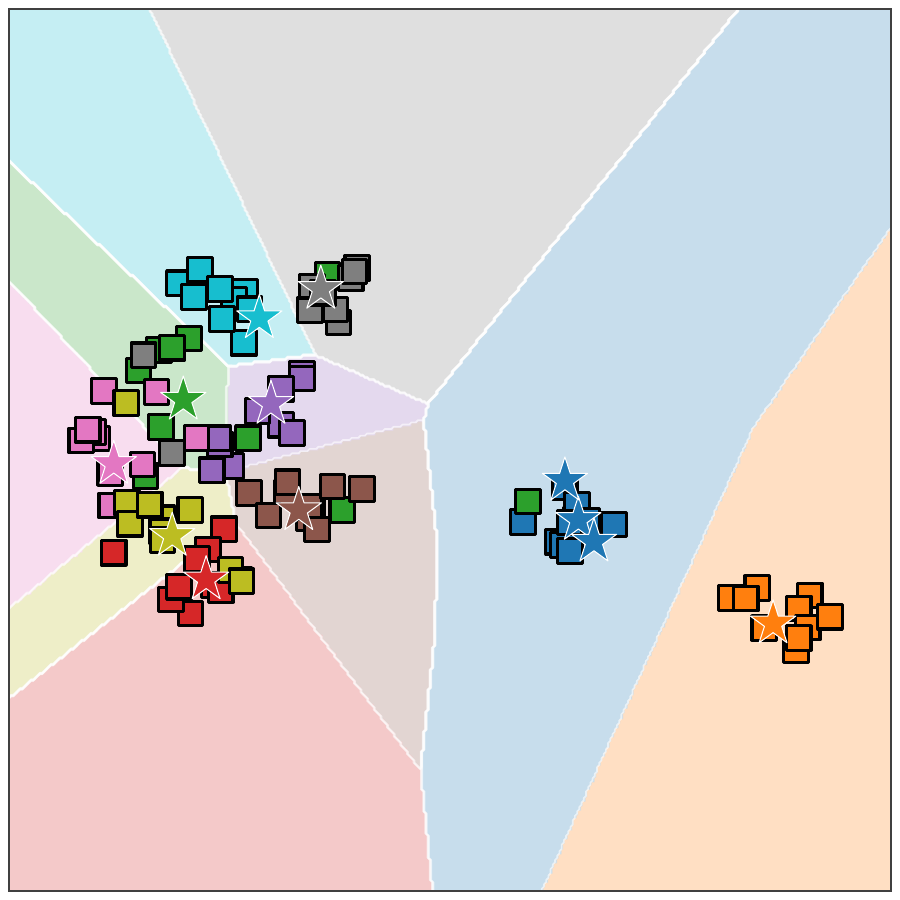}%
    }
    \subfigure[50]{%
        \includegraphics[width=0.19\textwidth]{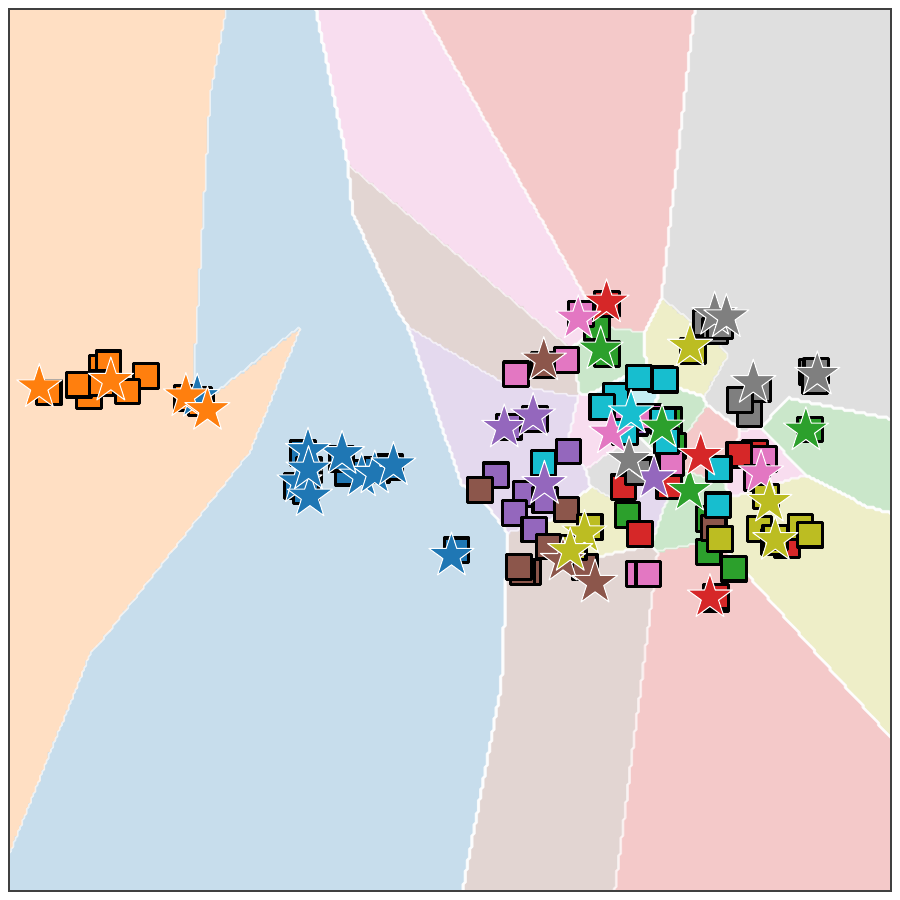}%
    }
    \subfigure[100]{%
        \includegraphics[width=0.19\textwidth]{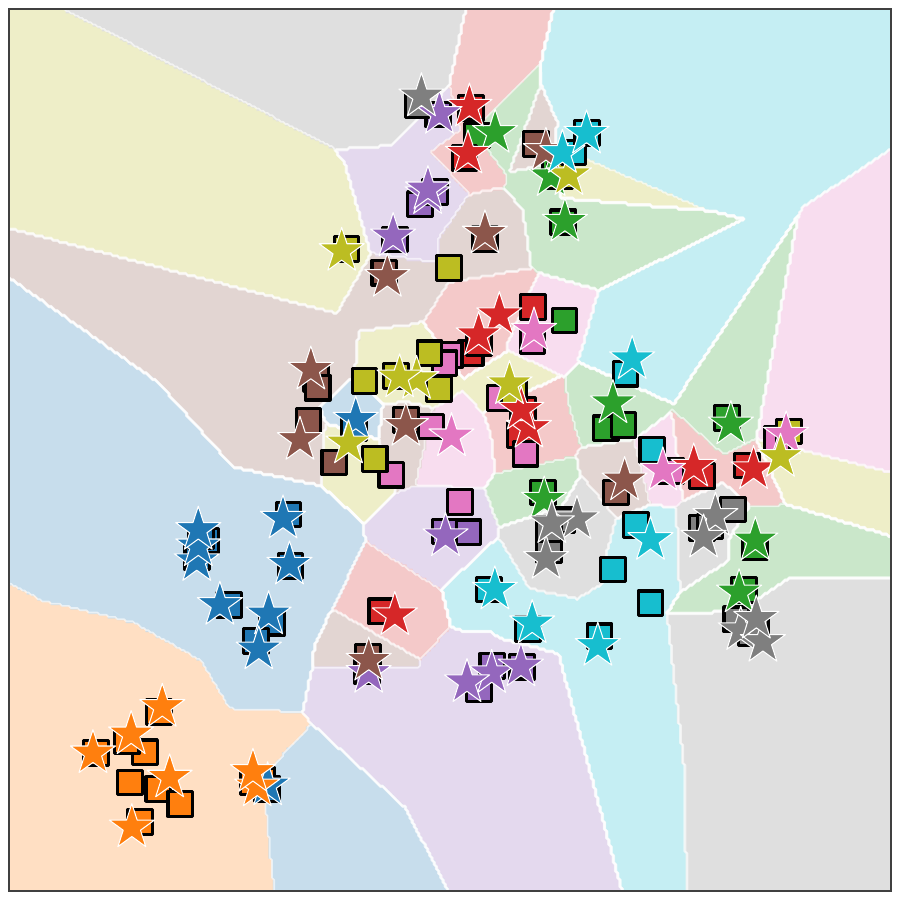}%
    }
    \subfigure[200]{%
        \includegraphics[width=0.19\textwidth]{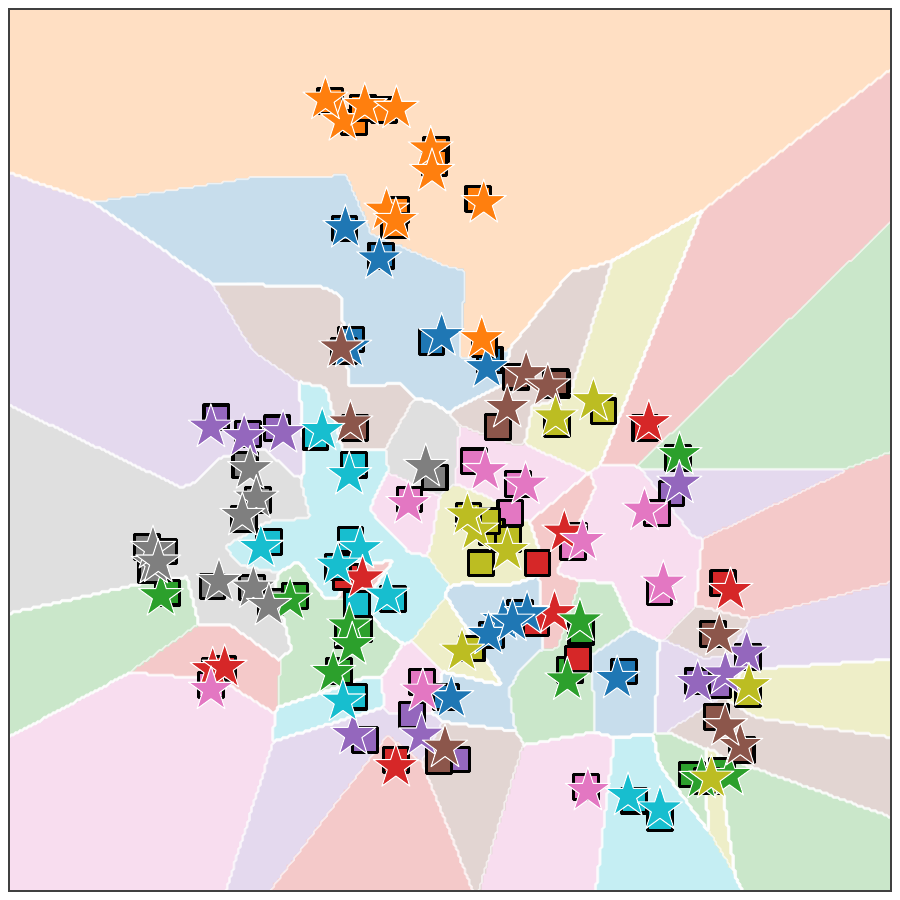}%
    }
    \subfigure[500]{%
        \includegraphics[width=0.19\textwidth]{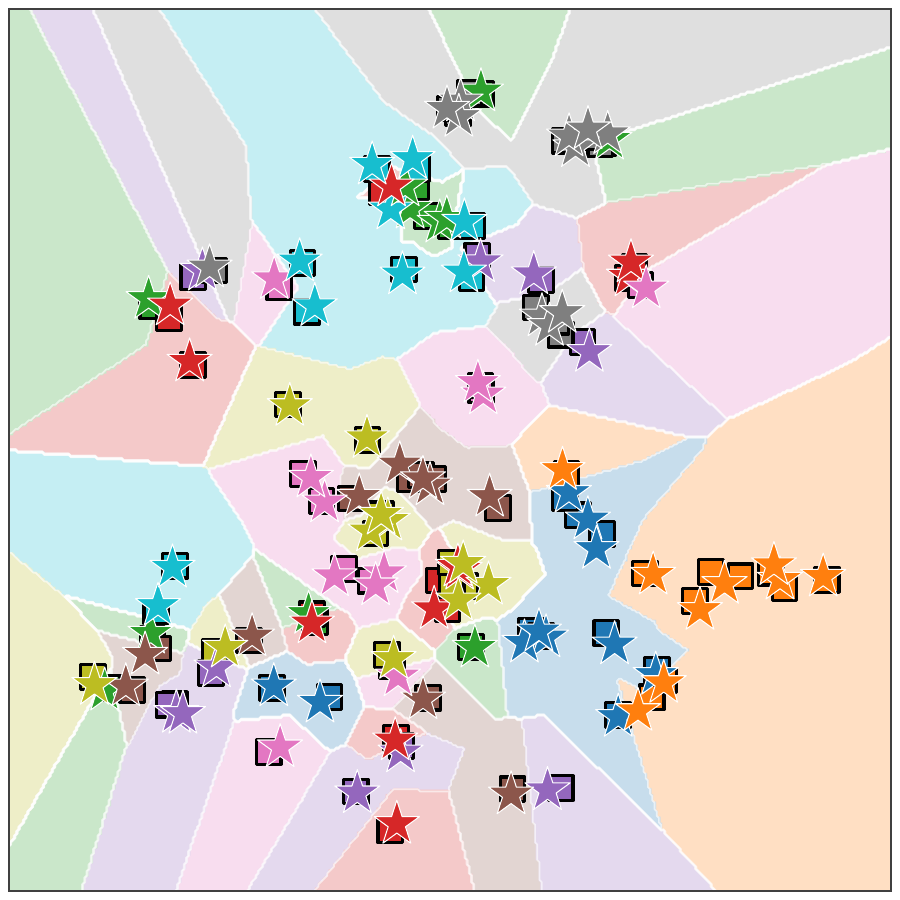}%
    }
    \caption{MOSAIC embeddings at increasing support per concept ($\star$: \emph{prototype}, $\square$: \emph{support}).}
    \label{fig:rq3-collapse}
\end{figure*}

We study how MOSAIC's ability to \emph{automatically} discover modes from the data changes as we progressively drop \emph{complete mode coverage} 
(Definition~\ref{def:mode-coverage}), and the impact on concepts learning. We ablate on the support set size in \texttt{Omniglot-EvenOdd}: when using only $10$ support points per concept, the UMAP plot in Figure~\ref{fig:rq3-collapse}(a) shows that MOSAIC discovers single, entangled embedding regions for each: 
these support embeddings can easily be captured by \emph{one} prototype each, hence MOSAIC's concepts classification behaves as PNet's one. 
Conversely, in Figure~\ref{fig:rq3-collapse}(e) for $500$ supports --- corresponding to complete coverage --- MOSAIC separates the embeddings in diverse, non-adjacent regions, each realising a mode. Figure~\ref{fig:rq3-collapse}(b),(c),(d) show a smooth transition between the mode-blind, collapsed representation to the full mode disentanglement. In Figure~\ref{fig:bddoia_f1(c)} we see that with $5$ concept labels in \texttt{BDD-OIA} MOSAIC and PNet achieve comparable concept accuracy, but the gap significantly widens with $20$ labels.

\section{Related Works}\label{sec:related}
Disentangling the factors of variation is a central objective of representation learning~\citep{DBLP:journals/pami/BengioCV13, DBLP:journals/corr/abs-1812-02230, DBLP:journals/pami/WangCTWZ24}. While fully unsupervised disentanglement is impossible without inductive biases on both the models and the data~\citep{DBLP:conf/icml/LocatelloBLRGSB19}, it can be achieved with weak supervision~\citep{DBLP:conf/icml/LocatelloPRSBT20} or a few labels~\citep{DBLP:conf/iclr/LocatelloTBRSB20}. In NeSy predictors — models aggregating neural predicates supervised only by the background knowledge through reasoning layers smoothing non-differentiable symbolic reasoning with probabilistic~\citep{hoernle2022multiplexnet, pryor2023NeuPSL, krieken2023anesi, marra2021, ahmed2022spl, yang2020neurasp, MaeneDR24_hardness} or fuzzy logics frameworks~\citep{krieken2022_analyzing, badreddine2022_LTN, scassola2024zeroshotconditioningscorebaseddiffusion, diligenti2012SBR, donadello2017_interpretable} — factors disentanglement is far from solved. Indeed~\citet{marconato2023_concept_reharsal, not-all-neuro-symbolic-concepts, bears} showed that concept-level disentanglement and grounding can be undermined by RSs, arising from the knowledge ambiguity, while grounding concepts in prototypes has been shown to mitigate them~\citep{r4rr} when concepts are realised by a single mode. Prototype grounding also makes concept semantics correctable through prototype-level interventions~\citep{colamonaco2026prototype}. Our investigation of mode-entanglement in NeSy predictors follows the approach of~\citet{not-all-neuro-symbolic-concepts} and encodes data inductive biases in the mode-aware generation process. In our setting latent modes underlie each concept~\citep{DBLP:conf/chil/Oakden-RaynerDC20}, and supervision is available only at the coarser concept level~\citep{flamingo}. As in~\citet{DBLP:conf/nips/MathieuZZRSL16, DBLP:conf/aaai/BouchacourtTN18, DBLP:conf/nips/KugelgenSGBSBL21} we separate the discrete modes from their continuous style. MOSAIC provides the model inductive bias, anchoring modes and concepts through infinite mixture prototypes~\citep{imp}. We extend the identifiability-based account of RSs in~\citet{NEURIPS2025_fcdccd41} to anonymous modes, recovered up to a permutation within each concept. Finally, we lift these guarantees to the class of prototypical NeSy predictors identified by their query-to-centroid distances. Here we follow~\citet{pmlr-v108-khemakhem20a} for equivalence classes and~\citet{pmlr-v139-roeder21a} for identifiability from matched outputs. As in~\citet{Zimmermann2021ContrastiveLI}, the indeterminacy is a group of isometries, here the Euclidean group of the embedding space, which yields the representation-similarity characterisation of~\citet{nielsen2024challenges} for prototypical models.
\section{Conclusion}\label{sec:conclusion}
In this paper we studied the disentanglement of the latent structure beneath the symbols of NeSy predictors. 
We formalised a data-generating process in which each concept has several anonymous modes, and addressed mode-entanglement, the failure to separate them, as well as reasoning shortcuts. In this setting, we proved that every deterministic optimum of a mode-blind predictor is mode-entangled, even under full concept supervision. To address this, we introduced MOSAIC, which discovers a prototype for each mode from a concept-annotated support set and jointly optimises query-to-prototype proximity and knowledge satisfaction. We characterised its deterministic optima and established the conditions under which optimal mode-aware predictors attain the intended semantics. Next, adopting identifiability theory, we showed that query-to-prototype distances identify prototypical NeSy predictors up to Euclidean transformations, and every predictor in this class inherits the same guarantees. Our experimental analysis validates MOSAIC disentanglement for the modes on \texttt{Omniglot-EvenOdd}, where they are known, and improves concept grounding over existing RS mitigation strategies on both 
\texttt{Omniglot-EvenOdd} and \texttt{BDD-OIA}.


\section*{AI Use Statement}
In this work, we used generative AI tools for improving the readability of the paper and for mechanical software-engineering tasks, namely migrating the public Infinite Mixture Prototypes codebase~\citep{imp} from PyTorch 0.3.1 to PyTorch 2.6, writing test cases, and debugging. We have not used generative AI tools to generate data sets, develop theoretical models or conceptual frameworks, formulate mathematical claims or write proofs, propose hypotheses, design experiments, implement the proposed method, or interpret results. Translation, dataset cleaning and qualitative data analysis are not applicable to this work. Additionally, we used generative AI tools for creating and editing software code, as described above, and for editing the manuscript to improve readability. We have carefully reviewed all AI-assisted work: the migrated codebase was checked against the original implementation and the results reported by~\citet{imp}, and every AI-assisted code change was reviewed and tested by the authors before being used in any experiment. We take responsibility for the final content of this work, including text, claims or artifacts produced with the aid of generative AI.

\section*{Impact Statement}
This paper presents work whose goal is to advance the field of Machine Learning, specifically the reliability of NeuroSymbolic (NeSy) AI in high-stakes domains such as autonomous driving and medical diagnosis, where regulation such as the EU AI Act (Regulation (EU) 2024/1689) requires that the output of a high-risk system can be correctly interpreted by its human overseers. MOSAIC contributes to this goal in three ways. First, every concept prediction is grounded in distances to inspectable prototypes, so the evidence behind it is part of the model rather than estimated post hoc. Second, by mitigating reasoning shortcuts from a handful of concept annotations, MOSAIC reduces the amount of expert-labelled, and potentially sensitive, data that must be collected, in line with data-minimisation principles. Third, single-prototype models collapse each concept onto its majority mode, whereas MOSAIC can surface under-represented subpopulations as distinct prototypes rather than absorbing them as within-class noise, helping to expose the hidden stratification illustrated in Examples~\ref{ex:lesion-count} and~\ref{ex:lesion-count-contd}. All experiments use publicly available benchmarks and involve no new data collection from human subjects.
\bibliography{mosaic_references}
\bibliographystyle{icml2027}

\newpage
\appendix
\onecolumn
\section{Theoretical Appendix}\label{app:theory}

\subsection{Prototypical NeSy predictors: mode-blind and mode-aware.}\label{app:mode-blind-setting}
In Eq.(\ref{eq:init-clusters}), the prototype extractors $f^i_\mathbf{\theta}: \mathbb{R}^{d} \to \mathbb{R}^{\eta_i}$ are embedding functions with learnable parameters $\theta$, $\eta_i$ being the embedding size for the $i$th concept, and the prototypes are also called \emph{centroids}; prototypical NeSy predictors of this kind are single-prototype predictors.
Training under $\know$ jointly shapes the embeddings around prototypes while satisfying the constraints; inference maps each input (or \emph{query}) to the closest prototype class and predictions are aggregated with the inference layer of choice.
We call a prototypical NeSy predictor \(p_\theta\) \emph{mode-aware} if, for every \(i\in[k]\) and \(c\in[h_i]\), its prototypes are indexed by the latent modes \(\mu\in\tau_i^{-1}(c)\), associating a distinct prototype \(\mu\) with each mode. Conversely, \(p_\theta\) is \emph{mode-blind} if its prototypes are indexed only by the concepts, associating a single prototype \(c_c\) with each \(c\in[h_i]\), irrespective of how many modes belong to \(\tau_i^{-1}(c)\). The prototypical NeSy predictors of Eq.(\ref{eq:init-clusters}) are therefore mode-blind.

\subsection{Concept and mode distribution in MOSAIC.}\label{app:concept-distro}
Given the likelihood $p_\theta(\rvz_i \mid L_i = \mu) = \gN(\rvz_i \mid \rvc_\mu, \sigma_i^2 \rmI)$, we apply Bayes rule:
\begin{equation}\label{eq:bayes-rule}
    p_\theta(L_i = \mu \mid \rvz_i) = \frac{p_\theta (\rvz_i \mid L_i = \mu) p(L_i = \mu)}{p_\theta(\rvz_i)} = \frac{\pi_\mu \gN(\rvz_i \mid \rvc_\mu, \sigma_i^2 \rmI)}{\sum_{\mu^\prime \in [m_i]} \pi_{\mu^{\prime}} 
    \gN(\rvz_i \mid \rvc_{\mu^{\prime}}, \sigma_i^2 \rmI)}    
\end{equation}
where $p_\theta(\rvz_i) = \sum_{\mu^\prime \in [m_i]} \pi_{\mu^{\prime}}\gN(\rvz_i \mid \rvc_{\mu^{\prime}}, \sigma_i^2 \rmI)$ by the law of total probability.
Since the multivariate Gaussian density in $\eta_i$ dimensions with mean $\rvc_\mu$ and covariance $\Sigma$ is equal to:
    \[ \gN(\rvz \mid \rvc_\mu, \Sigma) = \frac{1}{\sqrt{(2\pi)^{\eta_i} \textit{det}\Sigma}} \exp{(-\frac{1}{2} (\rvz - \rvc_\mu)^\top \Sigma^{-1}(\rvz - \rvc_\mu))} \]
the isotropic $\Sigma = \sigma_i^2 \rmI$ case gives:
\begin{equation}\label{eq:isotropic-gaussian}
    \gN(\rvz \mid \rvc_{\mu}, \sigma_i^2\rmI) = \frac{1}{(2\pi)^{\eta_i/2} \sigma_i^{\eta_i}} \exp(\frac{-||\rvz - \rvc_{\mu}||_2^2}{2\sigma_i^2}) = (2 \pi \sigma_i^2)^{-\eta_i/2} \exp(\frac{-||\rvz - \rvc_{\mu}||_2^2}{2\sigma_i^2})
\end{equation}
By replacing~Eq.(\ref{eq:isotropic-gaussian}) into~Eq.(\ref{eq:bayes-rule}) we obtain:
\[ p_\theta(L_i = \mu \mid \rvz_i) = \frac{\pi_\mu \exp(-||\rvz_i - \rvc_\mu||_2^2 / 2 \sigma_i^2)}{\sum_{\mu^{\prime} \in [m_i]} \pi_{\mu^{\prime}} \exp(-||\rvz_i - \rvc_{\mu^{\prime}}||^2_2/2 \sigma_i^2)} \]
which is the mode distribution of~Eq.(\ref{eq:implicit-distribution}). The distribution for each concept $c$ is then obtained by aggregating the distances between $\rvz_i$ and the centroids of all the modes belonging to the mode-lifts of $c$ wrt. $\tau$:
\[ p_\theta(C_i = c \in [h_i] \mid \rvz_i = f_\theta^i(\rvx)) = \frac{\sum_{\mu \in \tau_i^{-1}(c)} \pi_\mu \exp(-||\rvz_i - \rvc_\mu||^2_2/2 \sigma_i^2)}{\sum_{\mu^{\prime} \in [m_i]} \pi_{\mu^{\prime}} \exp(-||\rvz_i - \rvc_{\mu^{\prime}}||^2_2/2 \sigma_i^2)}. \]
In plain words, the concept posterior is the sum of the mode-lifts posterior and 
this matches~Eq.(\ref{eq:explicit-distribution}). Then, assuming all the modes $\mu$ have the same per-class weight $\frac{1}{h_i Z_{c}^{i}}$, where $Z_{c}^{i} = |\tau_i^{-1}(c)|$, we obtain:
\[ p_\theta(C_i = c \in [h_i] \mid \rvx) = \frac{\frac{1}{Z_c^{i}} \sum_{\mu \in \tau_i^{-1}(c)} \exp(-||\rvz_i - \rvc_\mu||^2_2/2 \sigma_i^2)}{\sum_{c^{\prime} \in [h_i]} \frac{1}{Z_{c^{\prime}}^{i}} \sum_{\mu^{\prime} \in \tau_i^{-1}(c^\prime)} \exp(-||\rvz_i - \rvc_{\mu^{\prime}}||^2_2/2 \sigma_i^2)} \]
Now, taking the logarithms yields:
\[ \log  p_\theta(C_i = c \in [h_i] \mid \rvz_i = f_\theta^i(\rvx)) = -\log(Z_c^{i}) + \logsumexp_{\mu \in \tau_i^{-1}(c)}(-||\rvz_i - \rvc_\mu||^2_2/2 \sigma_i^2) - b \]
where b is constant with respect to $c$ and expresses the shared log-denominator. Rearranging the terms gives~Eq.(\ref{eq:explicit-distribution-logsumexp}).
\begin{figure}[t]
    \centering
    \includegraphics[width=0.75\textwidth,
        trim={4.0cm 0.5cm 4.0cm 0.9cm},clip
    ]{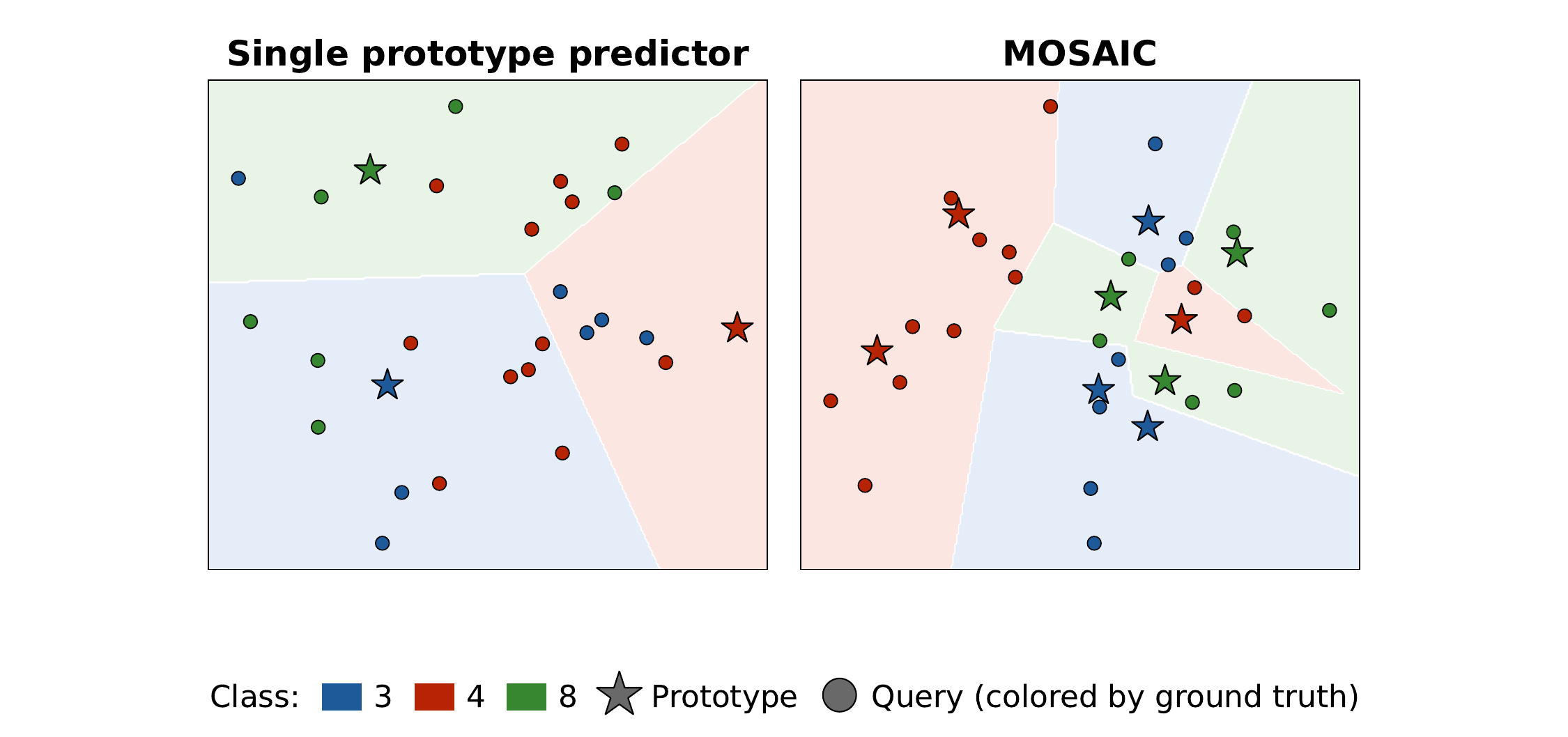}
    \caption{Decision regions in single prototype extractors (left) and MOSAIC (right) over three \texttt{Omniglot-EvenOdd} alphabets (concepts).}
    \label{fig:mosaic-vs-pnet}
\end{figure}
The discriminant analysis shown in Figure~\ref{fig:mosaic-vs-pnet} makes tangible the need of multiple prototypes per class in \texttt{Omniglot-EvenOdd}: in MOSAIC the datapoints fall close to one (of many) prototypes matching their intended concept label. 
Conversely, by committing to a single prototype, mode-blind predictors push in the wrong decision region characters dissimilar to the digit's mean.

\subsection{MOSAIC Embedding Update - Theorem~\ref{thm:embedding-update}.}\label{app:embedding-update}
\textit{Statement:} Let $\gG = [h_1]\!\times\!\ldots\!\times\![h_k]$ and $\gM = [m_1]\!\times\!\ldots\!\times\![m_k]$ be the sets of concepts and modes
related through the surjection $\tau: \gM \rightarrow \gG$. Consider a mode-aware prototypical NeSy predictor with output $\hat\rvy$ trained using $\gL^{\text{\rm{NeSy}}}(\hat{\rvy}, \know)$ encoding the satisfaction of knowledge \(\know\) by \(\hat{\rvy}\).
For every $i \in [k]$ the gradient of the loss calculated wrt the embedding $\rvz_i$ is:
\[ \nabla_{\rvz_i}\gL^{\text{\rm{NeSy}}}(\hat{\rvy}, \know) = \frac{1}{\sigma_i^2}\sum_{c\in[h_i]}\sum_{\mu \in \tau_i^{-1}(c)}\frac{\partial \gL^{\text{\rm{NeSy}}}}{\partial \hat{y}_{c}} \hat{y}_{\mu}(\rvc_{\mu} - \sum_{\mu^{\prime} \in [m_i]} \hat{y}_{\mu^{\prime}} \rvc_{\mu^{\prime}}), \]
where $\hat{y}_\mu = p_{\theta}(L_i = \mu \mid \rvz_i)$ is the softmax over the distances and $\hat y_{c} = \sum_{\mu\in\tau_i^{-1}(c)} \hat y_\mu$.\\
\hfill\\

\textbf{Proof.}\\
First observe that $\gL^{\text{\rm{NeSy}}}$ depends on $\hat{y}_{\tau_i(\mu)}$, which in turn depends on the mode $\mu$ determined by the distance between $\rvc_{\mu}$ and $\rvz_i$. Hence we can write:
\begin{equation}\label{proof:rw0}
    \nabla_{\rvz_i}\gL^{\text{\rm{NeSy}}}(\hat{\rvy}, \know)
    = \sum_{c\in[h_i]} \frac{\partial \gL^{\text{\rm{NeSy}}}}{\partial \hat y_{c}}
   \sum_{\mu\in[m_i]} \frac{\partial \hat y_{c}}{\partial \hat y_\mu}\,
   \nabla_{\rvz_i}\hat y_\mu ,
\end{equation}
where,
\begin{equation*}
    \hat y_{c} := \!\!\sum_{\mu\in\tau_i^{-1}(c)}\!\! \hat y_\mu ,
    \qquad
    \frac{\partial \hat y_{c}}{\partial \hat y_\mu} = \mathbbm{1}(\tau_i(\mu)=c).
\end{equation*}
and
\begin{equation}\label{proof:rw1}
\nabla_{\rvz_i} \hat y_\mu = \nabla_{\rvz_i} \frac{\pi_\mu \exp\!\big(-\|\rvz_i - \rvc_\mu\|_2^{2}/2\sigma^2_i\big)}{\sum_{\mu^{\prime} \in [m_i]} \pi_{\mu'} \exp\!\big(-\|\rvz_i - \rvc_{\mu^{\prime}}\|_2^{2}/2\sigma^2_i\big)}.
\end{equation}
The priors $\pi_\mu$ do not depend on $\rvz_i$, so they are not included in the derivation below.
We consider one element $j$ of $\rvz_i$ and set $d_{\mu} = -||\rvz_i - \rvc_\mu||_2^{2} / 2\sigma^2_i$. Then~Eq.(\ref{proof:rw1}) becomes:
\begin{equation}\label{proof:rw2}
\frac{\partial \hat y_{\mu}}{\partial \rvz_i^j} = \sum_{\mu^\prime \in [m_i]} \frac{\partial \hat y_\mu}{\partial d_{\mu^\prime}} \frac{\partial d_{\mu^\prime}}{\partial \rvz_i^j}.
\end{equation}
The derivative of the softmax $\frac{\partial \hat y_\mu}{\partial d_{\mu^\prime}}$ has Kronecker delta equal to $\hat y_\mu (\delta_{\mu \mu^\prime} - \hat y_{\mu^\prime})$. Substituting the delta in (\ref{proof:rw2}) and accounting for all the mode-lifts for each concept yields:
\begin{equation}\label{proof:rw3}
\frac{\partial \hat y_{\mu}}{\partial \rvz_i^j} = \hat y_\mu [(1 - \hat y_{\mu}) \frac{\partial d_\mu}{\partial \rvz_i^j} - \sum_{c^{\prime} \in [h_i]}\sum_{\mu^{\prime}\in \tau_i^{-1}(c^{\prime})|\mu^\prime \neq \mu} \hat y_{\mu^\prime} \frac{\partial d_{\mu^{\prime}}}{\partial \rvz_i^j}].
\end{equation}
Given that 
\[ \frac{\partial d_\mu}{\partial \rvz_i^j} = \frac{\partial (-||\rvz_i - \rvc_{\mu}||_2^2)/ 2 \sigma_i^2}{\partial \rvz_i^j} = - \frac{\rvz_i^j - e_\mu^j}{\sigma_i^2}, \]
where $e_\mu^j$ is the $j$-th component of $\rvc_\mu$, we further rewrite~Eq.(\ref{proof:rw3}) as:
\begin{equation}\label{proof:rw4}
\begin{split}
    \frac{\partial \hat y_\mu}{\partial \rvz_i^j} & = \hat y_\mu [ \frac{(1-\hat y_\mu)}{\sigma^2_i} (-(\rvz_i^j - e_{\mu}^j)) - \sum_{c^{\prime} \in [h_i]} \sum_{\mu^\prime \in \tau_i^{-1}(c^{\prime})|\mu^\prime \neq \mu} \hat y_{\mu^{\prime}} (- \frac{\rvz_i^j - e_{\mu^{\prime}}^{j}}{\sigma^2_i})] = 
    \\ & = \frac{1}{\sigma^2_i} \hat y_\mu [-(\rvz_i^j - e_{\mu}^j) + \sum_{c^{\prime} \in [h_i]} \sum_{\mu^\prime \in \tau_i^{-1}(c^{\prime})} \hat y_{\mu^{\prime}} (\rvz_i^j - e_{\mu^{\prime}}^{j})]
\end{split}
\end{equation}
We observe that the last term can be decomposed as:
\begin{equation*}
\begin{split}
& \sum_{c^{\prime} \in [h_i]} \sum_{\mu^\prime \in \tau_i^{-1}(c^{\prime})} \hat y_{\mu^{\prime}} (\rvz_i^j - e_{\mu^{\prime}}^{j}) = \\
& = \rvz_i^j \sum_{c^{\prime} \in [h_i]} \sum_{\mu^\prime \in \tau_i^{-1}(c^{\prime})} \hat y_{\mu^{\prime}} - \sum_{c^{\prime} \in [h_i]} \sum_{\mu^\prime \in \tau_i^{-1}(c^{\prime})} \hat y_{\mu^{\prime}} e_{\mu^{\prime}}^{j} = \\
& = \rvz_i^j - \sum_{c^{\prime} \in [h_i]} \sum_{\mu^\prime \in \tau_i^{-1}(c^{\prime})} \hat y_{\mu^{\prime}} e_{\mu^{\prime}}^{j}
\end{split}
\end{equation*}
since $\sum_{c^{\prime} \in [h_i]} \sum_{\mu^\prime \in \tau_i^{-1}(c^{\prime})} \hat y_{\mu^{\prime}}$ equals $1$.
Substituting the previous expression into~Eq.(\ref{proof:rw4}) yields:
\begin{equation}\label{proof:rw5}
    \begin{split}
    & \frac{1}{\sigma^2_i} \hat y_\mu [ -\rvz_i^j + e_\mu^j + \rvz_i^j - \sum_{c^{\prime} \in [h_i]} \sum_{\mu^\prime \in \tau_i^{-1}(c^{\prime})} \hat y_{\mu^{\prime}} e_{\mu^{\prime}}^{j} ]  =\\
    & = \frac{1}{\sigma^2_i} \hat y_\mu [ e_\mu^j - \sum_{c^{\prime} \in [h_i]} \sum_{\mu^\prime \in \tau_i^{-1}(c^{\prime})} \hat y_{\mu^{\prime}} e_{\mu^{\prime}}^{j} ]
    \end{split}
\end{equation}
To conclude the proof notice that the possible mode-lifts partition the mode set $[m_i] = \bigsqcup_{c^{\prime} \in [h_i]} \tau_i^{-1}(c^{\prime})$.
By stacking all the $j$-th components of $e$ and using the partition~Eq.(\ref{proof:rw5}), we obtain the final expression for $\nabla_{\rvz_i} \hat y_\mu$ as:
\begin{equation}
    \nabla_{\rvz_i} \hat y_\mu = \frac{1}{\sigma^2_i} \hat y_\mu \Big( \rvc_\mu - \sum_{\mu^\prime \in [m_i]} \hat y_{\mu^{\prime}} \rvc_{\mu^{\prime}} \Big)
\end{equation}
And substituting in~Eq.(\ref{proof:rw0}) finally gives:
\[ \nabla_{\rvz_i}\gL^{\text{\rm{NeSy}}}(\hat y, \know) = \frac{1}{\sigma^2_i}\sum_{c\in[h_i]}\sum_{\mu \in \tau_i^{-1}(c)}\frac{\partial \gL^{\text{\rm{NeSy}}}}{\partial \hat y_{c}} \hat y_{\mu}(\rvc_{\mu} - \sum_{\mu^{\prime} \in [m_i]} \hat y_{\mu^{\prime}} \rvc_{\mu^{\prime}}) \]
which is the claim, where $\frac{\partial \hat y_{c}}{\partial \hat y_{\mu}} = \mathbbm{1}(\tau_i(\mu) = c)$ is expressed in the second sum. \hfill$\square$

\subsection{Number of Deterministic Optima of Mode-Aware Predictors - Proposition~\ref{prop:number-deterministic-optima}.}\label{app:detopt}
\textit{Statement:} Consider a mode-aware NeSy predictor inducing $p_\theta(\rmY \mid \rmX, \know)$. Let
$\gG = [h_1]\!\times\!\ldots\!\times\![h_k]$, $\gM = [m_1]\!\times\!\ldots\!\times\![m_k]$
and $\gD$ be a dataset realising every $\rvm \in \texttt{supp}(\rmM)$. Under \textbf{[A1,2,3]} the number of deterministic optima for $p_\theta(\rmL \mid \rmX)$ is:
\begin{equation*}
\resizebox{.999 \textwidth}{!}{$
\sum_{\gamma \in \Gamma} \mathbbm{1}\Big(
  \bigwedge_{\rvm \in \texttt{supp}(\rmM)} \Big[
    \Big( \bigwedge_{i \in [k]} \big( \mu_i \in \gS^{\mathrm{sup}}_i \ \Rightarrow\
      \tau_i(\gamma_i(\mu_i)) = \tau_i(\mu_i) \big) \Big) \ \wedge\
    \big( (\beta_\know \circ \tau \circ \gamma)(\rvm)    = (\beta_\know \circ \tau)(\rvm) \big) \Big] \Big),$}
\end{equation*}
where $\gS^{\mathrm{sup}}_i $
denotes the set of modes occurring in at least one concept-annotated datapoint in $\gD$ and $\Gamma \subseteq \prod_{i \in [k]} \{ \gamma_i : [m_i] \to [m_i] \}$ is the set of coordinate-wise assignments induced by the deterministic 
distributions $p_{\theta}(\rmL\mid\rmX)$ the predictor can express, acting as $\gamma(\rvm) = (\gamma_1(\mu_1), \ldots, \gamma_k(\mu_k))$.

\textbf{Proof.} First, recall the working assumptions:
\begin{compactitem}
    \item \emph{Deterministic knowledge} ([\textbf{A1}]): the distribution $p^*(\rmY \mid \rmG; \know)$ is induced by a deterministic mapping \(\beta_{\know} \colon \rvg \to \rvy \).
    \item \emph{Modes extrapolability}   ([\textbf{A2}]): the distribution $p^*(\rmX \mid \rmG, \rmM, \rmS) = p^*(\rmX \mid \rmM, \rmS) = \delta \{\rmX = \phi_{\tau}(\rvm, \rvs) \}$ 
    is induced through a map $\phi_{\tau} \colon (\rvm,\rvs) \mapsto \rvx$, where $\phi_\tau$ is invertible, and smooth over $\rvs$.
    \item \emph{Modes clusterability} ([\textbf{A3}]): for every $i \in [k]$ all datapoints generated from a given mode \(\mu_i\) share the same nearest prototype, and every prototype is nearest to datapoints from at least one mode. Distinct modes may nevertheless share the same prototype.
    Equivalently, the map
    \begin{equation}
      \mathbf{x} \mapsto \argmin_{j} \big\| f^i_\theta(\mathbf{x}) - \mathbf{c}_j \big\|_2^2
    \end{equation}
    depends on $\rvx = \phi_\tau(\rvm,\rvs)$ only through $\mu_i$. In the deterministic limit $\sigma_i \rightarrow 0$, $p_{\theta}(L_i \mid \rvx)$  concentrates on the index of the nearest
    prototype.
\end{compactitem}

Observe that, under [\textbf{A2}], the data distribution is induced by a smooth, invertible map and every datapoint gets written as $\rvx = \phi_{\tau}(\rvm, \rvs)$.
The proof proceeds in two steps. 
\begin{compactitem}
    \item [Step 1.]  We show that the correspondence of the mappings $\gamma \in \Gamma$ with the deterministic optima for $p_{\theta}(\rmC \mid \rmX)$ is many-to-one; however the same mappings define a bijection with the deterministic optima of 
    $p_{\theta}(\rmL \mid \rmX)$, on which we base the count.
    \item [Step 2.] We derive the counting expression using these latent-modes mappings.
\end{compactitem}

\paragraph{Step 1.} Under [\textbf{A2}] every datapoint is written as $\rvx =
\phi_\tau(\rvm,\rvs)$ and, by [\textbf{A3}], the nearest prototype at coordinate $i$
depends on $\rvx$ only through its $i$-th mode $\mu_i$, and equals $\rvc_{\gamma_i(\mu_i)}$.
Hence every deterministic optimum of $p_\theta(\rmL \mid \rmX)$ is constant over the
support of $p^\star(\rmX \mid \rvm)$ apart from a zero-measure subspace
$\gX^0_{\rvm}$, and is realised by a coordinatewise assignment
$\gamma = (\gamma_1,\ldots,\gamma_k) \in \Gamma$ through $p_\theta(\rmL \mid \rvx) =
\mathbbm{1}(\rmL = \gamma(\rvm))$; conversely every $\gamma \in \Gamma$ realises exactly
one such optimum, so the correspondence is a bijection and we base the count on it. Observe that
$\gamma(\rvm) \in \gM$ and need not lie in $\texttt{supp}(\rmM)$, since the joint support
is not in general a product of its marginals and a factorised predictor may assign a combination of
modes never realised jointly in the data; as $\tau$ and $\beta_\know$ are defined on the whole of
$\gM$, the conditions below remain well posed.

The same is not true of $p_\theta(\rmC \mid \rmX)$. Its deterministic optima are the
mappings $\alpha = \tau \circ \gamma$, acting as $\alpha(\rvm)_i = \tau_i(\gamma_i(\mu_i))$,
and the correspondence $\gamma \mapsto \alpha$ is many-to-one: every $\gamma$ that permutes modes
inside a mode-lift is transparent to $\alpha$, by definition of the taxonomy $\tau$. There is thus
no bijective correspondence between the deterministic optima of $p_\theta(\rmC \mid
\rmX)$ and the $\alpha$ mappings, which is why we count over $\Gamma$ and push forward through
$\tau$.

\paragraph{Step 2.} In Step 1 we showed that by characterising $\gamma$ we capture all the optimal
deterministic distributions $p_\theta(\rmL \mid \rmX)$, and hence, through $\tau$, all
the optimal deterministic $p_\theta(\rmC \mid \rmX)$. Fix
$\rvm \in \texttt{supp}(\rmM)$ and let $\rvg = \tau(\rvm)$ be \emph{its own} concept
vector. Along a coordinate $i$ whose mode carries a concept annotation, that is
$\mu_i \in \gS^{\mathrm{sup}}_i$, attaining maximal likelihood requires the predictor to
return that annotation,
\begin{equation*}
  \tau_i(\gamma_i(\mu_i)) = g_i = \tau_i(\mu_i),
\end{equation*}
while a coordinate carrying no annotation is unconstrained by the concept supervision. Note that
the constraint is attached to $\rvm$ through $\tau(\rvm)$, and not to every
$\rvg \in \texttt{supp}(\rmG)$ independently. The considered mappings should also satisfy the
background knowledge to attain maximum likelihood; under [\textbf{A1}] this happens if and only if
$(\beta_\know \circ \tau \circ \gamma)(\rvm) = (\beta_\know \circ \tau)(\rvm)$. By
[\textbf{A3}] every $\gamma \in \Gamma$ acts coordinatewise, since the nearest prototype at
coordinate $i$ depends on $\rvx$ only through $\mu_i$. Counting all the assignments in
$\Gamma$ satisfying both conditions over $\texttt{supp}(\rmM)$ yields our counting expression.

We remark that by [\textbf{A3}] the prototypical extractor realises $\gamma$ on the modes via
nearest-centroid assignment, and the concept supervision constrains it only through
$\tau_i \circ \gamma_i$. It is enough for $\gD$ to comprise one concept level
annotation inducing the creation of a prototype for each mode to match the same guarantees of dense
annotation strategies~\citep{not-all-neuro-symbolic-concepts}.
\hfill$\square$

\subsection{Identifiability of Prototypical Extractors - Theorem~\ref{thm:proto-identifiability}.}~\label{app:id_result}
\textit{Statement:} For any pair of joint prototype extractors $f_{\theta}$ and $f_{\theta'}$ it holds that:
\[
  f_{\theta}\sim_{\gE(\eta)}f_{\theta'}
  \;\Longrightarrow\;
  \Phi(f^{i}_{\theta})(\rvx,B)=\Phi(f^{i}_{\theta'})(\rvx,B)
  \quad\text{for all } i\in[k],\ \rvx\in\gX
  \text{ and all finite } B\subseteq\gX.
\]
Conversely, if for every $i\in[k]$ there is a finite
$\gB_i\subset\gX$ and an integer $s_i \in [|\gB_{i}|-1]$
so that:
\begin{compactitem}
  \item[\textbf{(C1)}] $\Phi(f^{i}_{\theta})(\rvx,B)=\Phi(f^{i}_{\theta'})(\rvx,B)$
        for every $\rvx\in\gX$ and every $B\subseteq\gB_i$ with $|B|=s_i$ and
  \item[\textbf{(C2)}] $f^{i}_{\theta}(\gX)\subseteq
        \mathtt{aff}\big(f^{i}_{\theta}(\gB_i)\big)$, where $\mathtt{aff}(\cdot)$
        is the affine hull.
\end{compactitem}
Then $f_{\theta}\sim_{\gE(\eta)}f_{\theta'}$.

\textbf{Proof.} We prove the forward and the converse implication separately.

\subsection*{Proof of the forward implication ($\Longrightarrow$)}
We fix $i \in [k]$ and drop it together with $\theta$ from the notation. 
By Definition~\ref{def:orthogonal-equivalence} we can write $f'=Uf+t$ with $U\in\gO(\eta)$, $t\in\mathbb{R}^{\eta}$. 
Given weights $w_{\rvx} \ge 0$, by definition of a centroid we have $\rvc_{w}(f):=\big(\sum_{\rvx}w_{\rvx}f(\rvx)\big)/
\big(\sum_{\rvx}w_{\rvx}\big)$ for the corresponding weighted mean of embeddings.
Now affine maps commute with weighted means,
\begin{equation}
  \rvc_{w}(Uf+t)=\frac{\sum_{\rvx}w_{\rvx}\big(Uf(\rvx)+t\big)}{\sum_{\rvx}w_{\rvx}}=U\,\rvc_{w}(f)+t ,
  \label{eq:affine-mean}
\end{equation}
and for a centroid over a finite set $B$,
$w_{\rvx}=\mathbbm{1}(\rvx\in B)$ and
$\rvc_{B}(f')=U\rvc_{B}(f)+t$. Hence, for every $\rvx\in\gX$
and every finite $B\subseteq\gX$,
\[
  \Phi(f')(\rvx,B)
  =\big\lVert Uf(\rvx)+t-U\rvc_{B}(f)-t\big\rVert_{2}^{2}
  =\big\lVert U\big(f(\rvx)-\rvc_{B}(f)\big)\big\rVert_{2}^{2}
  =\Phi(f)(\rvx,B).
\]
\hfill$\square$
\subsubsection*{Proof of the converse ($\Longleftarrow$)} For any two joint prototype extractors sharing the same distance profile, the proof constructs an orthogonal matrix $U_i$ so that $f_{\theta\prime}^{i}(\rvx) = U_i f_{\theta}^{i}(\rvx) + t_i$, for all $\rvx \in \gX$ and $i \in [k]$ with $t_i \in \mathbb{R}^{\eta}$. 
In order to be orthogonal, $U_i$ must preserve all the pairs of inner products. However, observe that the hypothesis only provides us with 
the equality $\Phi(f^{i}_{\theta})(\rvx,B)=\Phi(f^{i}_{\theta'})(\rvx,B)$, expressing datapoints-to-centroids distances and not the inner product between datapoints. 
This additional information must be first derived throughout the proof that builds the desired transformation matrix $U_i$.
Below we lay the grounds for the proof by introducing some additional necessary notation and deriving through it the consequences of the hypothesis.
Then we show how $U_i$ is constructed in four steps.

We fix $i\in[k]$ and drop $i$ and $\theta$ from the notation for readability. Let 
$s$ be an integer as in the statement. Fix now the origin point for the embedding space as $\rvx_{0}\in\gB$ and set
\[
  a_{\rvx} := f(\rvx)-f(\rvx_{0})\in\mathbb{R}^{\eta},
  \qquad
  a'_{\rvx} := f'(\rvx)-f'(\rvx_{0})\in\mathbb{R}^{\eta},
  \qquad \rvx\in\gX,
\]
so that $a_{\rvx_{0}}=a'_{\rvx_{0}}=0$ by construction. For a block $B$ put $\bar a_{B}:=\frac{1}{|B|}\sum_{\rvb\in B}a_{\rvb}=\rvc_{B}(f)-f(\rvx_{0})$,
and $\bar a'_{B}$ analogously. Since $f(\rvx)-\rvc_{B}(f)=\big(f(\rvx)-f(\rvx_{0})\big)-\big(\rvc_{B}(f)-f(\rvx_{0})\big)=a_{\rvx}-\bar a_{B}$, 
the reference point cancels out and we get:
\begin{equation}
  \Phi(f)(\rvx,B)
  =\big\lVert a_{\rvx}-\bar a_{B}\big\rVert_{2}^{2}
  =\lVert a_{\rvx}\rVert_{2}^{2}-2\langle a_{\rvx},\bar a_{B}\rangle
   +\lVert \bar a_{B}\rVert_{2}^{2},
  \label{eq:phi-expand}
\end{equation}
where $\langle\cdot,\cdot\rangle$ is the Euclidean inner product. In particular, $\Phi(f)(\rvx_{0},B)=\lVert\bar a_{B}\rVert_{2}^{2}$, 
so the \emph{centred profile} has expression:
\begin{equation}
  \Delta(\rvx,B):=\Phi(f)(\rvx,B)-\Phi(f)(\rvx_{0},B)
  =\lVert a_{\rvx}\rVert_{2}^{2}-2\langle a_{\rvx},\bar a_{B}\rangle,
  \label{eq:delta}
\end{equation}
and, crucially, it is free of the centroid-norm term, and likewise for $\Delta'$. Evaluating (C1)
at the queries $\rvx$ and $\rvx_{0}$ gives
\begin{equation}
  \Delta(\rvx,B)=\Delta'(\rvx,B)
  \qquad\text{for all }\rvx\in\gX\text{ and all }B\subseteq\gB,\ |B|=s.
  \label{eq:delta-eq}
\end{equation}
The proof proceeds in four steps: \textbf{Step 1} recovers the inner products between
arbitrary embeddings and support embeddings, \textbf{Step 2} the norms, \textbf{Step 3} builds an
orthogonal $U$ on the span of the support, \textbf{Step 4} lifts it to all of $\gX$.

\paragraph{Step 1.} This step proves that inner products are preserved.
Let $\rvy, \rvz \in \gB$ with $\rvy \neq \rvz$. Since $|\gB|\ge s+1$ we can pick 
$D \subseteq \gB\setminus\{\rvy,\rvz\}$ with $|D|=s-1$ and set:
\[
  B_{1}:=\{\rvy\}\cup D,\qquad B_{2}:=\{\rvz\}\cup D \qquad\Longrightarrow\qquad |B_{1}|=|B_{2}|=s ,
\]
as two admissible blocks differing in exactly one element, so that:
\begin{equation}
  \bar a_{B_{1}}-\bar a_{B_{2}}
  = \frac{1}{s}\Big(a_{\rvy} +\!\!\sum_{\rvd\in D}\!a_{\rvd}\Big)
   -\frac{1}{s}\Big(a_{\rvz} +\!\!\sum_{\rvd\in D}\!a_{\rvd}\Big)
  = \frac{1}{s}\big(a_{\rvy} -a_{\rvz}\big).
  \label{eq:swap}
\end{equation}
Taking the difference of the two centred profiles cancels the query norm: by Eq.~\eqref{eq:delta} and Eq.~\eqref{eq:swap}, for every $\rvx \in \gX$,
\begin{equation}
  \Delta(\rvx,B_{1})-\Delta(\rvx,B_{2})
  = -2\big\langle a_{\rvx},\,\bar a_{B_{1}}-\bar a_{B_{2}}\big\rangle
  = -\frac{2}{s}\big\langle a_{\rvx},\,a_{\rvy}-a_{\rvz}\big\rangle .
  \label{eq:step1}
\end{equation}
The same identity holds for $f'$ with the same constant $s$, which does not depend on the extractor. 
Hence combining Eq.~\eqref{eq:step1} with Eq.~\eqref{eq:delta-eq} we get:
\begin{equation}
  \big\langle a_{\rvx},\,a_{\rvy}-a_{\rvz}\big\rangle
  =\big\langle a'_{\rvx},\,a'_{\rvy}-a'_{\rvz}\big\rangle
  \qquad\text{for all }\rvx\in\gX,\ \rvy,\rvz\in\gB,
  \label{eq:diff-ip}
\end{equation}
(the case $\rvy=\rvz$ being trivial). Choosing $\rvz=\rvx_{0}$, which is legitimate because $\rvx_{0}\in\gB$, and using $a_{\rvx_{0}}=a'_{\rvx_{0}}=0$ yields:
\begin{equation}
  \boxed{\;\big\langle a_{\rvx},a_{\rvy}\big\rangle
        =\big\langle a'_{\rvx},a'_{\rvy}\big\rangle\quad
        \text{for all }\rvx\in\gX,\ \rvy\in\gB.\;}
  \label{eq:ip}
\end{equation}
Note that Eq. \eqref{eq:ip} holds in particular for $\rvx\in\gB$, i.e.\ the two extractors induce the same Gram matrix on the support.

\paragraph{Step 2.} This step proves that norms are preserved.
Let $\rvx \in \gX$ be arbitrary and let $B \subseteq \gB$, $|B|=s$. By Eq.~\eqref{eq:ip} applied to each $\rvb \in B\subseteq\gB$,
\begin{equation}
  \big\langle a_{\rvx},\bar a_{B}\big\rangle
  =\frac{1}{s}\sum_{\rvb\in B}\big\langle a_{\rvx},  a_{\rvb}\big\rangle
  =\frac{1}{s}\sum_{\rvb\in B}\big\langle a'_{\rvx}, a'_{\rvb}\big\rangle
  =\big\langle a'_{\rvx},\bar a'_{B}\big\rangle .
  \label{eq:ip-centroid}
\end{equation}
Rearranging Eq.~\eqref{eq:delta} as $\lVert a_{\rvx}\rVert_{2}^{2}=\Delta(\rvx,B)+2\langle a_{\rvx},\bar a_{B}\rangle$
and matching the two terms on the right -- the first by Eq.~\eqref{eq:delta-eq}, the
second by Eq.~\eqref{eq:ip-centroid} -- gives
\begin{equation}
  \lVert a_{\rvx}\rVert_{2}^{2}=\lVert a'_{\rvx}\rVert_{2}^{2}
  \qquad\text{for all }\rvx\in\gX.
  \label{eq:norm}
\end{equation}
This step is what extends the information of Eq.~\eqref{eq:ip}, which involves the
support, to \emph{every} point of $\gX$ and it is used in Steps 3 and 4 that build the actual matrix $U$.

\paragraph{Step 3.} We now proceed to construct an orthogonal map on the support span. 
Any matrix $U$ realising the equivalence must map each $a_{\rvs}$ to $a'_{\rvs}$, so we build it first on $\mathrm{span}\{a_{\rvs}\}$.
Here we start building $U$ from the support points and in the following (final) step we generalise to arbitrary queries.

Let $V:=\mathrm{span}\{a_{\rvs} \mid \rvs \in \gB\}$ and $r:=\dim V$.
Choose $\rvs_{1},\dots,\rvs_{r} \in \gB$ such that $a_{\rvs_{1}},\dots,a_{\rvs_{r}}$ is a \emph{basis} of $V$ and define the linear map $U_{0}:V\to\mathbb{R}^{\eta}$ by
\[
  U_{0}\,a_{\rvs_{j}}:=a'_{\rvs_{j}},\qquad j=1,\dots,r,
\]
extended linearly. 
Constructing $U_{0}$ on a basis makes it well defined, since the family $\{a_{\rvs}\}_{\rvs\in\gB}$ need not be linearly independent. Observe that:

\emph{(i) $U_{0}$ is a linear isometry.} For $v=\sum_{j}\lambda_{j}a_{\rvs_{j}}$,
\begin{equation}
  \big\lVert U_{0}v\big\rVert_{2}^{2}
  =\sum_{j,l}\lambda_{j}\lambda_{l}\big\langle a'_{\rvs_j},a'_{\rvs_l}\big\rangle
  \;\overset{\eqref{eq:ip}}{=}\;
  \sum_{j,l}\lambda_{j}\lambda_{l}\big\langle a_{\rvs_j},a_{\rvs_l}\big\rangle
  =\lVert v\rVert_{2}^{2},
  \label{eq:gram}
\end{equation}
so $U_{0}$ preserves norms on $V$ and inner products: $\langle U_{0}u,U_{0}v\rangle=\langle u,v\rangle$ for all $u,v\in V$.\\
In particular $U_{0}$ is injective.

\emph{(ii) $U_{0}a_{\rvs}=a'_{\rvs}$ for every $\rvs \in \gB$ and not only for the basis points.}
Indeed, we can write:\\
$a_{\rvs}=\sum_{j}\lambda_{j}a_{\rvs_j}$. Then, by Eq.~\eqref{eq:ip},
\[
  \big\langle U_{0}a_{\rvs},a'_{\rvs}\big\rangle
  =\sum_{j}\lambda_{j}\big\langle a'_{\rvs_{j}},a'_{\rvs}\big\rangle
  \;\overset{\eqref{eq:ip}}{=}\;
  \sum_{j}\lambda_{j}\big\langle a_{\rvs_{j}},a_{\rvs}\big\rangle
  =\big\langle a_{\rvs},a_{\rvs}\big\rangle
  =\lVert a_{\rvs}\rVert_{2}^{2}
  \;\overset{\eqref{eq:norm}}{=}\;\lVert a'_{\rvs}\rVert_{2}^{2},
\]
while $\lVert U_{0}a_{\rvs}\rVert_{2}^{2}=\lVert a_{\rvs}\rVert_{2}^{2} =\lVert a'_{\rvs}\rVert_{2}^{2}$ by Eq.~\eqref{eq:gram} and Eq.~\eqref{eq:norm}. Hence, we obtain:
\[
  \big\lVert U_{0}a_{\rvs}-a'_{\rvs}\big\rVert_{2}^{2}
  =\lVert U_{0}a_{\rvs}\rVert_{2}^{2}
  -2\big\langle U_{0}a_{\rvs},a'_{\rvs}\big\rangle
  +\lVert a'_{\rvs}\rVert_{2}^{2}
  =\lVert a'_{\rvs}\rVert_{2}^{2}-2\lVert a'_{\rvs}\rVert_{2}^{2}
   +\lVert a'_{\rvs}\rVert_{2}^{2}=0 .
\]
Consequently, $V':=U_{0}(V)=\mathrm{span}\{a'_{\rvs}\mid\rvs\in\gB\}$ and $\dim V'=\dim V=r$.

\emph{(iii) $U_0$ has an extension to $\mathbb{R}^{\eta}$.} Let $V^{\perp}=\{\rvw\in\mathbb{R}^{\eta}\mid\langle\rvw,\rvv\rangle=0\
\forall \rvv\in V\}$, so that $\mathbb{R}^{\eta}=V\oplus V^{\perp}$ and
\[
  \dim V^{\perp}=\eta-\dim V=\eta-\dim V'=\dim V'^{\perp}.
\]
Pick any linear isometry $\iota:V^{\perp}\to V'^{\perp}$ sending an orthonormal basis of $V^{\perp}$ to one of $V'^{\perp}$ and define $U:=U_{0}\oplus\iota$,
i.e., \ $U(v+\rvw):=U_{0}v+\iota\rvw$ for $v\in V$, $\rvw\in V^{\perp}$. Since $U_{0}v\in V'$ and $\iota\rvw\in V'^{\perp}$ are orthogonal, Pythagoras applies and it gives:
\[
  \lVert U(v+\rvw)\rVert_{2}^{2}
  =\lVert U_{0}v\rVert_{2}^{2}+\lVert \iota\rvw\rVert_{2}^{2}
  =\lVert v\rVert_{2}^{2}+\lVert\rvw\rVert_{2}^{2}
  =\lVert v+\rvw\rVert_{2}^{2},
\]
so $U$ is a norm-preserving linear bijection of $\mathbb{R}^{\eta}$, that is $U\in\gO(\eta)$, and $U a_{\rvs}=a'_{\rvs}$ for every $\rvs\in\gB$ by (ii).

\paragraph{Step 4.} To conclude the proof, we show how to lift $U$ to all of $\gX$.
Consider an arbitrary $\rvx \in \gX$. By \textbf{(C2)},
$f(\rvx)\in\mathtt{aff}(f(\gB))$, so there are $\rvs_{j} \in \gB$ and
scalars $\lambda_{j}$ with $\sum_{j}\lambda_{j}=1$ and
$f(\rvx)=\sum_{j}\lambda_{j}f(\rvs_{j})$. Subtracting
$f(\rvx_{0})=\sum_{j}\lambda_{j}f(\rvx_{0})$, which is legitimate precisely
because the coefficients sum to one, gives
\begin{equation}
  a_{\rvx}=\sum_{j}\lambda_{j}a_{\rvs_{j}}\in V,
  \qquad\text{hence}\qquad
  U a_{\rvx}=U_{0}a_{\rvx}\in V'.
  \label{eq:aff}
\end{equation}
Also notice this is the only point in which the proof needs \textbf{(C2)}.

Now set $\rvw:=a'_{\rvx}-Ua_{\rvx}$. For every $\rvs \in \gB$, using
$a'_{\rvs}=Ua_{\rvs}$ from Step 3(ii), then Step 3(i), then Eq.~\eqref{eq:ip},
\[
  \big\langle \rvw, a'_{\rvs}\big\rangle
  =\big\langle  a'_{\rvx},a'_{\rvs}\big\rangle
   -\big\langle Ua_{\rvx},Ua_{\rvs}\big\rangle
  =\big\langle  a'_{\rvx},a'_{\rvs}\big\rangle
   -\big\langle a_{\rvx},a_{\rvs}\big\rangle=0 ,
\]
so $\rvw\perp V'$, the $a'_{\rvs}$ spanning $V'$. Together with
Eq.~\eqref{eq:aff} the decomposition $a'_{\rvx}=Ua_{\rvx}+\rvw$ is orthogonal
($Ua_{\rvx}\in V'$, $\rvw\in V'^{\perp}$), so by Pythagoras and Step 3(iii)
\[
  \lVert a'_{\rvx}\rVert_{2}^{2}
  =\lVert Ua_{\rvx}\rVert_{2}^{2}+\lVert\rvw\rVert_{2}^{2}
  =\lVert a_{\rvx}\rVert_{2}^{2}+\lVert\rvw\rVert_{2}^{2}.
\]
By Eq.~\eqref{eq:norm} the two outer norms coincide, whence $\rvw=0$ and
$a'_{\rvx}=Ua_{\rvx}$ for every $\rvx\in\gX$. Unfolding the
definitions of $a$ and $a'$,
\[
  f'(\rvx)=U f(\rvx)+t,
  \qquad t:=f'(\rvx_{0})-Uf(\rvx_{0}),
  \qquad \forall\,\rvx\in\gX.
\]
Repeating the argument for each $i\in[k]$ yields pairs $(U_{i},t_{i})$ with
$U_{i}\in\gO(\eta)$, i.e.\ $f_{\theta}\sim_{\gE(\eta)}f_{\theta'}$.
\hfill$\square$

\subsection{Distribution Equivalence over Equivalence Class - Lemma~\ref{lemma:detopt}}~\label{app:lemma_detopt}
\textit{Statement:} Let $p_{\theta}$ and $p_{\theta'}$ be prototypical NeSy predictors. If
$f_{\theta}\sim_{\gE(\eta)}f_{\theta'}$, then there is a family of permutations $\varrho_i$ of $[m_i]$
with $\tau_i\circ\varrho_i=\tau_i$ such that $p_{\theta}(L_i=\mu\mid\rvx)=p_{\theta'}\big(L_i=\varrho_i(\mu)\mid\rvx\big)$
for every $i\in[k]$, $\mu\in[m_i]$, $\rvx\in\gX$, and hence $p_{\theta}(\rmL=\rvm\mid\rmX)=p_{\theta'}(\rmL=\varrho(\rvm)\mid\rmX)$ with
$\varrho=(\varrho_1,\ldots,\varrho_k)$.

\textbf{Proof.} We consider two arbitrary joint prototype extractors, related by $\sim_{\gE(\eta)}$. The taxonomy $\tau$, the mode priors $\pi_{\mu}=1/h_i(|\tau_i^{-1}(\tau_i(\mu))|)$, the cluster variances $\sigma_{i}^{2}$, and the hyperparameters 
(including $\upsilon$) and the episode stream are shared.
Without this, even two predictors with identical extractors could already induce different mode distributions.

We fix $i\in[k]$ and let $U_{i}\in\gO(\eta)$, $t_{i}\in\mathbb{R}^{\eta}$ be so that
$f^{i}_{\theta'}=U_{i}f^{i}_{\theta}+t_{i}$. Both exist by hypothesis and Definition~\ref{def:orthogonal-equivalence}. 
Consider $\rvz_{i}=f^{i}_{\theta}(\rvx)$ and $\rvz'_{i}=f^{i}_{\theta'}(\rvx)$, 
and let $\rvc_{\mu}$, $\rvc'_{\mu}$ be the centroids created by the extractors $f_{\theta}^i$ and for $f_{\theta'}^i$ respectively.

By induction along the execution of Algorithm~\ref{alg:mosaic-training} the two runs take the same
branches: every branch depends on the embeddings only through distances, which are preserved by the
forward implication of Theorem~\ref{thm:proto-identifiability}; the threshold $\lambda$ is a function
of $\sigma_i,\upsilon,\rho$ and $\eta_i$ alone, with $\rho$ the spread of the prototypes and
hence invariant under $U_i$; and centroids transform according to Eq.~\eqref{eq:affine-mean}. The two
runs therefore create their prototypes in one-to-one correspondence and terminate with the same number
of them, so both label sets are $[m_i]$. Corresponding prototypes are created inside the same
annotated class (lines 5 and 13 of Algorithm~\ref{alg:mosaic-training}) and hence carry the same concept
label, so the induced bijection $\varrho_i$ of $[m_i]$ satisfies $\tau_i\circ\varrho_i=\tau_i$ and
\begin{equation}\label{eq:centroid-corr}
  \rvc'_{\varrho_i(\mu)}=U_i\rvc_{\mu}+t_i,\qquad \mu\in[m_i].
\end{equation}
Consequently, for every $\rvx\in\gX$ and every $\mu\in[m_i]$,
\begin{equation}\label{eq:same-dist}
  \big\lVert\rvz'_{i}-\rvc'_{\varrho_i(\mu)}\big\rVert_{2}^{2}
  =\big\lVert U_i(\rvz_{i}-\rvc_{\mu})\big\rVert_{2}^{2}
  =\big\lVert\rvz_{i}-\rvc_{\mu}\big\rVert_{2}^{2}.
\end{equation}
By Eq.~\eqref{eq:implicit-distribution}, the mode posterior, we also have that: 
\[
  p_{\theta}(L_i=\mu\in[m_{i}]\mid\rvx)
  =\frac{\pi_{\mu}\exp\big(-\lVert\rvz_{i}-\rvc_{\mu}\rVert_{2}^{2}/2\sigma_{i}^{2}\big)}
        {\sum_{\mu'\in[m_{i}]}\pi_{\mu'}\exp\big(-\lVert\rvz_{i}-\rvc_{\mu'}\rVert_{2}^{2}/2\sigma_{i}^{2}\big)} .
\]
The prior $\pi_{\mu}$ depends only on the taxonomy and $\sigma_{i}^{2}$ is shared: by Eq.~\eqref{eq:same-dist}, every exponent at 
numerator and denominator has the same value for the two predictors, over the same index set. The priors satisfy $\pi_{\varrho_i(\mu)}=\pi_{\mu}$, since $\tau_i\circ\varrho_i=\tau_i$ leaves
the cardinality of the mode-lift unchanged, and $\sigma_i^{2}$ is shared. Hence by
Eq.~\eqref{eq:same-dist} the numerator of $p_{\theta'}(L_i=\varrho_i(\mu)\mid\rvx)$ equals that of
$p_{\theta}(L_i=\mu\mid\rvx)$, while the two denominators coincide because $\varrho_i$ is a bijection
of $[m_i]$. Since the prototype layer predicts each mode from its own extractor, the joint posterior is obtained
coordinate-wise and the equality lifts to $p_{\theta}(\rmL=\rvm\mid\rmX)=p_{\theta'}(\rmL=\varrho(\rvm)\mid\rmX)$ with
$\varrho=(\varrho_1,\ldots,\varrho_k)$.
\hfill$\square$

\subsection{Identifiable Class Learning the Intended Semantics - Theorem~\ref{thm:intended-semantics}.}~\label{app:intended-semantics}
\textsc{Remark.} Recall we called the prototypical NeSy predictor $p_\theta$ \emph{mode-aware} when, for every
$i \in [k]$, it maintains a distinct prototype for each mode, so that its mode distribution separates
the elements of each mode-lift $\tau_i^{-1}(c)$; in terms of the mapping $\gamma_i$ induced by [\textbf{A3}], this
is the injectivity of every $\gamma_i$. On the other hand, it is called \emph{mode-blind} when it
maintains a single prototype per concept, that is when every $\gamma_i$ factors through $\tau_i$; this is
the case of the unimodal predictors above. The two notions are not exhaustive: a predictor whose
$\gamma_i$ is neither injective nor constant on the mode-lifts is \emph{partially} mode-aware, and
Theorem~\ref{thm:intended-semantics} covers it together with the mode-blind case.

\textit{Statement.} Given a dataset $\gD$ and a support set $\gS$ with complete mode coverage, 
let $p_{\theta}$ be a prototypical NeSy predictor attaining maximal log-likelihood on $\gD$.
Under [\textbf{A1,2,3}], the predictor $p_{\theta}$ is mode-aware if and only if every predictor in $[p_{\theta}]_{\gE(\eta)}$ learns the intended semantics of the data-generation process in Figure~\ref{fig:data_generation}.

\textbf{Proof.} Recall that, by Definition~\ref{def:intended-semantics}, $p_{\theta}$ learns the intended semantics whenever it is concept-grounded, $p_{\theta}(\rmC \mid \rmX) = p^{\star}(\rmG \mid \rmX)$, and mode-disentangled, $p_{\theta}(\rmL \mid \rmX) = p^{\star}(\varrho(\rmM) \mid \rmX)$, where $\varrho = (\varrho_1, \ldots, \varrho_k)$ is a family of mode permutations with $\tau_i \circ \varrho_i = \tau_i$. Since $\rmC = \tau(\rmL)$ and $\rmG = \tau(\rmM)$, mode-disentanglement implies concept-grounding, as $p_{\theta}(\rmC \mid \rmX) = p^{\star}(\tau(\varrho(\rmM)) \mid \rmX) = p^{\star}(\rmG \mid \rmX)$. 
Under \textbf{[A2]} every datapoint is written $\rvx=\phi_{\tau}(\rvm,\rvs)$ with $\phi_{\tau}$ invertible, so $\rvm$ is determined by $\rvx$~\citep{not-all-neuro-symbolic-concepts} and $p^{\star}(\rmM=\rvm'\mid\rvx)=\mathbbm{1}(\rvm'=\rvm)$ is a point mass. 
Since $\varrho$ defines a bijection, and $p^{\star}(\rmM=\rvm'\mid\rvx)=\mathbbm{1}(\rvm'=\rvm)$, it follows that 
$p^{\star}(\varrho(\rmM)=\rvm'\mid\rvx)=\mathbbm{1}(\rvm'= \varrho(\rvm))$ also is a point mass. 
Finally, recall from Appendix~\ref{app:detopt} that a deterministic optimum of $p_{\theta}(\rmL\mid\rmX)$ is realised by the nearest-centroid
assignment $\gamma \colon [m_i] \to [m_i]$, expressing the induced labelling of the modes under \textbf{[A3]}, and that
Proposition~\ref{prop:number-deterministic-optima} indexes the deterministic optima by such $\gamma$. 
Learning the intended semantics thus means assigning every datapoint to its own ground-truth mode, up to a permutation of the mode labels within each mode-lift (Definition~\ref{def:intended-semantics}).When $\tau$ restricted to $\texttt{supp}(\mathbf{M})$ is a bijection, every concept admits a single mode-lift and mode-blind and mode-aware predictors coincide: this is the unimodal regime of the \texttt{MNIST-EvenOdd} control task (Appendix~\ref{app:rq5}), in which no mode entanglement exists.

We prove separately the forward and converse implication of the claim.

\paragraph{($\Longrightarrow$) Mode-awareness implies the intended semantics is learned by all the predictors in the equivalence class.}\hfill\\
\emph{Step 1: complete mode coverage makes $\gamma$ a bijection.} By Definition~\ref{def:mode-coverage},
$\gS$ realises every mode, so for each $i \in [k]$ and each $\mu \in [m_i]$ there is a
support datapoint of mode $\mu$. Being mode-aware, $p_\theta$ maintains a distinct prototype for
each mode, i.e. $\gamma_i$ is injective by [\textbf{A3}], and an injective self-map of the finite
set $[m_i]$ is a bijection. Note that coverage is also necessary here: prototypes are created only
from support datapoints, so without it $|\im(\gamma_i)| < m_i$ and no predictor is mode-aware.

\emph{Step 2: the concept supervision confines $\gamma$ to the mode-lifts.} Every support datapoint is
concept-annotated, so complete mode coverage gives $\gS^{\mathrm{sup}}_i = [m_i]$, and since
$p_\theta$ attains maximal log-likelihood its assignment is one of the optima enumerated by
Proposition~\ref{prop:number-deterministic-optima}: $\tau_i(\gamma_i(\mu)) = \tau_i(\mu)$ for every $\mu \in [m_i]$. Hence
$\rmC = \tau(\rmL)$ carries the ground-truth concepts, i.e., $p_\theta$ is concept-grounded and free of RSs.

\emph{Step 3: the modes are recovered.} By Steps 1 and 2 each $\gamma_i$ is a permutation of $[m_i]$
with $\tau_i \circ \gamma_i = \tau_i$, that is a permutation of every mode-lift. Therefore
$p_\theta(\rmL = \rvm' \mid \rvx) = \mathbbm{1}(\rvm' = \gamma(\rvm)) =
p^\star(\gamma(\rmM) = \rvm' \mid \rvx)$, and $p_\theta$ is mode-disentangled as in Definition~\ref{def:intended-semantics}. 
Together with Step~2, $p_\theta$ learns the intended semantics.

\emph{Step 4: the property holds for the entire Euclidean class.} Let $p_{\theta'} \in
[p_\theta]_{\gE(\eta)}$. By Lemma~\ref{lemma:detopt}, there exists a family of permutations $\varrho$ for which 
$p_{\theta'}(\rmL \mid\rmX) = p_\theta(\varrho(\rmL) \mid \rmX)$, and Steps~2 and~3 apply to each member of the class, since $\tau_i \circ \varrho_i = \tau_i$.

\paragraph{($\Longleftarrow$) The equivalence class attaining intended semantics implies mode-awareness.}
We prove the contrapositive. If $p_\theta$ is not mode-aware then, by [\textbf{A3}], $\gamma_i$ is not injective for some
$i \in [k]$: there are $\mu \neq \mu'$ in $[m_i]$ with $\gamma_i(\mu) = \gamma_i(\mu')$, so the
datapoints of the two modes are assigned to one and the same prototype and the partition of
$\gX$ induced by $\rmL$ is strictly coarser than the one induced by $\rmM$. A
coarser partition is not the image of a finer one under any permutation, so no permutation of the
modes satisfies $p_\theta(\rmL \mid \rmX) = p^\star(\varrho(\rmM) \mid \rmX)$: $p_\theta$ is mode-entangled and does not learn the intended semantics (Definition~\ref{def:intended-semantics}); by Lemma~\ref{lemma:detopt} the same holds for every predictor in
$[p_\theta]_{\gE(\eta)}$. Mode-blind predictors are the special case in which $\gamma_i$
factors through $\tau_i$, and they fail to be mode-aware exactly when the taxonomy is not a
bijection; the claim for the case of partially mode-aware predictors is proved through the same argument.
\hfill$\square$

\subsubsection*{Mode Entanglement of mode-blind Predictors - Corollary~\ref{cor:unidentifiability}.}

\textit{Statement.} In the same settings of Theorem~\ref{thm:intended-semantics}, assume the taxonomy to be \emph{non-degenerate}, 
that is $|\tau_i^{-1}(c)| \ge 2$ for at least one $i \in [k]$ and one $c \in [h_i]$. Under \textbf{[A1,2,3]}, 
if $p_\theta$ is mode-blind then its set of deterministic optima has cardinality $\prod_{i \in [k]} \prod_{c \in [h_i]} |\tau_i^{-1}(c)|$, and every one of them is mode-entangled,
regardless the mode coverage.

\textbf{Proof.} Being mode-blind, $p_\theta$ maintains a single prototype per concept, built by Eq.~\eqref{eq:init-clusters} 
from the concept $c$ annotated support points, and the episode loss in Algorithm~\ref{alg:mosaic-training}(c) is minimised exactly when every query
point is nearest to the centroid of its own annotated concept. By [\textbf{A3}] the nearest prototype of
a datapoint depends on it only through its mode, so at maximal log-likelihood the assignment factors
through the taxonomy:
\begin{equation}\label{eq:factor}
  \gamma_i = \omega_i \circ \tau_i, \qquad
  \omega_i : [h_i] \to [m_i] \quad \text{with} \quad \tau_i(\omega_i(c)) = c ,
\end{equation}
one $\omega_i$ per coordinate $i$, selecting the mode that labels the prototype of each concept. Distinct
families $(\omega_i)_{i \in [k]}$ give distinct assignments $\gamma$, and every family is optimal,
since the concepts they induce are the ground-truth ones. For each $i$ there are $\prod_{c \in [h_i]}
|\tau_i^{-1}(c)|$ choices of $\omega_i$, which in turn gives
\begin{equation*}
  \#\{\text{deterministic optima of } p_\theta(\rmL \mid \rmX)\}
  = \prod_{i \in [k]} \prod_{c \in [h_i]} |\tau_i^{-1}(c)| .
\end{equation*}
Each $\gamma_i = \omega_i \circ \tau_i$ is constant on every mode-lift, hence non-injective as soon as
some lift contains two modes. Under the non-degeneracy assumption this happens for at least one $i$
and one $c$, so no family $(\omega_i)_{i \in [k]}$ yields an injective $\gamma$, no permutation of the
modes repairs the resulting partition (cf. Definition~\ref{def:intended-semantics}), and all of the counted optima are mode-entangled.
Since every counted $\gamma$ is non-injective, by Theorem~\ref{thm:intended-semantics} 
none of them learns the intended semantics, which is therefore unattainable for a mode-blind predictor, even though every counted optimum is concept-grounded.
\hfill$\square$

\section{MOSAIC training details}\label{app:training-details}
MOSAIC training algorithm is shown in Algorithm~\ref{alg:mosaic-training}.
For every prototypical extractor $f^i$,  Lines 2--6 carry out the mode-blind initialisation in 
Eq.~(\ref{eq:init-clusters}): $l_i$ concepts and a disjoint support/query split $(\hat{\gS}_c, \gQ_c)$ per concept are sampled. One initial mode $\mu$ is created per concept with $\rvc_\mu$ set to the mean embedding of $\hat{\gS}_c$ and $\tau(\mu) = c$. The active set $\gA_i$ tracks every mode created,
across both this initialisation and the following discovery step. Following~\citet{imp},
Line 7 instantiates the threshold $\lambda_i$ of Eq.~\eqref{eq:lambda}: $\rho$ is estimated as the empirical variance of the class means, and $\sigma_i^2$ is the (learned) cluster variance shared by all modes for the considered extractor $i$. Lines~9--17 then run mode discovery: for each support point
$\rvx$ whose concept is $c$, we measure its distance to the \emph{nearest} existing prototype carrying the label of the same concept only, and build a new mode centred at $\rvz_i = f^i_\theta(\rvx)$ if and only if that distance exceeds $\lambda_i$. This is the Chinese-restaurant-process step~\citep{aldous1985exchangeability}: $\lambda_i$ plays the role of a data-driven ``new table'' threshold, controlled through the concentration hyperparameter $\upsilon$, so the number of modes discovered per concept is inferred rather than fixed, and no mode-level annotation is
ever used to decide where a new mode is placed. If at least one new mode was created (line~18), every support point's responsibility is recomputed as the normalised Gaussian density of $\rvz_i = f^i_\theta(\rvx)$ under the modes of its own concept (line~22, c.f. Eq.~\eqref{eq:implicit-distribution}). Every mode centroid $\rvc_\mu$ for $\mu \in \gA_i$ is then re-estimated as the responsibility-weighted mean of the support embeddings (lines~25--27). Lines~29--37 score the query set. 

For a query point $\rvx \in \gQ_c$ and every concept $c'$ in the episode, $\mu^\star_{c'}(\rvx)$ is the closest mode belonging to $c'$: as in \citet{imp}, 
we adopt \emph{mode masking} so as not to penalise multiple modes per concept: the \emph{episode} loss is formed so
that it only ever pulls $\rvz_i$ towards the mode that already explains $\rvx$ best,
never towards every mode of its concept simultaneously. The resulting term is a softmax cross-entropy over concepts (c.f. Eq.~\eqref{eq:explicit-distribution-logsumexp}) with $-\|\rvz_i - \rvc_{\mu^\star_{c'}(\rvx)}\|_2^2/2\sigma_i^2$ standing in for the logit of concept $c'$. 

Finally, line~39 accounts the NeSy loss $\gL^{\mathrm{NeSy}}(\mathbf y,\know)$ for every
$(\rvx,\rvy)\in\gD$, evaluated against the soft-marginal concept distribution of
Eq.~(\ref{eq:explicit-distribution}) rather than the arg-max modes used for the episode loss
above: this is what lets gradients flow back into every mode of a wrongly-predicted concept in
proportion to its current responsibility $\hat y_\mu$, exactly as characterised by
Theorem~\ref{thm:embedding-update}. 
\begin{algorithm}[p]
\caption{MOSAIC training episode loss. $l_i$ is the number of classes sampled per
set $[h_i]$ and episode; $s_i$ (resp.\ $q_i$) the number of support (resp.\
query) examples per concept; $\lambda$ the threshold in Eq.~\ref{eq:lambda};
$\sigma^2_i$ the shared cluster variance. Each mode $\mu$ carries a
centroid $\rvc_\mu$ and a label $\tau(\mu)\in[h_i]$; $\gA_i$ is the
active set of modes for extractor $i$, tracking the modes created in the episode.} 
\label{alg:mosaic-training}
\begin{algorithmic}[1]
\Require (i) Dataset $\gD$, (ii) support set $\gS_c$ for every concept $c$, (iii) knowledge $\know$.
\Ensure Loss $\gL$ for a randomly generated training episode.
\State $\gL \gets 0$
\State $\gE \gets \textsc{RandomSample}([h_i], l_i)$;\quad $\gA_i \gets \emptyset$
        \Comment{Select labelled concepts; init.\ mode set}
\For{$c$ in $\gE$}
        \Comment{\textbf{(a) Create one initial mode per concept}}
    \State $\hat{\mathcal{S}}_c \gets \textsc{RandomSample}(\gS_c, s_i)$;\quad
           $\gQ_c \gets \textsc{RandomSample}(\gS_c \setminus \hat{\gS}_c, q_i)$
    \State new mode $\mu$: $\;\mathbf{c}_\mu \gets \tfrac{1}{s_i}\!\sum_{\mathbf{x}\in\hat{\mathcal{S}}_c} f^i_\theta(\mathbf{x})$;\quad
           $\tau(\mu)\gets c$;\quad $\gA_i \gets \gA_i \cup \{\mu\}$
\EndFor
\State Estimate $\lambda$ as in Eq.~\eqref{eq:lambda}
        \Comment{Infer the number of modes using infinite mixtures}
\State $\texttt{created} \gets \texttt{False}$
\For{$c$ in $\mathcal{E}$}
    \For{$\mathbf{x}$ in $\hat{\mathcal{S}}_c$}
        \State $\mathbf{z}_i \gets f^i_\theta(\mathbf{x})$
        \If{$\min_{\mu\in\tau^{-1}(c)}\|\mathbf{z}_i - \mathbf{c}_\mu\|_2^2 > \lambda$}
                \Comment{Threshold exceeded}
            \State new mode $\mu^\star$: $\;\mathbf{c}_{\mu^\star}\gets \mathbf{z}_i$;\quad
                   $\tau(\mu^\star)\gets c$;\quad $\gA_i \gets \gA_i \cup \{\mu^\star\}$
            \State $\texttt{created} \gets \texttt{True}$
        \EndIf
    \EndFor
\EndFor
\If{$\texttt{created}$}
    \For{$c$ in $\mathcal{E}$}
        \For{$\mathbf{x}$ in $\hat{\mathcal{S}}_c$}
                \Comment{\textbf{(b) Compute soft assignment and mode update}}
            \State $\mathbf{z}_i \gets f^i_\theta(\mathbf{x})$
            \State $z_{\mathbf{x},\mu} \gets \dfrac{\mathcal{N}(f^i_\theta(\mathbf{x});\,\mathbf{c}_\mu,\sigma^2_i\mathbf{I})}
                    {\sum_{\mu'\in\tau^{-1}(c)}\mathcal{N}(f^i_\theta(\mathbf{x});\,\mathbf{c}_{\mu'},\sigma^2_i\mathbf{I})}$
                   \;\; for all $\mu\in\tau^{-1}(c)$
        \EndFor
    \EndFor
    \For{$\mu \in \gA_i$}
        \State $\mathbf{c}_\mu \gets \big(\textstyle\sum_{\mathbf{x}} z_{\mathbf{x},\mu}\, f^i_\theta(\mathbf{x})\big)
               \big/ \big(\textstyle\sum_{\mathbf{x}} z_{\mathbf{x},\mu}\big)$
    \EndFor
\EndIf
\For{$c$ in $\mathcal{E}$}
        \Comment{\textbf{(c) Compute masked query loss}}
    \For{$\mathbf{x}$ in $\mathcal{Q}_c$}
        \For{$c' \in \mathcal{E}$}
        \State $\mu^\star_{c'}(\mathbf{x}) \gets \argmax_{\mu\in\tau^{-1}(c')} \;
        \Big(-\tfrac{\|f^i_\theta(\mathbf{x})-\mathbf{c}_\mu\|_2^2}{2\sigma^2_i}\Big)$
        \EndFor
        \State $\mathbf{z}_i \gets f^i_\theta(\mathbf{x})$
        \State $\displaystyle \mathcal{L} \gets \mathcal{L} + \frac{1}{l_i q_i}\Bigg[
               \log\!\!\sum_{c'\in\mathcal{E}}\!\!\exp\!\Big(\!-\tfrac{\|\mathbf{z}_i-\mathbf{c}_{\mu^\star_{c'}(\mathbf{x})}\|_2^2}{2\sigma^2_i}\Big)
               + \tfrac{\|\mathbf{z}_i-\mathbf{c}_{\mu^\star_c(\mathbf{x})}\|_2^2}{2\sigma^2_i}
               \Bigg]$
               \Comment{$\star$: closest class cluster}
    \EndFor
\EndFor
\For{$(\mathbf{x},\mathbf{y})\in\mathcal{D}$}
    \State $\mathcal{L} \gets \mathcal{L} + \mathcal{L}^{\text{NeSy}}(\mathbf{y},\know)$
            \Comment{\textbf{(d) NeSy training with soft marginalization over all clusters}}
\EndFor
\end{algorithmic}
\end{algorithm}
\section{Experimental Appendix}\label{app:experimental-setup-general}

\subsection{Task, Models and Metrics Details}\label{app:task-details}

The task \texttt{Omniglot-EvenOdd} generalises \texttt{MNIST-EvenOdd}~\citep{rs-bench} to multiple modes per concept, building on \texttt{Omniglot}~\citep{omniglot}. We will release the benchmark under the CC-BY-SA 4.0 license, and the code under the BSD 3 license. \texttt{BDD-OIA} belongs to the benchmark suite of~\citet{rs-bench} and is distributed under the CC-BY-SA 4.0 license. 
We provide below the details of each task.

(i) \texttt{Omniglot-EvenOdd} features pairs of handwritten Omniglot characters labelled with their sum (task label): the concept is the digit $0$--$9$ assigned to the alphabet a character belongs to, while the modes are the characters realising it, so that every concept is spread over tens of visually disjoint modes. For example, in the 40-alphabet split described below, given $\rvx = (\digit{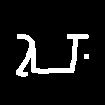}, \digit{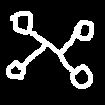})$ the two characters belong to the \texttt{Alphabet of the Magi} and to \texttt{Angelic}, whose digits are $2$ and $0$, so that their sum is $2$.
As in \texttt{MNIST-EvenOdd}, only same-parity pairs are observed, which alone admits $49$ RSs~\citep{not-all-neuro-symbolic-concepts}, while the number of deterministic optima at the level of the modes follows from Proposition~\ref{prop:number-deterministic-optima}.
We consider two configurations of increasing mode multiplicity. In the 10-alphabet split, one alphabet is assigned to each digit. The 40-alphabet split retains all the Omniglot alphabets with $\geq$10 characters and maps each of them to the digit given by its alphabet index modulo $10$.
In this way, multiple alphabets collide onto each digit, and the space of character-level modes is far larger and more entangled than in the 10-alphabet split. Table~\ref{tab:omniglot-alphabet-digit-map} and Table~\ref{tab:omniglot-alphabet-digit-map-40alpha} report the exact alphabet-to-digit assignments of the 10- and 40-alphabet splits, respectively, and Table~\ref{tab:omniglot-evenodd-ex_datapoints} lists all the possible training combinations and their labels in the 10-alphabet split. Following~\citet{imp}, the labelled images are augmented with rotations by multiples of $90^\circ$: as each rotation yields a visually distinct realisation of a character, the rotation augmentation defines new modes for MOSAIC to discover. Notice how the same concept (e.g., digit $6$, resp.\ digit $9$) is realised by a visually distinct character every time it recurs across pairs: differently from \texttt{MNIST-EvenOdd}, where the appearance of a digit is fixed, a mode-blind predictor cannot tell these instances apart from concept supervision alone. Overall, the training set contains 6720 datapoints, the validation set 1920, and the test set 960.
\begin{table}[htbp]
    \centering
    \caption{Alphabet-to-digit mapping used in the 10-alphabet \texttt{Omniglot-EvenOdd} split (Table~\ref{tab:omniglot-evenodd-ex_datapoints}).}
    \label{tab:omniglot-alphabet-digit-map}
    \begin{tabular}{lc}
    \toprule
        Alphabet & Digit \\
    \midrule
        \textit{Angelic} & $0$ \\
        \textit{Grantha} & $1$ \\
        \textit{N'Ko} & $2$ \\
        \textit{Aurek-Besh} & $3$ \\
        \textit{Japanese (hiragana)} & $4$ \\
        \textit{Malay (Jawi -- Arabic)} & $5$ \\
        \textit{Asomtavruli (Georgian)} & $6$ \\
        \textit{Sanskrit} & $7$ \\
        \textit{Ojibwe Canadian (Aboriginal Syllabics)} & $8$ \\
        \textit{Korean} & $9$ \\
    \bottomrule
    \end{tabular}
\end{table}
\begin{table}[htbp]
    \centering
        \caption{Pairs of digits and their label available in \texttt{Omniglot-EvenOdd} (10-alphabet split). The alphabet realising each digit is fixed, but the specific character sampled to realise a recurring digit (here digits $6$ and $9$) changes across pairs, since each concept is spread over many modes.}
    \label{tab:omniglot-evenodd-ex_datapoints}
    \begin{tabular}{l c l c}
    \toprule
        Example Pair & Label & Example Pair & Label\\
    \midrule
    $(\digit{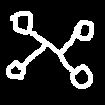}, \digit{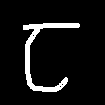})$ & $6$ & $(\digit{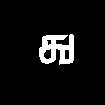}, \digit{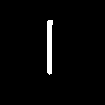})$ & $6$ \\
    $(\digit{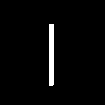},\digit{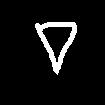})$ & $10$ & $(\digit{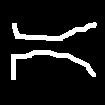},\digit{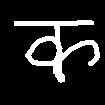})$ & $10$ \\
    $(\digit{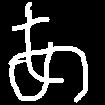},\digit{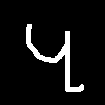})$ & $10$ & $(\digit{images/omniglot_chars/digit1_grantha.png},\digit{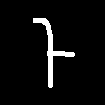})$ & $10$ \\
    $(\digit{images/omniglot_chars/digit4_hiragana.png},\digit{images/omniglot_chars/digit8_ojibwe.png})$ & $12$ & $(\digit{images/omniglot_chars/digit3_aurekbesh.png}, \digit{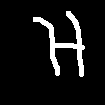})$ & $12$ \\
    \bottomrule
    \end{tabular}
\end{table}

\begin{table}[htbp]
    \centering
    \caption{Alphabet-to-digit mapping used in the 40-alphabet \texttt{Omniglot-EvenOdd} split. Digit $=$ alphabet index modulo 10, where the alphabet index (shown in parentheses) follows order of first appearance in the Vinyals training split; only the 33 alphabets with $\geq$10 characters survive the split's filtering. Multiple alphabets collide onto the same digit, so every concept is realised by several visually disjoint modes at the alphabet level alone, on top of the many characters within each alphabet.}
    \label{tab:omniglot-alphabet-digit-map-40alpha}
    \begin{tabular}{cl}
    \toprule
        Digit & Colliding Alphabets (alphabet index) \\
    \midrule
        $0$ & \textit{Angelic} (0), \textit{Arcadian} (10), \textit{Burmese} (20), \textit{Tifinagh} (30) \\
        $1$ & \textit{Grantha} (1), \textit{Greek} (11), \textit{Avesta} (21), \textit{Latin} (31) \\
        $2$ & \textit{N'Ko} (2), \textit{Alphabet of the Magi} (12), \textit{Gujarati} (22), \textit{Inuktitut} (32) \\
        $3$ & \textit{Aurek-Besh} (3), \textit{Blackfoot}  (13), \textit{Ge'ez} (23) \\
        $4$ & \textit{Japanese} (4), \textit{Futurama} (14), \textit{Syriac (24)} \\
        $5$ & \textit{Malay} (5), \textit{Gurmukhi} (15), \textit{Atlantean (25)} \\
        $6$ & \textit{Asomtavruli} (6), \textit{Tagalog} (16), \textit{Japanese (katakana)} (26) \\
        $7$ & \textit{Sanskrit} (7), \textit{Anglo-Saxon Futhorc} (17), \textit{Balinese} (27) \\
        $8$ & \textit{Ojibwe} (8), \textit{Braille} (18), \textit{Atemayar Qelisayer} (28) \\
        $9$ & \textit{Korean} (9), \textit{Cyrillic} (19), \textit{Glagolitic} (29) \\
    \bottomrule
    \end{tabular}
\end{table}

Finally, we retain \texttt{MNIST-EvenOdd}~\citep{rs-bench} itself as a unimodal control: there $\tau$ is a bijection and every concept admits a single mode-lift, so a mode-aware predictor is expected to recover its mode-blind counterpart.

(ii) \texttt{BDD-OIA}~\citep{Xu_2020_CVPR} is an autonomous driving task built on $\sim\!\!22.5$k real-world frames from BDD-100k~\citep{BDD100k}, where the goal is to correctly classify the reasons (concepts) behind the action taken by the ego-vehicle (task label, one or more of \{{\sl MoveForward}, {\sl Stop}, {\sl TurnLeft}, {\sl TurnRight}\}) among 21 possible concepts, related to the action and to each other through a background knowledge $\know$ of concept-to-concept and concept-to-action rules (e.g.\ $\text{{\sl Person}} \vee \text{{\sl RedLight}} \to \text{{\sl Stop}}$). Frames are pre-processed into 2048-dimensional embeddings via a Faster-RCNN backbone~\citep{fasterRCNN}, following~\citep{sakamura2022}. Here multiple modes naturally occur: a single concept such as \textit{``Obstacle on the right lane''} is realised by parked cars, cyclists, pedestrians or road barriers, and the corresponding modes are latent and never annotated. The dataset is further challenging due to heavy concept class imbalance, label noise (e.g.\ frames occasionally labelled with the mutually-exclusive {\sl MoveForward} and {\sl Stop}), loss of temporal context between consecutive frames, and single frames sometimes lacking the surrounding context needed to tell whether a visible concept (e.g.\ a pedestrian) is actually the cause of the labelled action. We refer to the experimental Appendix C.2.5 of~\citep{not-all-neuro-symbolic-concepts} for the complete specification of $\know$ and we provide here an example:
$$
\begin{aligned}
& \text{{\sl RedLight}} \to \neg \text{{\sl GreenLight}}, \\
& \neg \text{{\sl Car}} \vee \text{{\sl Person}} \vee \text{{\sl Rider}} \vee \text{{\sl OtherObstacle}} \leftrightarrow \text{{\sl RoadClear}}, \\
& \text{{\sl GreenLight}} \vee \text{{\sl Follow}} \vee \text{{\sl RoadClear}} \to \text{{\sl MoveForward}}.\\
\end{aligned}
$$

\paragraph{Models.}
For all tasks, we consider DeepProbLog (DPL)~\citep{manhaeve2018deepproblog}, Semantic Loss (SL)~\citep{xu2018semantic}, Scallop~\citep{scallop}, CTSketch~\citep{ctsketch} and the coherent-by-construction CCN+~\citep{giunchiglia2024ccn+}. We integrate each of them with MOSAIC and compare against (i) the same reasoning layers equipped with mode-blind prototypes (PNet)~\citep{r4rr}, and (ii) the mitigation strategies of~\citet{not-all-neuro-symbolic-concepts, r4rr}, namely concept supervision (C), pretraining (PRE), mode-entropy regularisation (E) and reconstruction (R), alone and combined. On \texttt{Omniglot-EvenOdd}, where the modes are known, the NeSy baselines are mode-aware by construction: their neural backbones have one output slot per ground-truth mode, i.e., they are given the number of modes that MOSAIC has to discover from the data. Accordingly, C and PRE act at the concept level, while E and R act at the mode level. On \texttt{BDD-OIA}, where the modes are unknown, we follow the implementation of~\citet{rs-bench}. Finally, to assess whether encoder capacity can improve concept grounding as much as mode-awareness, we also equip the mode-blind prototypes with a ResNet12 backbone~\citep{resnet}, while MOSAIC retains the standard four-block convolutional extractor of~\citet{proto-origin}.

\paragraph{Metrics.}
Following~\citet{r4rr}, we measure accuracy and macro F1-score wrt.\ both final labels and concepts, denoted resp.\ as Acc(Y), F1(Y), Acc(C) and F1(C), together with the concept collapse Cls(C), i.e.,\ the fraction of concepts that the predictor never assigns.
On \texttt{Omniglot-EvenOdd} we additionally report two references: a random classifier, which predicts each concept uniformly at random and independently of the input, as a chance-level floor; and Infinite Mixture Prototypes (IMP)~\citep{imp} trained on the concept-labelled episodes only (i.e., Lines 1--37 of Algorithm~\ref{alg:mosaic-training}), which isolates the contribution of the symbolic loss encoding the background knowledge.
To quantify mode entanglement on \texttt{Omniglot-EvenOdd}, where the ground-truth modes (the characters) are known, we map each test image of the $i$-th concept to its mode slot $\gamma_i(\rvx)$, i.e., the nearest prototype for prototypical predictors and the highest-scoring mode slot for the NeSy baselines. We then report: (i) the mode purity, i.e., the fraction of test images belonging to the most frequent ground-truth mode of their slot; (ii) the MEnt-rate $1 - |\mathrm{im}(\hat\gamma_i)|/m_i$, where $\hat\gamma_i$ maps each mode to its most frequent slot, i.e., the fraction of modes colliding onto the slot of another mode; and (iii) the percentage of test images in MEnt whose concept (C-MEnt), resp.\ concept and label (CY-MEnt), is still predicted correctly, which quantifies how often MEnt goes unnoticed by the standard metrics. The MEnt analysis is carried out at the level of the characters, without rotation augmentation. Indeed, a model mapping all the orientations of a character onto a single prototype has learned rotation invariance, which is the desired behaviour, whereas a rotation-level ground truth would count it as mode entanglement. The two levels of granularity thus serve two different purposes: rotated characters are modes MOSAIC can discover from the support set, while characters are the modes against which entanglement is measured. On \texttt{BDD-OIA}, where no ground-truth mode identity exists, we report instead the mode usage statistics of Table~\ref{tab:bddoia-mode-usage} as a proxy, namely the share of the most used prototype, the normalised usage entropy and the number of effective prototypes.

\subsection{Experimental Setup}\label{app:experimental_setup}

\paragraph{Models.} We consider DeepProbLog (DPL)~\citep{manhaeve2018deepproblog}, Semantic Loss (SL)~\citep{xu2018semantic}, Scallop~\citep{scallop}, CTSketch~\citep{ctsketch} and coherent-by-construction CCN+~\citep{giunchiglia2024ccn+}. In \texttt{Omniglot-EvenOdd} the neural encoder of each baseline has the right number of modes slots \emph{by design}, while the same information is hidden to MOSAIC that has to learn it. For \texttt{BDDOIA} we follow the implementation of~\citet{rs-bench}. We then integrate each of reasoning layers with the existing mitigation strategies (specialised at the mode-level when possible) and combinations thereof, together with mode-blind prototypes and MOSAIC. During training only a handful of examples carry \emph{concept} labels and the rest are labeled with the task label alone, i.e., the RS-prone setting.

\paragraph{Tasks.} (i) \texttt{Omniglot-EvenOdd}: the mode-aware variant of \texttt{MNIST-EvenOdd}~\citep{rs-bench} we introduce. Inputs are pairs of \texttt{Omniglot}~\citep{omniglot} characters (modes) labelled with the sum (task label) of the digits associated to their alphabets (concepts). Only pairs where both digits are even or odd are present. In the $10$ (resp. $40$) alphabets split each alphabet (resp. $4$ alphabets) corresponds to the same digit from $0$ to $9$. (ii) \texttt{BDD-OIA}~\citep{Xu_2020_CVPR}: an autonomous driving task that proposes frames each featuring reasons (concepts, whose modes are unknown) causing the ego-vehicle to undertake an action, i.e., the task label.

\paragraph{Metrics.} As in~\citet{r4rr}, we measure accuracy and F1 macro scores wrt. concepts and the task final label ---
denoted resp. as Acc(C), F1(C), Acc(Y) and F1(Y) --- together with the concept collapse Cls(C), i.e.,\ the fraction of concepts the predictor never assigns.
To quantify MEnt, let $\{(x_n,\mu_n)\}_{n=1}^{N}$ be the test images of the $i$-th concept with their ground-truth mode $\mu_n\in[m_i]$;
we map test images to their \emph{mode slot} $\gamma_i(x)$ — namely, the nearest prototype for prototypical models and the highest-scoring mode slot for baselines — and report the mode purity, i.e.\ $\frac{1}{N}\sum_{u}\max_{\mu}|\{n:\gamma_i(x_n)=u,\mu_n=\mu\}|$, the MEnt-rate
$1-|\mathrm{im}(\hat\gamma_i)|/m_i$, where $\hat\gamma_i$ maps each mode to its most frequent slot, and CY-MEnt, the fraction of images
of colliding modes whose concept and label are both correctly predicted. We evaluate every model over 10 and 5 seeds for \texttt{Omniglot-EvenOdd} and \texttt{BDD-OIA} resp.

\paragraph{Neural Architectures}
As backbone concept extractors for the NeSy baselines we use the architectures of~\citet{rs-bench}; on \texttt{Omniglot-EvenOdd}, their output layer has one slot per ground-truth mode (see \emph{Models} above).
As prototypical extractor for \texttt{Omniglot-EvenOdd} (and for the unimodal control \texttt{MNIST-EvenOdd}, Appendix~\ref{app:rq5}) we use the same four-block convolutional network as~\citep{proto-origin}: a first $1\times64$ block followed by three $64\times64$ blocks, each consisting of a $3\times3$ convolution, batch normalisation~\citep{batch-normalization}, a ReLU and a $2\times2$ max-pooling, yielding a $64$-dimensional embedding. One such extractor is shared across both pairing coordinates $i=1$ and $i=2$. For the encoder-capacity experiment (Appendix~\ref{app:rq4}) we replace it with a ResNet12~\citep{resnet} in PNet only, leaving MOSAIC's extractor unchanged.

For \texttt{BDD-OIA}, each frame is processed following~\citep{sakamura2022} into a 2048-dimensional embedding via a Faster-RCNN backbone pre-trained on MS-COCO and fine-tuned on BDD-100k~\citep{BDD100k}. We employ 21 separate prototypical extractors, one per concept, each a single linear layer mapping the 2048-dimensional embedding to a 256-dimensional space, followed by batch normalisation and ReLU.

\paragraph{Evaluation Protocol} Prototypical predictors (PNet, IMP and MOSAIC) are support-conditioned: at inference, prototypes are estimated from a labelled support set and each query is classified by its distance to them. Differently from the standard evaluation of prototypical networks~\citep{proto-origin, imp}, which draws the test-time supports from the evaluated split, we estimate the prototypes from a held-out training support set, i.e., a labelled support set drawn from the training distribution but disjoint from the one used during training. Hence, the test-time prototypes are never built from the supports seen during episodic training, and no support datapoint is ever scored as a query. PNet and MOSAIC receive exactly the same held-out supports, and all the models, including the NeSy baselines and the mitigation strategies, are scored on the same test queries.

\paragraph{Hyperparameters}
All \texttt{Omniglot-EvenOdd} experiments are run across ten seeds ($0$, $128$, $256$, $512$, $1024$, $2048$, $4096$, $8192$, $16384$, $32768$); \texttt{BDD-OIA} across five seeds ($0$--$4$). Prototype extractors are trained with RMSprop ($\text{lr}=10^{-3}$, $\alpha=0.9$, $\text{eps}=10^{-10}$, no momentum) and a step learning-rate schedule (halved every $10$ epochs), shared by both tasks. \texttt{Omniglot-EvenOdd} trains for up to $50$ epochs of $1000$ episodes each; \texttt{BDD-OIA} for up to $40$ epochs of $100$ episodes each, with early stopping (patience $15$). The CRP concentration $\upsilon$ (Eq.~\ref{eq:lambda}) is $0.1$ for \texttt{Omniglot-EvenOdd} and $0.75$ for \texttt{BDD-OIA}. Per-concept encoders on \texttt{BDD-OIA} use Adam with the same step schedule. 

For \texttt{Omniglot-EvenOdd}, mitigations are trained with $\mathcal{L} = \mathcal{L}_{\mathrm{cls}} +
\gamma\left(w_{\mathrm{rec}}\mathcal{L}_{\mathrm{rec}} + w_{\mathrm{e}}\mathcal{L}_{\mathrm{e}} + w_{\mathrm{c}}\mathcal{L}_{\mathrm{c}}\right)$
across all five NeSy baselines (DeepProbLog, Semantic Loss, CTSketch, Scallop, CCN+), each with a
corresponding reconstruction variant $\mathrm{R}$; $\mathrm{PRE}$ composes independently of the loss and adds encoder pretraining on the same support set pool constructed for the prototypical NeSy models. 
This is a $2$-shot support pool and pretraining proceeds with Adam,
$\mathrm{lr}=10^{-3}$, weight decay $10^{-4}$, \texttt{ReduceLROnPlateau} with patience $3$/factor $0.5$ and early stopping patience $5$.
DeepProbLog, CTSketch, and Scallop share coefficients $\beta_{\mathrm{KL}}=2$, $w_{\mathrm{rec}}=1$,
$w_{\mathrm{e}}=0.5$, $w_{\mathrm{c}}=1$ and the tuned schedule $(\mathrm{lr},\gamma) = (10^{-3},5)$ for the baseline, $(5\times10^{-3},1)$ for
$\mathrm{R}$, $(5\times10^{-4},1)$ for $\mathrm{E}$, $(5\times10^{-3},0.1)$ for $\mathrm{C}$, $(1\times10^{-3},2)$ for
$\mathrm{C}{+}\mathrm{E}$, $(5\times10^{-3},1)$ for $\mathrm{R}{+}\mathrm{E}$, $(1\times10^{-3},0.1)$ for $\mathrm{R}{+}\mathrm{C}$, and $(5\times10^{-3},1)$ for $\mathrm{R}{+}\mathrm{C}{+}\mathrm{E}$. Semantic Loss and CCN+ instead share $\beta_{\mathrm{KL}}=0.1$,
$w_{\mathrm{rec}}=0.1$, $w_{\mathrm{e}}=2$, $w_{\mathrm{c}}=5$ and the schedule $(\mathrm{lr},\gamma) = (10^{-3},5)$ for the baseline,
$(5\times10^{-3},1)$ for $\mathrm{R}$, $\mathrm{E}$, and $\mathrm{C}$ individually, and $(5\times10^{-3},2)$ for every two- and three-term
combination ($\mathrm{C}{+}\mathrm{E}$, $\mathrm{R}{+}\mathrm{E}$, $\mathrm{R}{+}\mathrm{C}$, $\mathrm{R}{+}\mathrm{C}{+}\mathrm{E}$). Concept supervision $\mathrm{C}$ uses $c_{\mathrm{sup}}=1.0$ on digits $\{4,9\}$ (a $6.33\%$ annotation budget) for all five backbones.
For \texttt{BDD-OIA}, mitigations on both the \texttt{DPL}  and \texttt{CCN+} share $n_{\mathrm{epochs}}=40$, early stopping patience $15$ (selection metric: binary F1), Adam with $\mathrm{lr}=10^{-3}$, batch size $64$, an exponential decay schedule ($\mathrm{exp\_decay}=0.9$), and a uniform mitigation weight $\gamma=1$ with KL weight $\beta=0.99$; negative concept examples are sampled at the dataset's natural per-concept imbalance ratio with no capping. 
The same mitigation definitions apply to both backbones: $\mathrm{C}$ applies concept supervision with $c_{\mathrm{sup}}=0.5$ restricted to $4$ concepts (\textit{Green light}, 
\textit{Red light}, \textit{Car}, \textit{Pedestrian}); $\mathrm{C}(\mathrm{S})$ applies that same supervised loss only on the fixed support-set pool, reapplied every epoch; $\mathrm{PRE}$ pretrains the encoder on the support pool for up to $50$ epochs (patience $5$) once before training under the distant symbolic supervision; $\mathrm{E}$ sets the entropy weight $w_{\mathrm{e}}=1$ (vs.\ $w_{\mathrm{e}}=0$ when absent).

\paragraph{Computing Infrastructure} All the experiments run on a machine equipped with the following:
\begin{itemize}
    \item AMD EPYC 9334 32-Core Processor, 32 Cores, 64 Threads (per socket, 2 sockets, 128 threads total);
    \item 3 NVidia RTX 4500 Ada Generation GPUs, 24 GB GDDR6 each.
\end{itemize}
whose operating system is Red Hat Enterprise Linux 9.8 (Plow) and CUDA Version 12.4.
For realizing the code of our experiments we used Python 3.11.15 and PyTorch 2.6.0.

\section{Additional Experiments}\label{app:experimental-details-omniglot}

\subsection{RQ.1: Can MOSAIC avoid Reasoning Shortcuts and Mode Entanglement?}\label{app:rq1}

Tables~\ref{tab:omniglot-dpl-10alpha}--\ref{tab:omniglot-ctsketch-allalpha} report the complete \texttt{Omniglot-EvenOdd}
results for the five NeSy reasoning layers on both the 10- and 40-alphabet splits, and Tables~\ref{tab:bddoia-ccnplus-s5}--\ref{tab:bddoia-dpl-s20}
the complete \texttt{BDD-OIA} results for every support size. Tables~\ref{tab:omniglot-ccn-10alpha-irs}--\ref{tab:omniglot-ctsketch-40alpha-irs} report mode purity and mode entanglement on \texttt{Omniglot-EvenOdd} for every model and mitigation strategy, and Table~\ref{tab:bddoia-mode-usage} the mode usage of MOSAIC on \texttt{BDD-OIA}. In this section we compare MOSAIC with the unmitigated baselines and with the mode-blind prototypes, and we defer the comparison with the mitigation strategies to Appendix~\ref{app:rq2}.

On \texttt{Omniglot-EvenOdd}, across the five reasoning layers, MOSAIC attains Acc(C) between $80.07\%$ and $81.06\%$ and F1(C) between $76.81\%$ and $77.85\%$ on the 10-alphabet split, and Acc(C) between $63.01\%$ and $63.59\%$ and F1(C) between $61.59\%$ and $62.22\%$ on the 40-alphabet split. Changing the reasoning layer thus moves F1(C) by at most $1.04$ points on the 10-alphabet split and $0.63$ points on the 40-alphabet split, i.e., within the seed-to-seed standard deviation of MOSAIC itself (up to $1.80$ and $0.86$ points, resp.). This is consistent with Theorem~\ref{thm:intended-semantics}: once each concept is grounded through its own modes, which concepts are learned does not depend on how the reasoning layer relaxes $\know$. Conversely, the reasoning layer is decisive for the unmitigated baselines, whose Acc(Y) on the 10-alphabet split ranges from $53.23\%$ (Scallop) to $75.54\%$ (SL): for these models, task performance is the only quantity their objective optimises.
Below the dashed line of each \texttt{Omniglot-EvenOdd} table we report two references: a random classifier, and Infinite Mixture Prototypes (IMP)~\citep{imp} trained on the concept-labelled episodes alone, i.e., MOSAIC's prototypical extractor without the distant supervision provided by the background knowledge.

The random classifier predicts each concept uniformly at random, independently of the input. \emph{Every} unmitigated baseline falls below it on F1(C) on both splits ($2.11\%$--$8.36\%$, against $9.30\%$), and all five fall below it also on Acc(C) on the 10-alphabet split. Hence, the concepts learned by NeSy predictors under distant supervision alone are less informative than chance: these models concentrate their predictions on two to three concepts, as reflected by Cls(C) between $0.68$ and $0.75$. The random reference also shows that zero concept collapse is necessary but not sufficient, since the random classifier has Cls(C)$\,=0.00$ as well: only the prototypical predictors pair it with above-chance concept accuracy.

The IMP reference isolates the contribution of $\know$ during training. Adding the distant supervision on top of episodic training does not reintroduce RSs: on the 10-alphabet split, MOSAIC improves over IMP by $+2.98$ to $+3.97$ points in Acc(C), $+3.22$ to $+4.26$ in F1(C), $+4.17$ to $+5.75$ in Acc(Y) and $+0.55$ to $+0.75$ in F1(Y), with Cls(C)$\,=0.00$ for both. Thus, concept quality is never traded for task performance: the distantly supervised phase preserves the modes discovered during episodic training, and MOSAIC outperforms the purely few-shot learner on every concept metric. Moreover, the largest gain is on Acc(Y), showing that the symbolic loss mainly re-positions the prototypes for label prediction, which is what it is designed for.
On the 40-alphabet split the gains grow to $+8.42$ to $+9.00$ points in Acc(C), $+8.64$ to $+9.27$ in F1(C), $+9.47$ to $+10.26$ in Acc(Y) and $+1.66$ to $+1.79$ in F1(Y), i.e., about two to three times those observed on the 10-alphabet split. The 40-alphabet split has far more character-level modes per concept (Table~\ref{tab:omniglot-alphabet-digit-map-40alpha}), which leaves more room for the mode-aware embedding update of Theorem~\ref{thm:embedding-update} to refine the prototypes.

On \texttt{BDD-OIA}, the achievable F1(C) is hard-capped by the dataset itself. Table~\ref{tab:bddoia-linear-probe} compares the F1(C) of each method with a fully supervised reference, i.e., a linear probe ($2048 \to 21$, sigmoid, binary cross-entropy) trained on $100\%$ of the concept labels: even with full supervision, the probe reaches only $62.45 \pm 0.26\%$ F1(C). Against this ceiling, and with only $\approx\!1.63\%$ of the concept labels, MOSAIC closes $82\%$ of the gap between the unmitigated baseline and the probe with CCN+, leaving only $5.50$ F1(C) points to full supervision, against $78\%$ and $6.69$ points for PNet and $71\%$ and $8.72$ points for the best mitigation strategy. With DPL, MOSAIC closes $74\%$ of the gap, against $72\%$ for PNet and $57\%$ for the best mitigation.
\begin{table}[t]
  \caption{\textbf{BDD-OIA, support size $S=20$.} F1(C) of each method against a fully supervised linear concept probe trained on all the concept annotations. The gap is measured from the
  unmitigated NeSy model to the probe. Writing $F_{\text{m}}$, $F_{\text{b}}$ and $F_{\text{p}}$ for the F1(C) of the method, of the unmitigated baseline and of the probe, the first $\Delta$ column
  reports the fraction of the gap closed by each method, $100\cdot(F_{\text{m}} - F_{\text{b}})/(F_{\text{p}} - F_{\text{b}})$, so that $0\%$ corresponds to the baseline and $100\%$ to the probe;
  the second $\Delta^{\prime}$ reports the remaining distance to the probe, $F_{\text{p}} - F_{\text{m}}$, in F1 points. All values are percentages. $^{\dagger}$+PRE+C+E for DPL and +PRE+C(S)
  for CCN+.}
  \label{tab:bddoia-linear-probe}
  \centering
  \small
  \setlength{\tabcolsep}{6pt}
  \begin{tabular}{l cc c cc c cc}
  \toprule
  & \multicolumn{2}{c}{\bf F1(C)\%$\uparrow$} && \multicolumn{2}{c}{\bf $\Delta$\%$\uparrow$} && \multicolumn{2}{c}{\bf $\Delta^{\prime}$ probe$\downarrow$} \\
  \cmidrule{2-3}\cmidrule{5-6}\cmidrule{8-9}
  \multicolumn{1}{c}{\bf Model/Mitigation} & \bf DPL & \bf CCN+ && \bf DPL & \bf CCN+ && \bf DPL & \bf CCN+ \\ \midrule
  Baseline & 38.90 & 31.98 && 0 & 0 && 23.55 & 30.47 \\
  Best mitigation$^{\dagger}$ & 52.41 & 53.73 && 57 & 71 && 10.04 & 8.72 \\
  +PNet & 55.81 & 55.76 && 72 & 78 && 6.64 & 6.69 \\
  +MOSAIC (ours) & \textbf{56.32} & \textbf{56.95} && \textbf{74} & \textbf{82} && \textbf{6.13} & \textbf{5.50} \\
  \midrule
  Fully supervised & 62.45$\pm$0.26 & 62.45$\pm$0.26 && 100 & 100 && 0.00 & 0.00 \\
  \bottomrule
  \end{tabular}
\end{table}
F1(C) is averaged over the 21 concepts and thus weighs rare concepts as much as frequent ones. Together with the class imbalance and the label noise of \texttt{BDD-OIA} (Appendix~\ref{app:task-details}), this keeps the achievable score low for every method: no model in Tables~\ref{tab:bddoia-ccnplus-s5}--\ref{tab:bddoia-dpl-s20} exceeds $57\%$ F1(C). Within this narrow range, MOSAIC improves over the unmitigated CCN+ by $+24.97$ F1(C) points (from $31.98\%$ to $56.95\%$), and over the unmitigated DPL by $+17.42$ points (from $38.90\%$ to $56.32\%$).
Crucially, with CCN+ the gap between MOSAIC and the mode-blind prototypes is clear on every metric: with $S=20$, MOSAIC improves over PNet by $+5.51$ points in Acc(C) ($80.03\%$ against $74.52\%$), $+1.19$ points in F1(C), reducing the remaining distance to the fully supervised probe by $18\%$, and $+5.47$ points in Acc(Y) ($68.38\%$ against $62.91\%$). With DPL, MOSAIC improves over PNet by $+3.94$ Acc(C) and $+0.51$ F1(C) points.

Beyond concept and task metrics, Tables~\ref{tab:omniglot-ccn-10alpha-irs}--\ref{tab:omniglot-ctsketch-40alpha-irs} measure mode entanglement directly through the mode purity and the MEnt-rate, computed at the level of the characters (Appendix~\ref{app:task-details}). On the 10-alphabet split, MOSAIC reaches a mode purity between $68.74\%$ and $70.06\%$ and an MEnt-rate between $6.03\%$ and $7.14\%$ across the five reasoning layers, against a purity of $\approx\!3\%$ and an MEnt-rate of $97.14\%$ for both PNet and ResNet-PNet. On the 40-alphabet split, MOSAIC's purity lies between $55.14\%$ and $56.29\%$ and its MEnt-rate between $11.08\%$ and $12.80\%$, against $\approx\!1\%$ and $99.03\%$ for the mode-blind predictors. The MEnt-rate of PNet and ResNet-PNet has zero variance across seeds and coincides with the floor $1 - h_i/m_i$ implied by Corollary~\ref{cor:unidentifiability}: their mode collision is structural rather than an optimisation failure, and no training signal can lift it while a single prototype per concept is maintained.

Crucially, the standard metrics do not reveal this failure. On the 10-alphabet split, PNet still predicts the correct concept on $61.14\%$ to $69.10\%$ of its mode-entangled test images (C-MEnt), and both the correct concept and the correct sum on up to $47.10\%$ of them (CY-MEnt). With a ResNet12 encoder these figures rise up to $78.05\%$ and $60.71\%$: a stronger encoder makes the predictions look correct more often, while the underlying characters remain conflated. As illustrated in Section~\ref{sec:statement}, the former images are scored as correct by Acc(C), and the latter also by Acc(Y). Conversely, the few mode-entangled images of MOSAIC mostly keep the correct concept, with C-MEnt between $78.98\%$ and $82.11\%$ on the 10-alphabet split, and between $55.15\%$ and $57.11\%$ on the 40-alphabet split.

On \texttt{BDD-OIA} no ground-truth mode identity exists below the 21 concepts, so neither mode purity nor MEnt-rate can be computed.
As a proxy, Table~\ref{tab:bddoia-mode-usage} reports how the test scenes spread over the prototypes of each concept value, assigning each scene to its nearest prototype among those of the same concept value. Mode-blind predictors map every concept value onto a single prototype and are therefore pinned, by construction, at a top-1 share of $100\%$ with a single effective prototype. By Corollary~\ref{cor:unidentifiability}, they are mode-entangled under any non-degenerate taxonomy, e.g., when the concept \emph{Obstacle:other} is realised by both buses and construction vehicles (Figure~\ref{fig:BDDOIA-obstacles}). Conversely, MOSAIC spreads the test scenes over $\approx\!44$ (DPL) and $\approx\!50$ (CCN+) effective prototypes per concept value, with the most used prototype taking on average less than half of the mass (top-1 share of $49.44\%$ and $42.33\%$, resp.). The large standard deviations across runs (e.g., $\pm 13.42$ points on the top-1 share with CCN+) indicate that the mode structure discovered on \texttt{BDD-OIA} varies with the sampled supports.

We now turn to the label metrics. F1(Y) is averaged over $\gY_\cup$, the union of the sum values occurring either as true or as predicted labels. Every $y \in \gY_\cup$ that is never a true label has no positives and contributes exactly $0$ to the average, so, writing $n$ for the number of sum values realised in the test set, $\mathrm{F1}(Y) \leq n/|\gY_\cup|$ \emph{whatever} the accuracy. On \texttt{Omniglot-EvenOdd}, the alphabet-to-digit map (Table~\ref{tab:omniglot-alphabet-digit-map}) and the same-parity constraint leave only the sums $\{6,10,12\}$ realisable (Table~\ref{tab:omniglot-evenodd-ex_datapoints}), while all the $19$ sums remain predictable: each spurious sum predicted even once enters the denominator and adds a zero to the average. A predictor whose concept errors produce a dozen spurious sums is thus capped at $20\%$ F1(Y), regardless of its Acc(Y). Conversely, the unmitigated baselines assign only two to three concepts (Cls(C)$\,\geq 0.68$) and can therefore produce only a handful of distinct sums, which keeps $|\gY_\cup|$ small. This explains why, on the 10-alphabet split, MOSAIC attains a higher Acc(Y) than the unmitigated DPL, CCN+, Scallop and CTSketch (e.g., $64.82\%$ against $58.34\%$ with CCN+), but a lower F1(Y) ($12.18\%$ against $31.13\%$). The comparison with the random reference shows the same effect: moving from chance to CCN+ with MOSAIC raises Acc(Y) by $56.86$ points ($7.96\% \to 64.82\%$) but F1(Y) by only $10.29$ points ($1.89\% \to 12.18\%$), on the very same predictions. For the same reason, on \texttt{MNIST-EvenOdd} (Table~\ref{tab:mnist-MOSAIC-vs-pnet-scallop}) MOSAIC predicts $97.68\%$ of the concepts and $95.40\%$ of the sums correctly, yet records an F1(Y) of only $20.76\%$. On these benchmarks, F1(Y), which we report for comparability with prior work~\citep{rs-bench, r4rr}, mainly measures how often the predicted labels fall within the support of the label distribution, rather than the quality of the predictor.

In-distribution downstream scores can also hide a model's reliance on spurious concepts. To show this, we test the \emph{compositional generalisation} of the unmitigated CCN+ and of CCN+ with MOSAIC on a new \texttt{Omniglot-EvenOdd} evaluation split, built by re-pairing the test images so that every pair has the form (\textit{even}, \textit{odd}) or (\textit{odd}, \textit{even}). Recall that the training and test sets (cf.\ Table~\ref{tab:omniglot-evenodd-ex_datapoints}) only contain (\textit{even}, \textit{even}) and (\textit{odd}, \textit{odd}) pairs, so this split tests whether a model generalises to concept combinations never observed during training. The results are reported in Table~\ref{tab:omniglot-ccn-10alpha-unseen}. CCN+ with MOSAIC generalises to the unseen combinations, with Acc(C) $80.43\%$ and Acc(Y) $65.08\%$, i.e., essentially the scores it attains in distribution ($80.57\%$ and $64.82\%$). On the contrary, the unmitigated CCN+ fails completely (Acc(Y)$\,=0.00\%$), as its in-distribution sums rely on spurious concept associations. This experiment also supports the analysis of F1(Y) above: at the same Acc(Y), the F1(Y) of MOSAIC rises from $12.18\%$ to $34.22\%$, consistently with the re-paired split realising a broader set of sums, so that fewer predicted values fall outside the support of the true labels.

A similar discrepancy arises on \texttt{BDD-OIA}, where the unmitigated models attain higher downstream scores than the prototypical predictors despite a substantially lower concept accuracy: with $S=20$, the unmitigated DPL reaches $75.55\%$ Acc(Y) with $59.21\%$ Acc(C), whereas DPL with MOSAIC reaches $54.00\%$ Acc(Y) with $78.99\%$ Acc(C) (Table~\ref{tab:bddoia-dpl-s20}). This is partly because the action combinations are highly unbalanced: \emph{Stop} and \emph{Forward} alone account for $32.90\%$ and $21.02\%$ of the test frames, respectively. As a result, the downstream scores reward the concept activations that trigger the most frequent actions, whether or not these activations are correct, so that a higher concept accuracy need not translate into a higher task accuracy.

Downstream scores alone therefore cannot reveal whether a model has learned the intended semantics: on \texttt{BDD-OIA} a high task accuracy coexists with spurious concept activations, on \texttt{Omniglot-EvenOdd} it does not transfer to unseen concept combinations, and, as shown above, it is blind to mode entanglement. Evaluating concepts and modes alongside downstream performance is thus necessary, as a high task accuracy alone guarantees neither that a model is concept-grounded and mode-disentangled, nor that it generalises beyond the observed distribution.

\begin{table}[h]
  \caption{Evaluation of the mode-aware baseline CCN+ model and CCN+MOSAIC on \texttt{Omniglot-EvenOdd}, 10-alphabet split,
  over previously unseen mixed-parity concept combinations, obtained by re-pairing test images.}
  \label{tab:omniglot-ccn-10alpha-unseen}
  \begin{center}
\begin{tabular}{lccc}
  \multicolumn{1}{c}{\bf Model/Mitigation} & \multicolumn{1}{c}{\bf Acc(C)\%$\uparrow$} & \multicolumn{1}{c}{\bf Acc(Y)\%$\uparrow$} & \multicolumn{1}{c}{\bf F1(Y)\%$\uparrow$} \\ \hline \\
  Baseline & 9.67 $\pm$ 4.74 & 0.00 $\pm$ 0.00 & 0.00 $\pm$ 0.00 \\
  +MOSAIC (ours)& \textbf{80.43 $\pm$ 1.76} & \textbf{65.08 $\pm$ 2.72} & \textbf{34.22 $\pm$ 1.23} \\
  \end{tabular}
  \end{center}
\end{table}

\begin{table}[t]
  \caption{\textbf{Omniglot-EvenOdd, DPL, 10-alphabet split.} Comparison of MOSAIC against mode-aware RS mitigation strategies (C, E, PRE, R, and their combinations) and prototypical-network
  baselines (PNet, ResNet-PNet) using DPL as the NeSy layer. All models share a fixed annotation budget of 2 labeled images per character, corresponding to 2.16\% of the full Omniglot dataset.}
  \label{tab:omniglot-dpl-10alpha}
  \begin{center}
  \begin{tabular}{lccccc}
  \multicolumn{1}{c}{\bf Model/Mitigation} & \multicolumn{1}{c}{\bf Acc(C)\%$\uparrow$} & \multicolumn{1}{c}{\bf F1(C)\%$\uparrow$} & \multicolumn{1}{c}{\bf Acc(Y)\%$\uparrow$} &
  \multicolumn{1}{c}{\bf F1(Y)\%$\uparrow$} & \multicolumn{1}{c}{\bf Cls(C)$\downarrow$} \\ \hline \\
  Baseline & 9.18 $\pm$ 6.36 & 3.72 $\pm$ 2.94 & 59.17 $\pm$ 2.59 & \textbf{36.37 $\pm$ 4.29} & 0.70 $\pm$ 0.00 \\
  +C & 12.39 $\pm$ 1.84 & 3.08 $\pm$ 1.01 & 46.34 $\pm$ 6.89 & 32.56 $\pm$ 3.94 & 0.81 $\pm$ 0.08 \\
  +E & 14.78 $\pm$ 2.84 & 3.82 $\pm$ 1.15 & 51.03 $\pm$ 4.78 & 32.46 $\pm$ 4.74 & 0.73 $\pm$ 0.05 \\
  +PRE & 21.85 $\pm$ 0.75 & 9.63 $\pm$ 0.22 & 53.25 $\pm$ 1.11 & 27.00 $\pm$ 1.35 & 0.70 $\pm$ 0.00 \\
  +C+E & 32.21 $\pm$ 0.76 & 20.41 $\pm$ 0.61 & 36.91 $\pm$ 1.23 & 11.22 $\pm$ 0.50 & 0.49 $\pm$ 0.03 \\
  +C+PRE & 19.27 $\pm$ 3.74 & 8.09 $\pm$ 2.46 & 52.34 $\pm$ 9.61 & 26.54 $\pm$ 4.86 & 0.70 $\pm$ 0.04 \\
\end{tabular}
  \end{center}
\end{table}

\begin{table}[htbp]
  \caption{\textbf{Omniglot-EvenOdd, DPL, 40 alphabets split.} Comparison of MOSAIC against mode-aware RS mitigation strategies (C, E, PRE, R, and their combinations) and prototypical-network
  baselines (PNet, ResNet-PNet) using DPL as the NeSy layer. All models share a fixed annotation budget of 2 labeled images per character, corresponding to 6.33\% of the full Omniglot dataset.}
  \label{tab:omniglot-dpl-allalpha}
  \begin{center}
  \begin{tabular}{lccccc}
  \multicolumn{1}{c}{\bf Model/Mitigation} & \multicolumn{1}{c}{\bf Acc(C)\%$\uparrow$} & \multicolumn{1}{c}{\bf F1(C)\%$\uparrow$} & \multicolumn{1}{c}{\bf Acc(Y)\%$\uparrow$} &
  \multicolumn{1}{c}{\bf F1(Y)\%$\uparrow$} & \multicolumn{1}{c}{\bf Cls(C)$\downarrow$} \\ \hline \\
  Baseline & 15.76 $\pm$ 2.94 & 4.34 $\pm$ 2.39 & 37.17 $\pm$ 6.92 & 24.74 $\pm$ 3.14 & 0.74 $\pm$ 0.07 \\
  +C & 10.13 $\pm$ 2.63 & 1.85 $\pm$ 0.41 & 37.50 $\pm$ 5.78 & 19.36 $\pm$ 3.48 & 0.88 $\pm$ 0.06 \\
  +E & 14.69 $\pm$ 2.58 & 3.61 $\pm$ 0.99 & 41.19 $\pm$ 5.59 & 27.82 $\pm$ 4.85 & 0.76 $\pm$ 0.08 \\
  +PRE & 18.09 $\pm$ 0.43 & 7.63 $\pm$ 0.36 & 43.29 $\pm$ 0.61 & 21.82 $\pm$ 0.25 & 0.70 $\pm$ 0.00 \\
  +C+E & 32.43 $\pm$ 2.84 & 25.09 $\pm$ 3.35 & 23.37 $\pm$ 2.58 & 6.07 $\pm$ 0.17 & 0.27 $\pm$ 0.09 \\
  +C+PRE & 17.26 $\pm$ 0.85 & 6.53 $\pm$ 1.07 & 41.83 $\pm$ 4.16 & 17.61 $\pm$ 2.77 & 0.64 $\pm$ 0.05 \\
\end{tabular}
  \end{center}
\end{table}

\begin{table}[htbp]
  \caption{\textbf{Omniglot-EvenOdd, SL, 10-alphabet split.} Comparison of MOSAIC against mode-aware RS mitigation strategies (C, E, PRE, R, and their combinations) and prototypical-network
  baselines (PNet, ResNet-PNet) using SL as the NeSy layer. All models share a fixed annotation budget of 2 labeled images per character, corresponding to 2.16\% of the full Omniglot dataset.}
  \label{tab:omniglot-sl-10alpha}
  \begin{center}
  \begin{tabular}{lccccc}
  \multicolumn{1}{c}{\bf Model/Mitigation} & \multicolumn{1}{c}{\bf Acc(C)\%$\uparrow$} & \multicolumn{1}{c}{\bf F1(C)\%$\uparrow$} & \multicolumn{1}{c}{\bf Acc(Y)\%$\uparrow$} &
  \multicolumn{1}{c}{\bf F1(Y)\%$\uparrow$} & \multicolumn{1}{c}{\bf Cls(C)$\downarrow$} \\ \hline \\
  Baseline & 6.24 $\pm$ 0.42 & 2.34 $\pm$ 0.16 & 75.54 $\pm$ 0.73 & 72.14 $\pm$ 0.79 & 0.70 $\pm$ 0.00 \\
  +C & 25.26 $\pm$ 2.33 & 13.42 $\pm$ 3.11 & 81.62 $\pm$ 1.42 & 78.86 $\pm$ 1.54 & 0.53 $\pm$ 0.05 \\
    +E & 17.58 $\pm$ 2.00 & 7.75 $\pm$ 1.15 & 76.33 $\pm$ 1.93 & 72.89 $\pm$ 2.03 & 0.67 $\pm$ 0.05 \\
    +PRE & 22.56 $\pm$ 0.66 & 10.46 $\pm$ 1.30 & 74.67 $\pm$ 1.27 & 71.85 $\pm$ 1.28 & 0.65 $\pm$ 0.05 \\
    +C+E & 36.45 $\pm$ 5.53 & 24.51 $\pm$ 5.54 & 82.49 $\pm$ 0.68 & 79.59 $\pm$ 0.80 & 0.44 $\pm$ 0.10 \\
    +C+PRE & 35.55 $\pm$ 10.03 & 23.73 $\pm$ 9.89 & 80.98 $\pm$ 1.34 & 77.61 $\pm$ 1.99 & 0.38 $\pm$ 0.12 \\
\end{tabular}
  \end{center}
\end{table}

\begin{table}[htbp]
  \caption{\textbf{Omniglot-EvenOdd, SL, 40 alphabets split.} Comparison of MOSAIC against mode-aware RS mitigation strategies (C, E, PRE, R, and their combinations) and prototypical-network
  baselines (PNet, ResNet-PNet) using SL as the NeSy layer. All models share a fixed annotation budget of 2 labeled images per character, corresponding to 6.33\% of the full Omniglot dataset.}
  \label{tab:omniglot-sl-allalpha}
  \begin{center}
  \begin{tabular}{lccccc}
  \multicolumn{1}{c}{\bf Model/Mitigation} & \multicolumn{1}{c}{\bf Acc(C)\%$\uparrow$} & \multicolumn{1}{c}{\bf F1(C)\%$\uparrow$} & \multicolumn{1}{c}{\bf Acc(Y)\%$\uparrow$} &
  \multicolumn{1}{c}{\bf F1(Y)\%$\uparrow$} & \multicolumn{1}{c}{\bf Cls(C)$\downarrow$} \\ \hline \\
  Baseline & 18.89 $\pm$ 4.18 & 8.36 $\pm$ 2.04 & \textbf{62.80 $\pm$ 0.79} & \textbf{59.68 $\pm$ 0.98} & 0.68 $\pm$ 0.04 \\
  +C & 12.90 $\pm$ 3.53 & 4.97 $\pm$ 3.98 & 52.46 $\pm$ 5.14 & 35.12 $\pm$ 16.44 & 0.73 $\pm$ 0.21 \\
  +E & 11.56 $\pm$ 3.39 & 2.15 $\pm$ 0.69 & 48.44 $\pm$ 0.37 & 22.36 $\pm$ 1.94 & 0.83 $\pm$ 0.16 \\
  +PRE & 19.58 $\pm$ 0.28 & 8.63 $\pm$ 0.18 & 58.64 $\pm$ 0.44 & 55.34 $\pm$ 0.46 & 0.67 $\pm$ 0.05 \\
  +C+E & 15.90 $\pm$ 5.45 & 6.83 $\pm$ 5.94 & 52.02 $\pm$ 5.81 & 32.72 $\pm$ 15.70 & 0.65 $\pm$ 0.22 \\
  +C+PRE & 15.73 $\pm$ 3.94 & 9.98 $\pm$ 4.53 & 61.47 $\pm$ 0.86 & 58.39 $\pm$ 1.05 & 0.45 $\pm$ 0.07 \\
\end{tabular}
  \end{center}
\end{table}

\begin{table}[htbp]
  \caption{\textbf{Omniglot-EvenOdd, CCN+, 10-alphabet split.} Comparison of MOSAIC against mode-aware RS mitigation strategies (C, E, PRE, R, and their combinations) and prototypical-network
  baselines (PNet, ResNet-PNet) using CCN+ as the NeSy layer. All models share a fixed annotation budget of 2 labeled images per character, corresponding to 2.16\% of the full Omniglot dataset.}
  \label{tab:omniglot-ccnplus-10alpha}
  \begin{center}
  \begin{tabular}{lccccc}
  \multicolumn{1}{c}{\bf Model/Mitigation} & \multicolumn{1}{c}{\bf Acc(C)\%$\uparrow$} & \multicolumn{1}{c}{\bf F1(C)\%$\uparrow$} & \multicolumn{1}{c}{\bf Acc(Y)\%$\uparrow$} &
  \multicolumn{1}{c}{\bf F1(Y)\%$\uparrow$} & \multicolumn{1}{c}{\bf Cls(C)$\downarrow$} \\ \hline \\
  Baseline & 9.93 $\pm$ 3.91 & 2.76 $\pm$ 1.36 & 58.34 $\pm$ 8.29 & 31.13 $\pm$ 7.82 & 0.73 $\pm$ 0.11 \\
  +C & 19.33 $\pm$ 9.09 & 6.37 $\pm$ 4.48 & 45.39 $\pm$ 10.09 & 16.97 $\pm$ 4.18 & 0.71 $\pm$ 0.18 \\
  +E & 10.55 $\pm$ 3.26 & 2.21 $\pm$ 0.74 & 56.49 $\pm$ 4.63 & 31.41 $\pm$ 9.98 & 0.81 $\pm$ 0.14 \\
  +PRE & 22.53 $\pm$ 10.39 & 11.83 $\pm$ 7.74 & 60.42 $\pm$ 3.84 & 34.43 $\pm$ 7.86 & 0.67 $\pm$ 0.08 \\
  +C+E & 21.72 $\pm$ 7.29 & 7.64 $\pm$ 3.66 & 41.56 $\pm$ 10.38 & 16.21 $\pm$ 4.22 & 0.58 $\pm$ 0.17 \\
  +C+PRE & 33.56 $\pm$ 7.23 & 14.21 $\pm$ 4.53 & 36.44 $\pm$ 4.70 & 14.60 $\pm$ 3.28 & 0.62 $\pm$ 0.06 \\
\end{tabular}
  \end{center}
\end{table}

\begin{table}[htbp]
  \caption{\textbf{Omniglot-EvenOdd, CCN+, 40 alphabets split.} Comparison of MOSAIC against mode-aware RS mitigation strategies (C, E, PRE, R, and their combinations) and prototypical-network
  baselines (PNet, ResNet-PNet) using CCN+ as the NeSy layer. All models share a fixed annotation budget of 2 labeled images per character, corresponding to 6.33\% of the full Omniglot dataset.}
  \label{tab:omniglot-ccnplus-allalpha}
  \begin{center}
  \begin{tabular}{lccccc}
  \multicolumn{1}{c}{\bf Model/Mitigation} & \multicolumn{1}{c}{\bf Acc(C)\%$\uparrow$} & \multicolumn{1}{c}{\bf F1(C)\%$\uparrow$} & \multicolumn{1}{c}{\bf Acc(Y)\%$\uparrow$} &
  \multicolumn{1}{c}{\bf F1(Y)\%$\uparrow$} & \multicolumn{1}{c}{\bf Cls(C)$\downarrow$} \\ \hline \\
  Baseline & 11.39 $\pm$ 2.99 & 3.14 $\pm$ 1.50 & \textbf{47.87 $\pm$ 1.97} & \textbf{27.39 $\pm$ 6.08} & 0.71 $\pm$ 0.13 \\
  +C & 16.78 $\pm$ 4.80 & 6.03 $\pm$ 1.65 & 19.41 $\pm$ 10.42 & 7.61 $\pm$ 5.15 & 0.41 $\pm$ 0.21 \\
  +E & 11.24 $\pm$ 3.21 & 2.93 $\pm$ 1.43 & 44.46 $\pm$ 5.03 & 21.03 $\pm$ 2.95 & 0.75 $\pm$ 0.15 \\
  +PRE & 13.99 $\pm$ 2.21 & 4.77 $\pm$ 1.16 & 43.81 $\pm$ 4.04 & 20.96 $\pm$ 3.19 & 0.57 $\pm$ 0.15 \\
  +C+E & 15.50 $\pm$ 4.66 & 5.29 $\pm$ 1.19 & 19.23 $\pm$ 11.03 & 6.51 $\pm$ 5.41 & 0.41 $\pm$ 0.18 \\
  +C+PRE & 23.10 $\pm$ 1.03 & 11.96 $\pm$ 1.34 & 19.30 $\pm$ 2.95 & 5.09 $\pm$ 0.37 & 0.06 $\pm$ 0.08 \\
\end{tabular}
  \end{center}
\end{table}

\begin{table}[htbp]
  \caption{\textbf{Omniglot-EvenOdd, Scallop, 10-alphabet split.} Comparison of MOSAIC against mode-aware RS mitigation strategies (C, E, PRE, R, and their combinations) and prototypical-network
  baselines (PNet, ResNet-PNet) using Scallop as the NeSy layer. All models share a fixed annotation budget of 2 labeled images per character, corresponding to 2.16\% of the full Omniglot dataset.}
  \label{tab:omniglot-scallop-10alpha}
  \begin{center}
  \begin{tabular}{lccccc}
  \multicolumn{1}{c}{\bf Model/Mitigation} & \multicolumn{1}{c}{\bf Acc(C)\%$\uparrow$} & \multicolumn{1}{c}{\bf F1(C)\%$\uparrow$} & \multicolumn{1}{c}{\bf Acc(Y)\%$\uparrow$} &
  \multicolumn{1}{c}{\bf F1(Y)\%$\uparrow$} & \multicolumn{1}{c}{\bf Cls(C)$\downarrow$} \\ \hline \\
  Baseline & 8.58 $\pm$ 4.61 & 3.03 $\pm$ 1.43 & 53.23 $\pm$ 9.24 & 29.89 $\pm$ 4.43 & 0.75 $\pm$ 0.05 \\
  +C & 8.98 $\pm$ 4.35 & 2.77 $\pm$ 0.74 & 53.69 $\pm$ 9.89 & 31.74 $\pm$ 3.56 & 0.74 $\pm$ 0.08 \\
  +E & 8.66 $\pm$ 4.85 & 2.48 $\pm$ 1.22 & 49.09 $\pm$ 9.49 & 29.52 $\pm$ 5.58 & 0.78 $\pm$ 0.07 \\
  +PRE & 21.73 $\pm$ 0.86 & 9.86 $\pm$ 0.75 & 52.99 $\pm$ 1.38 & 26.71 $\pm$ 1.44 & 0.70 $\pm$ 0.00 \\
  +C+E & 31.02 $\pm$ 9.34 & 20.75 $\pm$ 7.11 & 36.84 $\pm$ 5.87 & 11.04 $\pm$ 2.20 & 0.46 $\pm$ 0.09 \\
  +C+PRE & 21.90 $\pm$ 4.17 & 9.98 $\pm$ 2.47 & 56.59 $\pm$ 4.56 & 24.84 $\pm$ 3.66 & 0.65 $\pm$ 0.05 \\
\end{tabular}
  \end{center}
\end{table}

\begin{table}[htbp]
  \caption{\textbf{Omniglot-EvenOdd, Scallop, 40 alphabets split.} Comparison of MOSAIC against mode-aware RS mitigation strategies (C, E, PRE, R, and their combinations) and prototypical-network
  baselines (PNet, ResNet-PNet) using Scallop as the NeSy layer. All models share a fixed annotation budget of 2 labeled images per character, corresponding to 6.33\% of the full Omniglot dataset.}
  \label{tab:omniglot-scallop-allalpha}
  \begin{center}
  \begin{tabular}{lccccc}
  \multicolumn{1}{c}{\bf Model/Mitigation} & \multicolumn{1}{c}{\bf Acc(C)\%$\uparrow$} & \multicolumn{1}{c}{\bf F1(C)\%$\uparrow$} & \multicolumn{1}{c}{\bf Acc(Y)\%$\uparrow$} &
  \multicolumn{1}{c}{\bf F1(Y)\%$\uparrow$} & \multicolumn{1}{c}{\bf Cls(C)$\downarrow$} \\ \hline \\
  Baseline & 7.40 $\pm$ 1.16 & 2.11 $\pm$ 0.68 & 48.26 $\pm$ 4.12 & 24.99 $\pm$ 3.63 & 0.75 $\pm$ 0.07 \\
  +C & 9.34 $\pm$ 2.42 & 3.24 $\pm$ 1.77 & 46.17 $\pm$ 4.63 & 21.35 $\pm$ 4.78 & 0.71 $\pm$ 0.07 \\
  +E & 8.26 $\pm$ 1.62 & 2.35 $\pm$ 0.78 & 44.76 $\pm$ 6.29 & \textbf{25.32 $\pm$ 4.45} & 0.73 $\pm$ 0.05 \\
  +PRE & 18.57 $\pm$ 0.48 & 7.99 $\pm$ 0.33 & 42.95 $\pm$ 0.46 & 21.70 $\pm$ 0.24 & 0.70 $\pm$ 0.00 \\
  +C+E & 24.69 $\pm$ 6.80 & 16.88 $\pm$ 6.82 & 27.92 $\pm$ 7.02 & 8.69 $\pm$ 4.39 & 0.43 $\pm$ 0.16 \\
  +C+PRE & 11.48 $\pm$ 5.23 & 4.17 $\pm$ 2.46 & \textbf{48.58 $\pm$ 7.35} & 18.38 $\pm$ 3.70 & 0.61 $\pm$ 0.07 \\
\end{tabular}
  \end{center}
\end{table}

\begin{table}[htbp]
  \caption{\textbf{Omniglot-EvenOdd, CTSketch, 10-alphabet split.} Comparison of MOSAIC against mode-aware RS mitigation strategies (C, E, PRE, R, and their combinations) and prototypical-network
  baselines (PNet, ResNet-PNet) using CTSketch as the NeSy layer. All models share a fixed annotation budget of 2 labeled images per character, corresponding to 2.16\% of the full Omniglot
  dataset.}
  \label{tab:omniglot-ctsketch-10alpha}
  \begin{center}
  \begin{tabular}{lccccc}
  \multicolumn{1}{c}{\bf Model/Mitigation} & \multicolumn{1}{c}{\bf Acc(C)\%$\uparrow$} & \multicolumn{1}{c}{\bf F1(C)\%$\uparrow$} & \multicolumn{1}{c}{\bf Acc(Y)\%$\uparrow$} &
  \multicolumn{1}{c}{\bf F1(Y)\%$\uparrow$} & \multicolumn{1}{c}{\bf Cls(C)$\downarrow$} \\ \hline \\
  Baseline & 9.22 $\pm$ 6.28 & 3.70 $\pm$ 2.84 & 58.55 $\pm$ 2.71 & \textbf{36.04 $\pm$ 4.36} & 0.70 $\pm$ 0.00 \\
  +C & 14.09 $\pm$ 4.31 & 4.49 $\pm$ 2.99 & 50.30 $\pm$ 7.30 & 32.23 $\pm$ 3.73 & 0.80 $\pm$ 0.09 \\
  +E & 15.51 $\pm$ 3.21 & 4.64 $\pm$ 1.45 & 49.70 $\pm$ 5.44 & 29.59 $\pm$ 4.69 & 0.71 $\pm$ 0.03 \\
  +PRE & 21.61 $\pm$ 0.98 & 9.78 $\pm$ 0.70 & 52.47 $\pm$ 1.48 & 26.30 $\pm$ 1.61 & 0.70 $\pm$ 0.00 \\
  +C+E & 32.00 $\pm$ 0.69 & 20.26 $\pm$ 0.38 & 36.27 $\pm$ 0.91 & 11.05 $\pm$ 0.73 & 0.49 $\pm$ 0.03 \\
  +C+PRE & 18.74 $\pm$ 3.94 & 7.70 $\pm$ 2.34 & 52.22 $\pm$ 9.57 & 28.41 $\pm$ 4.55 & 0.72 $\pm$ 0.04 \\
\end{tabular}
  \end{center}
  \end{table}

\begin{table}[htbp]
  \caption{\textbf{Omniglot-EvenOdd, CTSketch, 40 alphabets split.} Comparison of MOSAIC against mode-aware RS mitigation strategies (C, E, PRE, R, and their combinations) and prototypical-network
  baselines (PNet, ResNet-PNet) using CTSketch as the NeSy layer. All models share a fixed annotation budget of 2 labeled images per character, corresponding to 6.33\% of the full Omniglot dataset.}
  \label{tab:omniglot-ctsketch-allalpha}
  \begin{center}
  \begin{tabular}{lccccc}
  \multicolumn{1}{c}{\bf Model/Mitigation} & \multicolumn{1}{c}{\bf Acc(C)\%$\uparrow$} & \multicolumn{1}{c}{\bf F1(C)\%$\uparrow$} & \multicolumn{1}{c}{\bf Acc(Y)\%$\uparrow$} &
  \multicolumn{1}{c}{\bf F1(Y)\%$\uparrow$} & \multicolumn{1}{c}{\bf Cls(C)$\downarrow$} \\ \hline \\
  Baseline & 15.27 $\pm$ 2.48 & 3.77 $\pm$ 1.77 & 35.59 $\pm$ 6.47 & 24.68 $\pm$ 3.08 & 0.74 $\pm$ 0.07 \\
  +C & 10.09 $\pm$ 2.65 & 1.88 $\pm$ 0.42 & 38.21 $\pm$ 6.05 & 18.56 $\pm$ 2.52 & 0.86 $\pm$ 0.08 \\
  +E & 14.66 $\pm$ 2.57 & 3.49 $\pm$ 0.87 & 40.48 $\pm$ 5.30 & 28.88 $\pm$ 5.24 & 0.76 $\pm$ 0.08 \\
  +PRE & 18.43 $\pm$ 0.60 & 7.87 $\pm$ 0.42 & 43.22 $\pm$ 0.81 & 21.83 $\pm$ 0.27 & 0.70 $\pm$ 0.00 \\
  +C+E & 30.61 $\pm$ 4.10 & 22.85 $\pm$ 4.88 & 21.61 $\pm$ 3.50 & 6.07 $\pm$ 0.23 & 0.32 $\pm$ 0.12 \\
  +C+PRE & 17.22 $\pm$ 0.83 & 6.41 $\pm$ 1.10 & 41.94 $\pm$ 2.84 & 18.98 $\pm$ 2.87 & 0.66 $\pm$ 0.05 \\
\end{tabular}
  \end{center}
\end{table}

\begin{table}[htbp]
    \caption{\textbf{BDD-OIA, CCN+ baseline, support-set size $S=5$ per concept.} Comparison of MOSAIC ($\upsilon=0.75$) against reasoning-shortcut mitigation strategies (C, C(S), PRE, E, and their combinations) and prototypical-network baselines under the CCN+ (PiShield) NeSy layer. For each of the 21 concepts, $S=5$ positive support examples are annotated, with negatives sampled at the natural per-concept imbalance ratio of the dataset (no capping). This yields $\approx$1,985 annotated (image, concept) pairs on average (1,958--2,000 across runs, since negatives are re-sampled per seed), i.e.\ $\approx$0.41\% of the full BDD-OIA dataset (22,924 images $\times$ 21 concepts = 481,404 possible annotations).}
    \label{tab:bddoia-ccnplus-s5}
    \begin{center}
    \footnotesize
    \setlength{\tabcolsep}{3pt}
    \begin{tabular}{lccccc}
    \multicolumn{1}{c}{\bf Model/Mitigation} & \multicolumn{1}{c}{\bf Acc(C)\%$\uparrow$} & \multicolumn{1}{c}{\bf F1(C)\%$\uparrow$} &
  \multicolumn{1}{c}{\bf Acc(Y)\%$\uparrow$} & \multicolumn{1}{c}{\bf F1(Y)\%$\uparrow$} & \multicolumn{1}{c}{\bf Cls(C)$\downarrow$} \\ \hline \\
    CCN+ & 57.49 $\pm$ 9.61 & 35.76 $\pm$ 5.14 & 76.07 $\pm$ 0.40 & 58.23 $\pm$ 4.91 & 0.23 $\pm$ 0.06 \\
    +C & 60.29 $\pm$ 9.57 & 38.20 $\pm$ 4.80 & 75.62 $\pm$ 0.29 & 58.42 $\pm$ 4.92 & 0.24 $\pm$ 0.06 \\
    +C(S) & 84.82 $\pm$ 1.08 & 48.32 $\pm$ 0.88 & 76.14 $\pm$ 0.73 & 60.00 $\pm$ 0.90 & 0.31 $\pm$ 0.08 \\
    +PRE & 85.36 $\pm$ 0.30 & 48.56 $\pm$ 0.39 & \textbf{76.61 $\pm$ 0.09} & 60.58 $\pm$ 0.86 & 0.36 $\pm$ 0.02 \\
    +E & 55.73 $\pm$ 0.50 & 43.39 $\pm$ 0.60 & 76.42 $\pm$ 0.43 & \textbf{63.46 $\pm$ 0.37} & \textbf{0.00 $\pm$ 0.00} \\
    +PRE+C & 83.61 $\pm$ 0.95 & 49.95 $\pm$ 0.22 & 76.04 $\pm$ 0.69 & 60.42 $\pm$ 0.63 & 0.29 $\pm$ 0.04 \\
    +PRE+C(S) & \textbf{85.45 $\pm$ 0.28} & 48.90 $\pm$ 0.34 & 76.37 $\pm$ 0.57 & 59.91 $\pm$ 0.66 & 0.31 $\pm$ 0.05 \\
    +PRE+E & 63.20 $\pm$ 1.05 & 47.71 $\pm$ 0.58 & 76.44 $\pm$ 0.15 & 62.77 $\pm$ 0.65 & \textbf{0.00 $\pm$ 0.01} \\
    +C+E & 61.69 $\pm$ 0.91 & 46.51 $\pm$ 0.58 & 75.34 $\pm$ 0.73 & 62.80 $\pm$ 0.79 & 0.01 $\pm$ 0.02 \\
    +C(S)+E & 61.49 $\pm$ 1.57 & 46.92 $\pm$ 0.80 & 75.85 $\pm$ 0.48 & 62.91 $\pm$ 0.61 & \textbf{0.00 $\pm$ 0.01} \\
    +PRE+C+E & 68.45 $\pm$ 1.40 & 50.08 $\pm$ 0.54 & 76.27 $\pm$ 0.46 & 62.43 $\pm$ 0.55 & 0.02 $\pm$ 0.02 \\
    +PRE+C(S)+E & 63.11 $\pm$ 1.04 & 47.96 $\pm$ 0.44 & 76.57 $\pm$ 0.22 & 62.88 $\pm$ 0.41 & \textbf{0.00 $\pm$ 0.01} \\
    +PNet & 72.52 $\pm$ 1.42 & \textbf{52.29 $\pm$ 0.46} & 67.73 $\pm$ 1.83 & 52.77 $\pm$ 1.88 & \textbf{0.00 $\pm$ 0.00} \\
    +ResNet-PNet & 42.14 $\pm$ 8.18 & 32.21 $\pm$ 5.93 & 54.68 $\pm$ 1.88 & 34.61 $\pm$ 2.10 & 0.17 $\pm$ 0.08 \\
    +MOSAIC (ours)& 72.90 $\pm$ 3.32 & 51.99 $\pm$ 1.20 & 63.36 $\pm$ 1.51 & 50.20 $\pm$ 4.40 & \textbf{0.00 $\pm$ 0.00} \\
    \end{tabular}
    \end{center}
  \end{table}

  \begin{table}[htbp]
    \caption{\textbf{BDD-OIA, CCN+ baseline, support-set size $S=10$ per concept.} Comparison of MOSAIC ($\upsilon=0.75$) against reasoning-shortcut
  mitigation strategies (C, C(S), PRE, E, and
    their combinations) and prototypical-network baselines under the CCN+ (PiShield) NeSy layer. For each of the 21 concepts, $S=10$ positive support
  examples are annotated, with negatives sampled at
    the natural per-concept imbalance ratio of the dataset (no capping). This yields $\approx$3,962 annotated (image, concept) pairs on average
  (3,928--3,979 across runs, since negatives are re-sampled per seed), i.e.\ $\approx$0.82\% of the full BDD-OIA dataset (22,924 images $\times$ 21
  concepts = 481,404 possible annotations).}
    \label{tab:bddoia-ccnplus-s10}
    \begin{center}
    \footnotesize
    \setlength{\tabcolsep}{3pt}
    \begin{tabular}{lccccc}
    \multicolumn{1}{c}{\bf Model/Mitigation} & \multicolumn{1}{c}{\bf Acc(C)\%$\uparrow$} & \multicolumn{1}{c}{\bf F1(C)\%$\uparrow$} &
  \multicolumn{1}{c}{\bf Acc(Y)\%$\uparrow$} & \multicolumn{1}{c}{\bf F1(Y)\%$\uparrow$} & \multicolumn{1}{c}{\bf Cls(C)$\downarrow$} \\ \hline \\
    CCN+ & 55.01 $\pm$ 9.20 & 33.75 $\pm$ 5.30 & 76.53 $\pm$ 0.68 & 61.21 $\pm$ 0.60 & 0.26 $\pm$ 0.08 \\
    +C & 59.50 $\pm$ 7.77 & 38.70 $\pm$ 3.83 & 76.10 $\pm$ 0.76 & 61.27 $\pm$ 0.47 & 0.25 $\pm$ 0.04 \\
    +C(S) & 85.31 $\pm$ 0.30 & 49.59 $\pm$ 0.41 & 75.78 $\pm$ 0.65 & 61.09 $\pm$ 0.21 & 0.20 $\pm$ 0.11 \\
    +PRE & 85.26 $\pm$ 0.39 & 49.01 $\pm$ 0.68 & 76.31 $\pm$ 0.40 & 61.25 $\pm$ 0.84 & 0.35 $\pm$ 0.06 \\
    +E & 55.58 $\pm$ 2.15 & 43.08 $\pm$ 1.25 & 76.25 $\pm$ 0.63 & 63.15 $\pm$ 0.45 & \textbf{0.00 $\pm$ 0.01} \\
    +PRE+C & 85.33 $\pm$ 0.93 & 51.36 $\pm$ 1.08 & 76.43 $\pm$ 0.44 & 60.68 $\pm$ 0.58 & 0.28 $\pm$ 0.05 \\
    +PRE+C(S) & \textbf{85.37 $\pm$ 0.32} & 49.86 $\pm$ 0.75 & 76.06 $\pm$ 0.65 & 60.87 $\pm$ 0.57 & 0.24 $\pm$ 0.08 \\
    +PRE+E & 62.06 $\pm$ 1.21 & 47.89 $\pm$ 0.47 & 76.46 $\pm$ 0.18 & \textbf{63.30 $\pm$ 0.21} & 0.01 $\pm$ 0.02 \\
    +C+E & 61.85 $\pm$ 1.88 & 46.59 $\pm$ 0.99 & 75.45 $\pm$ 0.79 & 62.76 $\pm$ 0.51 & 0.01 $\pm$ 0.02 \\
    +C(S)+E & 62.42 $\pm$ 1.20 & 47.68 $\pm$ 0.35 & 75.74 $\pm$ 0.50 & 62.89 $\pm$ 0.19 & 0.01 $\pm$ 0.02 \\
    +PRE+C+E & 67.61 $\pm$ 1.57 & 50.45 $\pm$ 0.57 & 76.20 $\pm$ 0.56 & 62.85 $\pm$ 0.31 & 0.02 $\pm$ 0.02 \\
    +PRE+C(S)+E & 62.30 $\pm$ 1.24 & 48.31 $\pm$ 0.49 & \textbf{76.55 $\pm$ 0.12} & 62.65 $\pm$ 0.41 & \textbf{0.00 $\pm$ 0.01} \\
    +PNet & 71.65 $\pm$ 1.57 & 53.80 $\pm$ 0.87 & 65.88 $\pm$ 2.46 & 50.09 $\pm$ 3.87 & \textbf{0.00 $\pm$ 0.00} \\
    +ResNet-PNet & 29.42 $\pm$ 4.18 & 23.96 $\pm$ 3.21 & 60.08 $\pm$ 5.45 & 30.61 $\pm$ 5.51 & 0.27 $\pm$ 0.05 \\
    +MOSAIC (ours)& 75.81 $\pm$ 2.86 & \textbf{54.32 $\pm$ 1.76} & 67.15 $\pm$ 2.48 & 51.55 $\pm$ 4.55 & \textbf{0.00 $\pm$ 0.00} \\
    \end{tabular}
    \end{center}
  \end{table}

  \begin{table}[htbp]
    \caption{\textbf{BDD-OIA, CCN+ baseline, support-set size $S=15$ per concept.} Comparison of MOSAIC ($\upsilon=0.75$) against reasoning-shortcut
  mitigation strategies (C, C(S), PRE, E, and
    their combinations) and prototypical-network baselines under the CCN+ (PiShield) NeSy layer. For each of the 21 concepts, $S=15$ positive support
  examples are annotated, with negatives sampled at
    the natural per-concept imbalance ratio of the dataset (no capping). This yields $\approx$5,917 annotated (image, concept) pairs on average
  (5,855--5,989 across runs, since negatives are re-sampled per seed), i.e.\ $\approx$1.23\% of the full BDD-OIA dataset (22,924 images $\times$ 21
  concepts = 481,404 possible annotations).}
    \label{tab:bddoia-ccnplus-s15}
    \begin{center}
    \footnotesize
    \setlength{\tabcolsep}{3pt}
    \begin{tabular}{lccccc}
    \multicolumn{1}{c}{\bf Model/Mitigation} & \multicolumn{1}{c}{\bf Acc(C)\%$\uparrow$} & \multicolumn{1}{c}{\bf F1(C)\%$\uparrow$} &
  \multicolumn{1}{c}{\bf Acc(Y)\%$\uparrow$} & \multicolumn{1}{c}{\bf F1(Y)\%$\uparrow$} & \multicolumn{1}{c}{\bf Cls(C)$\downarrow$} \\ \hline \\
    CCN+ & 54.06 $\pm$ 9.36 & 33.48 $\pm$ 5.60 & 76.37 $\pm$ 0.69 & 60.64 $\pm$ 1.15 & 0.29 $\pm$ 0.11 \\
    +C & 53.16 $\pm$ 3.79 & 34.80 $\pm$ 1.79 & 75.56 $\pm$ 0.53 & 61.21 $\pm$ 0.54 & 0.24 $\pm$ 0.08 \\
    +C(S) & \textbf{84.91 $\pm$ 0.60} & 51.45 $\pm$ 0.50 & 75.58 $\pm$ 0.13 & 60.80 $\pm$ 0.25 & 0.06 $\pm$ 0.01 \\
    +PRE & 84.40 $\pm$ 0.33 & 49.75 $\pm$ 1.36 & \textbf{76.54 $\pm$ 0.09} & 60.64 $\pm$ 0.83 & 0.24 $\pm$ 0.05 \\
    +E & 54.56 $\pm$ 0.65 & 42.84 $\pm$ 0.78 & 76.50 $\pm$ 0.28 & \textbf{63.70 $\pm$ 0.25} & \textbf{0.00 $\pm$ 0.00} \\
    +PRE+C & 84.28 $\pm$ 0.47 & 51.60 $\pm$ 0.89 & 76.32 $\pm$ 0.48 & 60.61 $\pm$ 0.68 & 0.23 $\pm$ 0.03 \\
    +PRE+C(S) & 84.47 $\pm$ 0.50 & 52.28 $\pm$ 0.55 & 75.42 $\pm$ 0.15 & 60.85 $\pm$ 0.13 & 0.04 $\pm$ 0.02 \\
    +PRE+E & 61.21 $\pm$ 0.66 & 48.08 $\pm$ 0.43 & 76.37 $\pm$ 0.17 & \textbf{63.70 $\pm$ 0.28} & \textbf{0.00 $\pm$ 0.00} \\
    +C+E & 61.83 $\pm$ 0.92 & 46.65 $\pm$ 0.40 & 76.24 $\pm$ 0.78 & 63.28 $\pm$ 0.59 & 0.03 $\pm$ 0.02 \\
    +C(S)+E & 62.02 $\pm$ 1.04 & 47.56 $\pm$ 0.30 & 75.69 $\pm$ 0.45 & 63.14 $\pm$ 0.35 & \textbf{0.00 $\pm$ 0.01} \\
    +PRE+C+E & 66.58 $\pm$ 1.19 & 50.58 $\pm$ 0.54 & 76.26 $\pm$ 0.34 & 63.55 $\pm$ 0.55 & \textbf{0.00 $\pm$ 0.01} \\
    +PRE+C(S)+E & 62.05 $\pm$ 1.20 & 48.49 $\pm$ 0.39 & 76.44 $\pm$ 0.25 & 63.11 $\pm$ 0.52 & \textbf{0.00 $\pm$ 0.00} \\
    +PNet & 75.08 $\pm$ 0.84 & \textbf{55.50 $\pm$ 0.16} & 61.92 $\pm$ 0.45 & 46.85 $\pm$ 1.28 & \textbf{0.00 $\pm$ 0.00} \\
    +ResNet-PNet & 39.64 $\pm$ 11.33 & 31.20 $\pm$ 8.24 & 59.21 $\pm$ 4.30 & 31.82 $\pm$ 7.36 & 0.19 $\pm$ 0.12 \\
    +MOSAIC (ours)& 76.36 $\pm$ 2.19 & 55.07 $\pm$ 1.08 & 65.69 $\pm$ 2.82 & 46.24 $\pm$ 5.76 & \textbf{0.00 $\pm$ 0.00} \\
    \end{tabular}
    \end{center}
  \end{table}

\begin{table}[htbp]
    \caption{\textbf{BDD-OIA, CCN+ baseline, support-set size $S=20$ per concept.} Comparison of MOSAIC ($\upsilon=0.75$) against reasoning shortcut mitigation strategies (C, C(S), PRE, E, and their combinations) and prototypical-network baselines under the CCN+ (PiShield) NeSy layer. For each of the 21 concepts, $S=20$ positive support examples are annotated, with negatives sampled at the natural per-concept imbalance ratio of the dataset (no capping). This yields $\approx$7,844 annotated (image, concept) pairs on average (7,806--7,895 across runs, since negatives are re-sampled per seed), i.e.\ $\approx$1.63\% of the full BDD-OIA dataset (22,924 images $\times$ 21 concepts = 481,404 possible annotations).}
    \label{tab:bddoia-ccnplus-s20}
    \begin{center}
    \footnotesize
    \setlength{\tabcolsep}{3pt}
    \begin{tabular}{lccccc}
    \multicolumn{1}{c}{\bf Model/Mitigation} & \multicolumn{1}{c}{\bf Acc(C)\%$\uparrow$} & \multicolumn{1}{c}{\bf F1(C)\%$\uparrow$} &
  \multicolumn{1}{c}{\bf Acc(Y)\%$\uparrow$} & \multicolumn{1}{c}{\bf F1(Y)\%$\uparrow$} & \multicolumn{1}{c}{\bf Cls(C)$\downarrow$} \\ \hline \\
    CCN+ & 52.96 $\pm$ 10.45 & 31.98 $\pm$ 5.50 & 75.84 $\pm$ 0.91 & 58.07 $\pm$ 4.60 & 0.34 $\pm$ 0.07 \\
    +C & 54.54 $\pm$ 4.24 & 35.54 $\pm$ 2.29 & 75.44 $\pm$ 0.38 & 58.71 $\pm$ 4.72 & 0.22 $\pm$ 0.06 \\
    +C(S) & 85.45 $\pm$ 0.30 & 53.00 $\pm$ 0.43 & 75.50 $\pm$ 0.14 & 60.76 $\pm$ 0.21 & 0.02 $\pm$ 0.04 \\
    +PRE & 85.09 $\pm$ 0.61 & 50.49 $\pm$ 1.47 & 76.66 $\pm$ 0.23 & 60.85 $\pm$ 0.74 & 0.24 $\pm$ 0.07 \\
    +E & 56.91 $\pm$ 0.97 & 43.93 $\pm$ 0.38 & 76.60 $\pm$ 0.20 & \textbf{63.03 $\pm$ 0.68} & \textbf{0.00 $\pm$ 0.00} \\
    +PRE+C & 85.37 $\pm$ 0.38 & 52.62 $\pm$ 0.68 & \textbf{76.67 $\pm$ 0.13} & 60.77 $\pm$ 0.69 & 0.22 $\pm$ 0.06 \\
    +PRE+C(S) & \textbf{85.51 $\pm$ 0.07} & 53.73 $\pm$ 0.59 & 75.32 $\pm$ 0.16 & 60.72 $\pm$ 0.30 & 0.02 $\pm$ 0.02 \\
    +PRE+E & 61.35 $\pm$ 0.57 & 48.59 $\pm$ 0.41 & 76.27 $\pm$ 0.27 & 62.62 $\pm$ 1.09 & \textbf{0.00 $\pm$ 0.01} \\
    +C+E & 62.55 $\pm$ 1.29 & 46.54 $\pm$ 0.57 & 75.97 $\pm$ 1.17 & 62.95 $\pm$ 0.50 & 0.03 $\pm$ 0.02 \\
    +C(S)+E & 63.36 $\pm$ 1.01 & 48.56 $\pm$ 0.35 & 76.17 $\pm$ 0.36 & 62.89 $\pm$ 0.46 & 0.01 $\pm$ 0.01 \\
    +PRE+C+E & 66.33 $\pm$ 0.53 & 50.79 $\pm$ 0.61 & 76.20 $\pm$ 0.33 & 62.73 $\pm$ 0.93 & 0.01 $\pm$ 0.02 \\
    +PRE+C(S)+E & 63.31 $\pm$ 4.22 & 49.31 $\pm$ 1.63 & 76.09 $\pm$ 0.46 & 62.48 $\pm$ 0.36 & \textbf{0.00 $\pm$ 0.01} \\
    +PNet & 74.52 $\pm$ 0.79 & 55.76 $\pm$ 0.43 & 62.91 $\pm$ 1.46 & 46.50 $\pm$ 1.75 & \textbf{0.00 $\pm$ 0.00} \\
    +ResNet-PNet & 47.15 $\pm$ 11.65 & 37.12 $\pm$ 8.51 & 55.07 $\pm$ 6.29 & 34.18 $\pm$ 4.58 & 0.10 $\pm$ 0.13 \\
    +MOSAIC (ours)& 80.03 $\pm$ 3.15 & \textbf{56.95 $\pm$ 1.48} & 68.38 $\pm$ 1.72 & 46.39 $\pm$ 3.62 & \textbf{0.00 $\pm$ 0.00} \\
    \end{tabular}
    \end{center}
  \end{table}

\begin{table}[htbp]
    \caption{\textbf{BDD-OIA, DPL baseline, support-set size $S=5$ per concept.} Comparison of MOSAIC ($\upsilon=0.75$) against reasoning-shortcut mitigation strategies (C, C(S), PRE, E, and their
    combinations) and prototypical-network baselines under the DeepProbLog NeSy layer. For each of the 21 concepts, $S=5$ positive support examples are annotated, with negatives sampled at the
    natural per-concept imbalance ratio of the dataset (no capping). This yields 1998 annotated (image, concept) pairs, corresponding to 0.42\% of the full BDD-OIA dataset (22,924 images $\times$ 21
    concepts = 481,404 possible annotations).}
    \label{tab:bddoia-dpl-s5}
    \begin{center}
    \footnotesize
    \setlength{\tabcolsep}{3pt}
    \begin{tabular}{lccccc}
    \multicolumn{1}{c}{\bf Model/Mitigation} & \multicolumn{1}{c}{\bf Acc(C)\%$\uparrow$} & \multicolumn{1}{c}{\bf F1(C)\%$\uparrow$} & \multicolumn{1}{c}{\bf Acc(Y)\%$\uparrow$} & \multicolumn{1}{c}{\bf F1(Y)\%$\uparrow$} & \multicolumn{1}{c}{\bf Cls(C)$\downarrow$} \\ \hline \\
    DPL & 59.43 $\pm$ 0.85 & 39.16 $\pm$ 0.31 & 75.51 $\pm$ 0.10 & 61.44 $\pm$ 0.36 & 0.20 $\pm$ 0.03 \\
  +C & 60.16 $\pm$ 1.04 & 41.25 $\pm$ 0.94 & 75.40 $\pm$ 0.09 & 61.22 $\pm$ 0.43 & 0.13 $\pm$ 0.01 \\
  +C(S) & 69.53 $\pm$ 0.34 & 48.10 $\pm$ 0.59 & 75.59 $\pm$ 0.11 & 61.19 $\pm$ 0.10 & 0.07 $\pm$ 0.02 \\
  +PRE & 60.25 $\pm$ 2.51 & 39.31 $\pm$ 1.51 & 75.62 $\pm$ 0.23 & 61.15 $\pm$ 0.17 & 0.22 $\pm$ 0.04 \\
  +E & 63.87 $\pm$ 0.53 & 47.87 $\pm$ 0.20 & \textbf{75.83 $\pm$ 0.16} & 62.74 $\pm$ 0.17 & \textbf{0.00 $\pm$ 0.00} \\
  +PRE+C & 60.71 $\pm$ 1.49 & 41.14 $\pm$ 0.85 & 75.82 $\pm$ 0.26 & 61.13 $\pm$ 0.36 & 0.16 $\pm$ 0.04 \\
  +PRE+C(S) & 70.23 $\pm$ 1.00 & 48.11 $\pm$ 0.60 & 75.68 $\pm$ 0.14 & 61.12 $\pm$ 0.08 & 0.07 $\pm$ 0.02 \\
  +PRE+E & 63.77 $\pm$ 0.66 & 48.22 $\pm$ 0.64 & 75.57 $\pm$ 0.13 & 62.61 $\pm$ 0.16 & \textbf{0.00 $\pm$ 0.00} \\
  +C+E & 67.40 $\pm$ 0.75 & 50.01 $\pm$ 0.23 & 75.77 $\pm$ 0.23 & \textbf{62.76 $\pm$ 0.32} & \textbf{0.00 $\pm$ 0.01}\\
  +C(S)+E & 64.98 $\pm$ 0.29 & 49.18 $\pm$ 0.18 & 75.45 $\pm$ 0.17 & 62.42 $\pm$ 0.53 & \textbf{0.00 $\pm$ 0.00} \\
  +PRE+C+E & 67.49 $\pm$ 1.20 & 50.21 $\pm$ 0.84 & 75.55 $\pm$ 0.15 & 62.43 $\pm$ 0.59 & 0.01 $\pm$ 0.01 \\
  +PRE+C(S)+E & 65.03 $\pm$ 0.30 & 49.22 $\pm$ 0.19 & 75.48 $\pm$ 0.18 & 62.57 $\pm$ 0.27 & \textbf{0.00 $\pm$ 0.00} \\
  +PNet & \textbf{73.36 $\pm$ 2.95} & \textbf{52.73 $\pm$ 1.37} & 60.58 $\pm$ 3.13 & 48.91 $\pm$ 3.58 & \textbf{0.00 $\pm$ 0.00} \\
  +ResNet-PNet & 48.49 $\pm$ 6.71 & 37.24 $\pm$ 4.81 & 47.37 $\pm$ 0.04 & 25.86 $\pm$ 0.12 & 0.10 $\pm$ 0.07 \\
  +MOSAIC (ours)& 71.80 $\pm$ 1.72 & 51.79 $\pm$ 1.29 & 54.86 $\pm$ 3.86 & 35.74 $\pm$ 3.94 & \textbf{0.00 $\pm$ 0.00}\\
    \end{tabular}
    \end{center}
  \end{table}                                                                                                                                                                                                                                
                                                                                                                                                                                                                                             
  \begin{table}[htbp]
    \caption{\textbf{BDD-OIA, DPL baseline, support-set size $S=10$ per concept.} Comparison of MOSAIC ($\upsilon=0.75$) against reasoning-shortcut mitigation strategies (C, C(S), PRE, E, and
    their combinations) and prototypical-network baselines under the DeepProbLog NeSy layer. For each of the 21 concepts, $S=10$ positive support examples are annotated, with negatives sampled at the
    natural per-concept imbalance ratio of the dataset (no capping). This yields 3941 annotated (image, concept) pairs, corresponding to 0.82\% of the full BDD-OIA dataset (22,924 images $\times$ 21
    concepts = 481,404 possible annotations).}
    \label{tab:bddoia-dpl-s10}
    \begin{center}
    \footnotesize
    \setlength{\tabcolsep}{3pt}
    \begin{tabular}{lccccc}
    \multicolumn{1}{c}{\bf Model/Mitigation} & \multicolumn{1}{c}{\bf Acc(C)\%$\uparrow$} & \multicolumn{1}{c}{\bf F1(C)\%$\uparrow$} & \multicolumn{1}{c}{\bf Acc(Y)\%$\uparrow$} & \multicolumn{1}{c}{\bf F1(Y)\%$\uparrow$} & \multicolumn{1}{c}{\bf Cls(C)$\downarrow$} \\ \hline \\
    DPL & 59.54 $\pm$ 0.51 & 39.25 $\pm$ 0.32 & 75.50 $\pm$ 0.14 & 61.18 $\pm$ 0.23 & 0.20 $\pm$ 0.03 \\
  +C & 60.09 $\pm$ 0.63 & 41.32 $\pm$ 0.56 & 75.43 $\pm$ 0.11 & 61.02 $\pm$ 0.17 & 0.14 $\pm$ 0.03 \\
  +C(S) & 75.37 $\pm$ 0.58 & 50.98 $\pm$ 0.15 & 75.54 $\pm$ 0.08 & 61.25 $\pm$ 0.24 & 0.05 $\pm$ 0.02 \\
  +PRE & 69.48 $\pm$ 2.32 & 44.32 $\pm$ 1.86 & 75.70 $\pm$ 0.19 & 61.00 $\pm$ 0.27 & 0.21 $\pm$ 0.06 \\
  +E & 63.61 $\pm$ 0.54 & 47.76 $\pm$ 0.40 & 75.75 $\pm$ 0.25 & 62.65 $\pm$ 0.37 & \textbf{0.00 $\pm$ 0.00} \\
  +PRE+C & 68.96 $\pm$ 2.17 & 45.99 $\pm$ 1.49 & 75.64 $\pm$ 0.22 & 61.01 $\pm$ 0.30 & 0.14 $\pm$ 0.04 \\
  +PRE+C(S) & 75.66 $\pm$ 0.62 & 51.05 $\pm$ 0.36 & 75.57 $\pm$ 0.09 & 61.27 $\pm$ 0.22 & 0.05 $\pm$ 0.02 \\
  +PRE+E & 67.85 $\pm$ 1.04 & 50.46 $\pm$ 0.81 & 75.15 $\pm$ 0.27 & 61.72 $\pm$ 0.80 & \textbf{0.00 $\pm$ 0.00} \\
  +C+E & 67.21 $\pm$ 0.69 & 49.76 $\pm$ 0.40 & \textbf{75.79 $\pm$ 0.16} & \textbf{62.70 $\pm$ 0.56} & 0.01 $\pm$ 0.01 \\
  +C(S)+E & 65.69 $\pm$ 0.32 & 49.76 $\pm$ 0.17 & 75.32 $\pm$ 0.17 & 62.34 $\pm$ 0.24 & \textbf{0.00 $\pm$ 0.00} \\
  +PRE+C+E & 69.14 $\pm$ 0.59 & 51.59 $\pm$ 0.57 & 75.43 $\pm$ 0.24 & 62.07 $\pm$ 0.79 & 0.01 $\pm$ 0.01 \\
  +PRE+C(S)+E & 67.68 $\pm$ 1.26 & 50.69 $\pm$ 0.57 & 75.35 $\pm$ 0.13 & 62.32 $\pm$ 0.53 & \textbf{0.00 $\pm$ 0.00} \\
    +PNet & \textbf{77.37 $\pm$ 0.74} & \textbf{55.42 $\pm$ 0.42} & 57.43 $\pm$ 2.27 & 43.89 $\pm$ 2.11 & \textbf{0.00 $\pm$ 0.00} \\
    +ResNet-PNet & 50.20 $\pm$ 4.92 & 38.97 $\pm$ 3.74 & 47.35 $\pm$ 0.00 & 25.76 $\pm$ 0.00 & 0.08 $\pm$ 0.06 \\
    +MOSAIC (ours)& 75.67 $\pm$ 2.59 & 53.67 $\pm$ 1.04 & 51.29 $\pm$ 2.83 & 31.62 $\pm$ 4.24 & \textbf{0.00 $\pm$ 0.00} \\
    \end{tabular}
    \end{center}
  \end{table}                                                                                                                                                                                                                                                          
  \begin{table}[htbp]
    \caption{\textbf{BDD-OIA, DPL baseline, support-set size $S=15$ per concept.} Comparison of MOSAIC ($\upsilon=0.75$) against reasoning-shortcut mitigation strategies (C, C(S), PRE, E, and
    their combinations) and prototypical-network baselines under the DeepProbLog NeSy layer. For each of the 21 concepts, $S=15$ positive support examples are annotated, with negatives sampled at the
    natural per-concept imbalance ratio of the dataset (no capping). This yields 5810 annotated (image, concept) pairs, corresponding to 1.21\% of the full BDD-OIA dataset (22,924 images $\times$ 21
    concepts = 481,404 possible annotations).}
    \label{tab:bddoia-dpl-s15}
    \begin{center}
    \footnotesize
    \setlength{\tabcolsep}{3pt}
    \begin{tabular}{lccccc}
    \multicolumn{1}{c}{\bf Model/Mitigation} & \multicolumn{1}{c}{\bf Acc(C)\%$\uparrow$} & \multicolumn{1}{c}{\bf F1(C)\%$\uparrow$} & \multicolumn{1}{c}{\bf Acc(Y)\%$\uparrow$} & \multicolumn{1}{c}{\bf F1(Y)\%$\uparrow$} & \multicolumn{1}{c}{\bf Cls(C)$\downarrow$} \\ \hline \\
     DPL & 59.88 $\pm$ 1.09 & 39.12 $\pm$ 0.43 & 75.71 $\pm$ 0.19 & 61.44 $\pm$ 0.34 & 0.22 $\pm$ 0.03 \\
  +C & 60.23 $\pm$ 0.46 & 41.42 $\pm$ 0.27 & 75.49 $\pm$ 0.21 & 61.23 $\pm$ 0.25 & 0.14 $\pm$ 0.02 \\
  +C(S) & 76.29 $\pm$ 0.78 & 51.57 $\pm$ 0.35 & 75.66 $\pm$ 0.11 & 60.97 $\pm$ 0.41 & 0.03 $\pm$ 0.02 \\
  +PRE & 66.41 $\pm$ 1.82 & 44.24 $\pm$ 1.72 & 75.60 $\pm$ 0.11 & 60.86 $\pm$ 0.33 & 0.17 $\pm$ 0.05 \\
  +E & 63.60 $\pm$ 0.37 & 47.82 $\pm$ 0.31 & \textbf{75.81 $\pm$ 0.21} & \textbf{62.63 $\pm$ 0.31} & \textbf{0.00 $\pm$ 0.00} \\
  +PRE+C & 69.72 $\pm$ 5.47 & 46.76 $\pm$ 3.33 & 75.51 $\pm$ 0.23 & 58.70 $\pm$ 3.79 & 0.12 $\pm$ 0.05 \\
  +PRE+C(S) & 76.86 $\pm$ 0.67 & 51.75 $\pm$ 0.46 & 75.76 $\pm$ 0.11 & 60.97 $\pm$ 0.47 & 0.04 $\pm$ 0.01 \\
  +PRE+E & 67.27 $\pm$ 1.24 & 50.40 $\pm$ 0.81 & 75.53 $\pm$ 0.18 & 61.98 $\pm$ 0.53 & \textbf{0.00 $\pm$ 0.00} \\
  +C+E & 67.31 $\pm$ 0.24 & 49.93 $\pm$ 0.24 & 75.66 $\pm$ 0.22 & 62.49 $\pm$ 0.21 & \textbf{0.00 $\pm$ 0.01} \\
  +C(S)+E & 65.85 $\pm$ 0.48 & 49.93 $\pm$ 0.20 & 75.48 $\pm$ 0.12 & 62.22 $\pm$ 0.21 & \textbf{0.00 $\pm$ 0.00} \\
  +PRE+C+E & 69.18 $\pm$ 1.00 & 51.78 $\pm$ 0.65 & 75.73 $\pm$ 0.11 & 62.31 $\pm$ 0.41 & 0.01 $\pm$ 0.01 \\
  +PRE+C(S)+E & 67.01 $\pm$ 0.78 & 50.56 $\pm$ 0.51 & 75.48 $\pm$ 0.20 & 62.18 $\pm$ 0.48 & \textbf{0.00 $\pm$ 0.00} \\
    +PNet & 75.13 $\pm$ 0.31 & 55.48 $\pm$ 0.24 & 60.14 $\pm$ 5.00 & 46.55 $\pm$ 4.68 & \textbf{0.00 $\pm$ 0.00} \\
    +ResNet-PNet & 50.28 $\pm$ 4.02 & 39.20 $\pm$ 2.88 & 47.34 $\pm$ 0.10 & 25.88 $\pm$ 0.14 & 0.07 $\pm$ 0.05 \\
    +MOSAIC (ours)& \textbf{77.71 $\pm$ 0.96} & \textbf{55.82 $\pm$ 0.48} & 52.43 $\pm$ 3.81 & 32.83 $\pm$ 5.95 & \textbf{0.00 $\pm$ 0.00} \\
    \end{tabular}
    \end{center}
  \end{table} 

\begin{table}[htbp]
  \caption{\textbf{BDD-OIA, DPL baseline, support-set size $S=20$ per concept.} Comparison of MOSAIC ($\upsilon=0.75$) against reasoning-shortcut mitigation strategies (C, C(S), PRE, E, and
  their combinations) and prototypical-network baselines under the DeepProbLog NeSy layer. For each of the 21 concepts, $S=20$ positive support examples are annotated, with negatives sampled at the
  natural per-concept imbalance ratio of the dataset (no capping). This yields $\approx$7,840 annotated (image, concept) pairs on average (7,712--7,924 across runs, since negatives are re-sampled per seed), i.e.\ $\approx$1.63\% of the full BDD-OIA dataset (22,924 images $\times$ 21 concepts = 481,404 possible annotations).}
  \label{tab:bddoia-dpl-s20}
  \begin{center}
  \footnotesize
  \setlength{\tabcolsep}{3pt}
\begin{tabular}{lccccc}
  \multicolumn{1}{c}{\bf Model/Mitigation} & \multicolumn{1}{c}{\bf Acc(C)\%$\uparrow$} & \multicolumn{1}{c}{\bf F1(C)\%$\uparrow$} & \multicolumn{1}{c}{\bf Acc(Y)\%$\uparrow$} & \multicolumn{1}{c}{\bf F1(Y)\%$\uparrow$} & \multicolumn{1}{c}{\bf Cls(C)$\downarrow$} \\ \hline \\
  DPL & 59.21 $\pm$ 0.55 & 38.90 $\pm$ 0.38 & 75.55 $\pm$ 0.11 & 61.12 $\pm$ 0.24 & 0.19 $\pm$ 0.03 \\
  +C & 59.95 $\pm$ 0.67 & 41.10 $\pm$ 0.52 & 75.29 $\pm$ 0.08 & 61.08 $\pm$ 0.23 & 0.13 $\pm$ 0.01 \\
  +C(S) & 77.15 $\pm$ 0.72 & 52.33 $\pm$ 0.09 & 75.51 $\pm$ 0.12 & 61.27 $\pm$ 0.16 & \textbf{0.00 $\pm$ 0.00} \\
  +PRE & 68.83 $\pm$ 3.24 & 45.57 $\pm$ 2.08 & 75.66 $\pm$ 0.15 & 60.95 $\pm$ 0.41 & 0.20 $\pm$ 0.03 \\
  +E & 63.53 $\pm$ 0.39 & 47.73 $\pm$ 0.20 & \textbf{75.90 $\pm$ 0.08} & \textbf{62.60 $\pm$ 0.42} & \textbf{0.00 $\pm$ 0.00} \\
  +PRE+C & 70.07 $\pm$ 3.11 & 47.28 $\pm$ 1.83 & 75.69 $\pm$ 0.45 & 60.99 $\pm$ 0.16 & 0.12 $\pm$ 0.03 \\
\end{tabular}
  \end{center}
\end{table}

\begin{table}[htbp]
    \caption{\textbf{Omniglot-EvenOdd, CCN+, 10-alphabet split.} Mode purity and MEnt analysis comparing MOSAIC against mode-aware RS mitigation strategies (C, E, PRE, R, and their combinations) and prototypical-network baselines (PNet, ResNet-PNet) using CCN+ as the NeSy layer. C-MEnt (CY-MEnt): percentage of test images in an MEnt whose concept (concept and label) is predicted correctly.}
    \label{tab:omniglot-ccn-10alpha-irs}
    \begin{center}
    \begin{tabular}{lcccc}
    \multicolumn{1}{c}{\bf Model/Mitigation} & \multicolumn{1}{c}{\bf Purity\%$\uparrow$} & \multicolumn{1}{c}{\bf MEnt-rate\%$\downarrow$} & \multicolumn{1}{c}{\bf C-MEnt\%} & \multicolumn{1}{c}{\bf CY-MEnt\%} \\ \hline \\
    Baseline & 2.22 $\pm$ 1.17 & 97.60 $\pm$ 1.59 & 9.94 $\pm$ 3.94 & 5.38 $\pm$ 2.83 \\
    +C & 1.54 $\pm$ 1.46 & 98.09 $\pm$ 2.55 & 19.33 $\pm$ 9.06 & 9.64 $\pm$ 5.73 \\
    +E & 2.60 $\pm$ 2.15 & 95.91 $\pm$ 4.62 & 10.49 $\pm$ 3.16 & 5.74 $\pm$ 4.80 \\
    +PRE & 3.10 $\pm$ 1.24 & 95.57 $\pm$ 3.06 & 22.50 $\pm$ 10.42 & 12.48 $\pm$ 4.21 \\
    +C+E & 5.97 $\pm$ 3.13 & 87.06 $\pm$ 8.33 & 21.88 $\pm$ 7.37 & 8.08 $\pm$ 2.44 \\
    +C+PRE & 2.83 $\pm$ 0.47 & 96.63 $\pm$ 1.18 & 33.56 $\pm$ 7.29 & 13.68 $\pm$ 6.81 \\
    +E+PRE & 4.06 $\pm$ 2.05 & 92.40 $\pm$ 5.82 & 12.94 $\pm$ 4.62 & 7.44 $\pm$ 2.26 \\
    +C+E+PRE & 6.54 $\pm$ 0.66 & 86.69 $\pm$ 3.09 & 33.97 $\pm$ 6.45 & 13.73 $\pm$ 6.21 \\
    +R & 1.43 $\pm$ 0.65 & 98.29 $\pm$ 1.28 & 11.48 $\pm$ 3.18 & 6.08 $\pm$ 3.36 \\
    +R+C & 3.00 $\pm$ 1.55 & 95.74 $\pm$ 2.97 & 23.22 $\pm$ 7.85 & 8.24 $\pm$ 4.29 \\
    +R+E & 3.42 $\pm$ 2.25 & 95.03 $\pm$ 4.37 & 11.15 $\pm$ 3.16 & 9.06 $\pm$ 2.83 \\
    +R+PRE & 2.13 $\pm$ 0.66 & 97.66 $\pm$ 1.33 & 12.29 $\pm$ 8.61 & 6.30 $\pm$ 4.68 \\
    +R+C+E & 5.57 $\pm$ 3.56 & 88.00 $\pm$ 9.43 & 22.43 $\pm$ 9.35 & 9.88 $\pm$ 4.98 \\
    +R+C+PRE & 2.84 $\pm$ 0.84 & 96.31 $\pm$ 1.76 & 29.46 $\pm$ 7.07 & 10.51 $\pm$ 7.11 \\
    +R+E+PRE & 3.71 $\pm$ 2.81 & 93.49 $\pm$ 7.39 & 13.35 $\pm$ 5.46 & 8.25 $\pm$ 3.09 \\
    +R+C+E+PRE & 7.11 $\pm$ 0.61 & 85.14 $\pm$ 2.60 & 33.50 $\pm$ 4.89 & 13.89 $\pm$ 3.75 \\
    +PNet & 3.07 $\pm$ 0.08 & 97.14 $\pm$ 0.00 & 67.95 $\pm$ 0.86 & 45.62 $\pm$ 1.13 \\
    +ResNet-PNet & 3.09 $\pm$ 0.03 & 97.14 $\pm$ 0.00 & 77.76 $\pm$ 0.78 & 60.36 $\pm$ 1.25 \\
    +MOSAIC (ours) & \textbf{69.90 $\pm$ 1.11} & \textbf{6.06 $\pm$ 1.40} & 82.11 $\pm$ 5.32 & 65.17 $\pm$ 4.81 \\
    \end{tabular}
    \end{center}
\end{table}

\begin{table}[htbp]
    \caption{\textbf{Omniglot-EvenOdd, DPL, 10-alphabet split.} Same protocol as Table~\ref{tab:omniglot-ccn-10alpha-irs}, using DPL as the NeSy layer.}
    \label{tab:omniglot-dpl-10alpha-irs}
    \begin{center}
    \begin{tabular}{lcccc}
    \multicolumn{1}{c}{\bf Model/Mitigation} & \multicolumn{1}{c}{\bf Purity\%$\uparrow$} & \multicolumn{1}{c}{\bf MEnt-rate\%$\downarrow$} & \multicolumn{1}{c}{\bf C-MEnt\%} & \multicolumn{1}{c}{\bf CY-MEnt\%} \\ \hline \\
    Baseline & 6.99 $\pm$ 1.93 & 83.60 $\pm$ 6.07 & 9.08 $\pm$ 6.37 & 3.53 $\pm$ 5.35 \\
    +C & 1.45 $\pm$ 1.58 & 98.37 $\pm$ 2.74 & 12.42 $\pm$ 1.83 & 4.33 $\pm$ 2.05 \\
    +E & 4.83 $\pm$ 1.68 & 88.97 $\pm$ 6.15 & 14.70 $\pm$ 2.86 & 7.36 $\pm$ 3.14 \\
    +PRE & 4.83 $\pm$ 0.56 & 90.34 $\pm$ 1.76 & 21.55 $\pm$ 0.76 & 13.62 $\pm$ 0.97 \\
    +C+E & 12.74 $\pm$ 0.30 & 65.17 $\pm$ 1.88 & 31.36 $\pm$ 0.64 & 13.22 $\pm$ 0.87 \\
    +C+PRE & 3.16 $\pm$ 0.85 & 95.37 $\pm$ 2.06 & 19.23 $\pm$ 3.75 & 10.66 $\pm$ 4.48 \\
    +E+PRE & 7.68 $\pm$ 1.22 & 80.09 $\pm$ 3.21 & 23.55 $\pm$ 6.38 & 14.32 $\pm$ 2.76 \\
    +C+E+PRE & 15.80 $\pm$ 0.68 & 57.11 $\pm$ 3.04 & 63.09 $\pm$ 2.62 & 42.14 $\pm$ 1.89 \\
    +R & 2.97 $\pm$ 1.32 & 96.46 $\pm$ 1.92 & 17.39 $\pm$ 2.99 & 9.07 $\pm$ 3.66 \\
    +R+C & 4.94 $\pm$ 2.36 & 90.74 $\pm$ 5.81 & 12.89 $\pm$ 3.96 & 5.79 $\pm$ 2.74 \\
    +R+E & 4.76 $\pm$ 1.00 & 90.97 $\pm$ 2.06 & 15.49 $\pm$ 3.43 & 7.31 $\pm$ 3.30 \\
    +R+PRE & 3.10 $\pm$ 0.52 & 95.80 $\pm$ 1.16 & 14.51 $\pm$ 3.91 & 6.72 $\pm$ 3.84 \\
    +R+C+E & 5.67 $\pm$ 2.77 & 89.49 $\pm$ 7.39 & 18.52 $\pm$ 5.71 & 10.98 $\pm$ 1.41 \\
    +R+C+PRE & 8.04 $\pm$ 1.04 & 82.74 $\pm$ 4.40 & 48.62 $\pm$ 3.33 & 27.92 $\pm$ 4.35 \\
    +R+E+PRE & 4.49 $\pm$ 0.61 & 91.63 $\pm$ 2.26 & 15.82 $\pm$ 3.28 & 8.23 $\pm$ 3.23 \\
    +R+C+E+PRE & 4.68 $\pm$ 2.24 & 92.46 $\pm$ 5.54 & 19.67 $\pm$ 4.92 & 11.94 $\pm$ 2.52 \\
    +PNet & 3.03 $\pm$ 0.08 & 97.14 $\pm$ 0.00 & 61.14 $\pm$ 1.00 & 36.67 $\pm$ 1.55 \\
    +ResNet-PNet & 3.02 $\pm$ 0.09 & 97.14 $\pm$ 0.00 & 63.94 $\pm$ 1.56 & 40.23 $\pm$ 1.98 \\
    +MOSAIC (ours) & \textbf{69.55 $\pm$ 1.57} & \textbf{6.51 $\pm$ 1.61} & 78.98 $\pm$ 2.79 & 62.11 $\pm$ 1.73 \\
    \end{tabular}
    \end{center}
\end{table}

\begin{table}[htbp]
    \caption{\textbf{Omniglot-EvenOdd, SL, 10-alphabet split.} Same protocol as Table~\ref{tab:omniglot-ccn-10alpha-irs}, using SL as the NeSy layer.}
    \label{tab:omniglot-sl-10alpha-irs}
    \begin{center}
    \begin{tabular}{lcccc}
    \multicolumn{1}{c}{\bf Model/Mitigation} & \multicolumn{1}{c}{\bf Purity\%$\uparrow$} & \multicolumn{1}{c}{\bf MEnt-rate\%$\downarrow$} & \multicolumn{1}{c}{\bf C-MEnt\%} & \multicolumn{1}{c}{\bf CY-MEnt\%} \\ \hline \\
    Baseline & 7.46 $\pm$ 0.44 & 81.34 $\pm$ 1.05 & 6.11 $\pm$ 0.45 & 3.62 $\pm$ 0.41 \\
    +C & 9.65 $\pm$ 0.65 & 78.69 $\pm$ 2.51 & 24.68 $\pm$ 2.62 & 20.38 $\pm$ 2.53 \\
    +E & 7.81 $\pm$ 0.43 & 82.34 $\pm$ 1.78 & 17.57 $\pm$ 1.91 & 13.64 $\pm$ 1.75 \\
    +PRE & 5.42 $\pm$ 0.48 & 87.60 $\pm$ 1.35 & 22.34 $\pm$ 0.62 & 17.34 $\pm$ 0.61 \\
    +C+E & 12.37 $\pm$ 0.42 & 68.83 $\pm$ 1.38 & 35.57 $\pm$ 6.18 & 30.84 $\pm$ 5.82 \\
    +C+PRE & 7.24 $\pm$ 0.96 & 85.00 $\pm$ 2.42 & 35.36 $\pm$ 10.37 & 30.33 $\pm$ 9.69 \\
    +E+PRE & 6.96 $\pm$ 0.91 & 85.03 $\pm$ 2.74 & 12.51 $\pm$ 5.81 & 10.01 $\pm$ 4.07 \\
    +C+E+PRE & 10.78 $\pm$ 0.38 & 72.66 $\pm$ 1.57 & 49.96 $\pm$ 3.54 & 43.67 $\pm$ 3.45 \\
    +R & 5.55 $\pm$ 0.75 & 89.20 $\pm$ 1.41 & 18.35 $\pm$ 4.18 & 14.44 $\pm$ 3.85 \\
    +R+C & 10.29 $\pm$ 0.46 & 76.94 $\pm$ 1.79 & 36.96 $\pm$ 6.50 & 32.13 $\pm$ 5.88 \\
    +R+E & 8.53 $\pm$ 1.72 & 79.03 $\pm$ 5.99 & 13.81 $\pm$ 4.57 & 10.31 $\pm$ 3.88 \\
    +R+PRE & 4.59 $\pm$ 0.74 & 92.14 $\pm$ 2.18 & 14.23 $\pm$ 3.73 & 11.91 $\pm$ 2.80 \\
    +R+C+E & 12.15 $\pm$ 0.37 & 68.74 $\pm$ 1.80 & 38.93 $\pm$ 6.73 & 33.45 $\pm$ 6.17 \\
    +R+C+PRE & 8.27 $\pm$ 1.10 & 81.89 $\pm$ 3.45 & 48.58 $\pm$ 8.23 & 42.52 $\pm$ 7.41 \\
    +R+E+PRE & 7.59 $\pm$ 0.56 & 83.20 $\pm$ 1.77 & 12.22 $\pm$ 4.59 & 10.29 $\pm$ 3.52 \\
    +R+C+E+PRE & 11.16 $\pm$ 0.71 & 72.17 $\pm$ 2.24 & 46.99 $\pm$ 5.79 & 41.13 $\pm$ 5.11 \\
    +PNet & 3.04 $\pm$ 0.06 & 97.14 $\pm$ 0.00 & 68.85 $\pm$ 0.83 & 46.84 $\pm$ 1.00 \\
    +ResNet-PNet & 3.10 $\pm$ 0.05 & 97.14 $\pm$ 0.00 & 77.52 $\pm$ 1.61 & 59.95 $\pm$ 2.42 \\
    +MOSAIC (ours) & \textbf{69.97 $\pm$ 0.91} & \textbf{6.83 $\pm$ 1.24} & 81.12 $\pm$ 6.22 & 64.89 $\pm$ 5.98 \\
    \end{tabular}
    \end{center}
\end{table}

\begin{table}[htbp]
    \caption{\textbf{Omniglot-EvenOdd, Scallop, 10-alphabet split.} Same protocol as Table~\ref{tab:omniglot-ccn-10alpha-irs}, using Scallop as the NeSy layer.}
    \label{tab:omniglot-scallop-10alpha-irs}
    \begin{center}
    \begin{tabular}{lcccc}
    \multicolumn{1}{c}{\bf Model/Mitigation} & \multicolumn{1}{c}{\bf Purity\%$\uparrow$} & \multicolumn{1}{c}{\bf MEnt-rate\%$\downarrow$} & \multicolumn{1}{c}{\bf C-MEnt\%} & \multicolumn{1}{c}{\bf CY-MEnt\%} \\ \hline \\
    Baseline & 3.37 $\pm$ 2.22 & 94.14 $\pm$ 5.48 & 8.55 $\pm$ 4.62 & 3.14 $\pm$ 2.54 \\
    +C & 4.36 $\pm$ 3.09 & 91.80 $\pm$ 7.30 & 8.94 $\pm$ 4.39 & 2.63 $\pm$ 1.99 \\
    +E & 4.58 $\pm$ 2.52 & 89.91 $\pm$ 8.09 & 8.54 $\pm$ 4.88 & 3.36 $\pm$ 2.67 \\
    +PRE & 4.84 $\pm$ 0.50 & 90.74 $\pm$ 1.83 & 21.35 $\pm$ 0.75 & 13.19 $\pm$ 1.19 \\
    +C+E & 11.54 $\pm$ 3.73 & 69.54 $\pm$ 10.58 & 30.14 $\pm$ 9.03 & 12.58 $\pm$ 4.35 \\
    +C+PRE & 4.15 $\pm$ 0.84 & 92.97 $\pm$ 2.52 & 21.90 $\pm$ 4.15 & 14.50 $\pm$ 4.02 \\
    +E+PRE & 8.08 $\pm$ 1.50 & 79.69 $\pm$ 2.67 & 26.96 $\pm$ 8.21 & 15.44 $\pm$ 3.02 \\
    +C+E+PRE & 15.63 $\pm$ 0.48 & 57.54 $\pm$ 1.59 & 61.66 $\pm$ 0.82 & 41.42 $\pm$ 0.98 \\
    +R & 2.67 $\pm$ 2.60 & 95.57 $\pm$ 5.66 & 8.78 $\pm$ 4.97 & 3.67 $\pm$ 2.72 \\
    +R+C & 3.08 $\pm$ 2.53 & 94.54 $\pm$ 5.64 & 9.16 $\pm$ 4.63 & 3.27 $\pm$ 2.34 \\
    +R+E & 5.26 $\pm$ 2.97 & 87.71 $\pm$ 8.93 & 9.70 $\pm$ 6.35 & 4.20 $\pm$ 4.71 \\
    +R+PRE & 2.71 $\pm$ 0.47 & 96.80 $\pm$ 0.85 & 13.48 $\pm$ 3.08 & 5.80 $\pm$ 3.25 \\
    +R+C+E & 6.32 $\pm$ 3.19 & 88.40 $\pm$ 8.11 & 20.78 $\pm$ 6.68 & 8.09 $\pm$ 5.07 \\
    +R+C+PRE & 8.08 $\pm$ 0.94 & 82.23 $\pm$ 3.83 & 49.07 $\pm$ 3.30 & 27.99 $\pm$ 4.02 \\
    +R+E+PRE & 5.06 $\pm$ 1.00 & 89.63 $\pm$ 2.82 & 15.65 $\pm$ 3.51 & 8.07 $\pm$ 3.48 \\
    +R+C+E+PRE & 5.68 $\pm$ 2.84 & 88.51 $\pm$ 8.04 & 21.34 $\pm$ 5.69 & 11.53 $\pm$ 1.08 \\
    +PNet & 3.03 $\pm$ 0.04 & 97.14 $\pm$ 0.00 & 68.80 $\pm$ 1.16 & 46.67 $\pm$ 1.59 \\
    +ResNet-PNet & 3.10 $\pm$ 0.05 & 97.14 $\pm$ 0.00 & 78.05 $\pm$ 1.17 & 60.71 $\pm$ 1.91 \\
    +MOSAIC (ours) & \textbf{70.06 $\pm$ 0.87} & \textbf{6.03 $\pm$ 1.15} & 80.66 $\pm$ 5.83 & 64.26 $\pm$ 4.89 \\
    \end{tabular}
    \end{center}
\end{table}

\begin{table}[htbp]
    \caption{\textbf{Omniglot-EvenOdd, CTSketch, 10-alphabet split.} Same protocol as Table~\ref{tab:omniglot-ccn-10alpha-irs}, using CTSketch as the NeSy layer.}
    \label{tab:omniglot-ctsketch-10alpha-irs}
    \begin{center}
    \begin{tabular}{lcccc}
    \multicolumn{1}{c}{\bf Model/Mitigation} & \multicolumn{1}{c}{\bf Purity\%$\uparrow$} & \multicolumn{1}{c}{\bf MEnt-rate\%$\downarrow$} & \multicolumn{1}{c}{\bf C-MEnt\%} & \multicolumn{1}{c}{\bf CY-MEnt\%} \\ \hline \\
    Baseline & 6.83 $\pm$ 2.18 & 83.94 $\pm$ 6.71 & 9.11 $\pm$ 6.30 & 3.59 $\pm$ 5.37 \\
    +C & 2.39 $\pm$ 2.32 & 96.29 $\pm$ 4.55 & 14.15 $\pm$ 4.34 & 6.61 $\pm$ 5.03 \\
    +E & 5.39 $\pm$ 1.72 & 87.63 $\pm$ 6.02 & 15.29 $\pm$ 3.14 & 7.25 $\pm$ 2.87 \\
    +PRE & 4.60 $\pm$ 0.46 & 91.31 $\pm$ 1.77 & 21.36 $\pm$ 1.04 & 13.08 $\pm$ 1.47 \\
    +C+E & 12.65 $\pm$ 0.32 & 65.71 $\pm$ 1.51 & 31.15 $\pm$ 0.56 & 12.86 $\pm$ 0.51 \\
    +C+PRE & 3.24 $\pm$ 0.92 & 95.23 $\pm$ 2.19 & 18.71 $\pm$ 3.95 & 10.16 $\pm$ 4.38 \\
    +E+PRE & 7.75 $\pm$ 1.30 & 79.51 $\pm$ 4.18 & 24.06 $\pm$ 6.80 & 14.77 $\pm$ 2.96 \\
    +C+E+PRE & 16.06 $\pm$ 0.51 & 56.34 $\pm$ 3.27 & 63.45 $\pm$ 1.67 & 42.64 $\pm$ 1.24 \\
    +R & 2.73 $\pm$ 1.21 & 96.94 $\pm$ 2.26 & 16.37 $\pm$ 2.22 & 7.60 $\pm$ 2.83 \\
    +R+C & 4.73 $\pm$ 2.02 & 91.86 $\pm$ 5.19 & 13.55 $\pm$ 3.86 & 6.32 $\pm$ 2.75 \\
    +R+E & 4.97 $\pm$ 1.13 & 90.37 $\pm$ 2.32 & 16.79 $\pm$ 2.95 & 8.28 $\pm$ 3.81 \\
    +R+PRE & 2.80 $\pm$ 0.74 & 96.29 $\pm$ 1.48 & 15.39 $\pm$ 3.50 & 7.73 $\pm$ 3.28 \\
    +R+C+E & 4.73 $\pm$ 1.48 & 92.83 $\pm$ 3.00 & 17.48 $\pm$ 3.92 & 10.70 $\pm$ 0.87 \\
    +R+C+PRE & 8.21 $\pm$ 1.15 & 81.94 $\pm$ 4.76 & 48.85 $\pm$ 2.94 & 28.28 $\pm$ 3.48 \\
    +R+E+PRE & 4.53 $\pm$ 0.62 & 91.97 $\pm$ 1.77 & 15.86 $\pm$ 2.97 & 8.36 $\pm$ 2.95 \\
    +R+C+E+PRE & 4.38 $\pm$ 2.02 & 93.40 $\pm$ 5.24 & 19.53 $\pm$ 4.62 & 12.17 $\pm$ 2.67 \\
    +PNet & 3.05 $\pm$ 0.06 & 97.14 $\pm$ 0.00 & 69.10 $\pm$ 0.92 & 47.10 $\pm$ 1.19 \\
    +ResNet-PNet & 3.07 $\pm$ 0.03 & 97.14 $\pm$ 0.00 & 78.05 $\pm$ 0.68 & 60.65 $\pm$ 1.14 \\
    +MOSAIC (ours) & \textbf{68.74 $\pm$ 0.97} & \textbf{7.14 $\pm$ 1.12} & 80.18 $\pm$ 4.28 & 63.58 $\pm$ 3.50 \\
    \end{tabular}
    \end{center}
\end{table}

\begin{table}[htbp]
    \caption{\textbf{Omniglot-EvenOdd, CCN+, 40-alphabet split.} Mode purity and MEnt analysis comparing MOSAIC against mode-aware RS mitigation strategies (C, E, PRE, R, and their combinations) and prototypical-network baselines (PNet, ResNet-PNet) using CCN+ as the NeSy layer. C-MEnt (CY-MEnt): percentage of test images in an MEnt whose concept (concept and label) is predicted correctly.}
    \label{tab:omniglot-ccn-40alpha-irs}
    \begin{center}
    \begin{tabular}{lcccc}
    \multicolumn{1}{c}{\bf Model/Mitigation} & \multicolumn{1}{c}{\bf Purity\%$\uparrow$} & \multicolumn{1}{c}{\bf MEnt-rate\%$\downarrow$} & \multicolumn{1}{c}{\bf C-MEnt\%} & \multicolumn{1}{c}{\bf CY-MEnt\%} \\ \hline \\
    Baseline & 1.05 $\pm$ 0.81 & 98.75 $\pm$ 1.42 & 11.37 $\pm$ 2.98 & 3.53 $\pm$ 3.06 \\
    +C & 2.75 $\pm$ 1.81 & 92.68 $\pm$ 5.70 & 16.80 $\pm$ 4.81 & 2.34 $\pm$ 2.29 \\
    +E & 1.35 $\pm$ 1.00 & 98.21 $\pm$ 1.54 & 11.25 $\pm$ 3.22 & 4.14 $\pm$ 2.53 \\
    +PRE & 1.95 $\pm$ 0.35 & 96.96 $\pm$ 0.99 & 13.96 $\pm$ 2.21 & 4.13 $\pm$ 1.46 \\
    +C+E & 2.83 $\pm$ 2.35 & 91.87 $\pm$ 8.64 & 15.40 $\pm$ 4.57 & 2.27 $\pm$ 2.51 \\
    +C+PRE & 4.19 $\pm$ 0.71 & 91.78 $\pm$ 1.66 & 23.18 $\pm$ 0.98 & 4.48 $\pm$ 1.18 \\
    +E+PRE & 3.85 $\pm$ 1.74 & 90.48 $\pm$ 6.25 & 12.01 $\pm$ 2.33 & 5.16 $\pm$ 1.27 \\
    +C+E+PRE & 6.63 $\pm$ 0.60 & 77.98 $\pm$ 2.09 & 22.78 $\pm$ 0.67 & 3.57 $\pm$ 1.07 \\
    +R & 0.26 $\pm$ 0.22 & 99.82 $\pm$ 0.21 & 12.06 $\pm$ 3.60 & 3.84 $\pm$ 3.90 \\
    +R+C & 1.35 $\pm$ 1.82 & 96.60 $\pm$ 6.11 & 15.01 $\pm$ 3.71 & 5.06 $\pm$ 3.79 \\
    +R+E & 0.19 $\pm$ 0.13 & 99.88 $\pm$ 0.06 & 11.03 $\pm$ 4.05 & 5.92 $\pm$ 3.16 \\
    +R+PRE & 1.11 $\pm$ 0.64 & 98.62 $\pm$ 1.22 & 11.81 $\pm$ 2.18 & 3.49 $\pm$ 1.01 \\
    +R+C+E & 2.06 $\pm$ 2.18 & 94.62 $\pm$ 7.78 & 14.96 $\pm$ 3.60 & 5.10 $\pm$ 3.81 \\
    +R+C+PRE & 4.24 $\pm$ 0.99 & 90.46 $\pm$ 3.91 & 24.70 $\pm$ 4.30 & 5.10 $\pm$ 2.62 \\
    +R+E+PRE & 3.11 $\pm$ 0.56 & 94.29 $\pm$ 1.92 & 13.02 $\pm$ 2.78 & 5.18 $\pm$ 0.91 \\
    +R+C+E+PRE & 6.68 $\pm$ 0.91 & 78.14 $\pm$ 4.09 & 23.34 $\pm$ 2.33 & 4.08 $\pm$ 1.77 \\
    +PNet & 1.04 $\pm$ 0.02 & 99.03 $\pm$ 0.00 & 42.27 $\pm$ 4.02 & 17.55 $\pm$ 2.92 \\
    +ResNet-PNet & 1.07 $\pm$ 0.02 & 99.03 $\pm$ 0.00 & 61.24 $\pm$ 6.03 & 37.68 $\pm$ 6.42 \\
    +MOSAIC (ours) & \textbf{56.29 $\pm$ 0.94} & \textbf{11.08 $\pm$ 1.36} & 56.92 $\pm$ 1.73 & 35.60 $\pm$ 1.31 \\
    \end{tabular}
    \end{center}
\end{table}

\begin{table}[htbp]
    \caption{\textbf{Omniglot-EvenOdd, DPL, 40-alphabet split.} Same protocol as Table~\ref{tab:omniglot-ccn-40alpha-irs}, using DPL as the NeSy layer.}
    \label{tab:omniglot-dpl-40alpha-irs}
    \begin{center}
    \begin{tabular}{lcccc}
    \multicolumn{1}{c}{\bf Model/Mitigation} & \multicolumn{1}{c}{\bf Purity\%$\uparrow$} & \multicolumn{1}{c}{\bf MEnt-rate\%$\downarrow$} & \multicolumn{1}{c}{\bf C-MEnt\%} & \multicolumn{1}{c}{\bf CY-MEnt\%} \\ \hline \\
    Baseline & 1.85 $\pm$ 2.08 & 95.43 $\pm$ 7.89 & 15.76 $\pm$ 2.95 & 5.19 $\pm$ 3.58 \\
    +C & 0.30 $\pm$ 0.34 & 99.76 $\pm$ 0.35 & 10.13 $\pm$ 2.63 & 1.42 $\pm$ 2.59 \\
    +E & 3.27 $\pm$ 1.12 & 92.35 $\pm$ 3.75 & 14.76 $\pm$ 2.57 & 5.38 $\pm$ 1.54 \\
    +PRE & 5.13 $\pm$ 0.37 & 83.29 $\pm$ 2.10 & 18.03 $\pm$ 0.46 & 9.08 $\pm$ 0.46 \\
    +C+E & 10.50 $\pm$ 0.60 & 65.69 $\pm$ 2.36 & 32.04 $\pm$ 2.60 & 11.86 $\pm$ 2.23 \\
    +C+PRE & 3.57 $\pm$ 1.14 & 92.36 $\pm$ 4.47 & 17.28 $\pm$ 0.82 & 8.05 $\pm$ 1.59 \\
    +E+PRE & 6.69 $\pm$ 0.12 & 75.30 $\pm$ 1.33 & 18.57 $\pm$ 0.60 & 9.57 $\pm$ 0.68 \\
    +C+E+PRE & 11.82 $\pm$ 1.07 & 60.75 $\pm$ 2.98 & 37.73 $\pm$ 5.99 & 14.95 $\pm$ 3.97 \\
    +R & 0.72 $\pm$ 0.30 & 99.47 $\pm$ 0.33 & 15.47 $\pm$ 0.10 & 3.55 $\pm$ 0.98 \\
    +R+C & 0.63 $\pm$ 0.49 & 99.47 $\pm$ 0.53 & 15.87 $\pm$ 0.51 & 4.30 $\pm$ 1.65 \\
    +R+E & 2.79 $\pm$ 0.85 & 94.26 $\pm$ 2.55 & 14.68 $\pm$ 2.32 & 4.32 $\pm$ 1.19 \\
    +R+PRE & 5.18 $\pm$ 0.30 & 83.26 $\pm$ 1.75 & 18.25 $\pm$ 0.35 & 9.29 $\pm$ 0.25 \\
    +R+C+E & 8.98 $\pm$ 2.04 & 70.34 $\pm$ 8.40 & 23.32 $\pm$ 3.33 & 8.35 $\pm$ 1.70 \\
    +R+C+PRE & 2.77 $\pm$ 0.51 & 95.57 $\pm$ 1.56 & 17.62 $\pm$ 0.46 & 6.99 $\pm$ 1.00 \\
    +R+E+PRE & 6.45 $\pm$ 0.17 & 76.03 $\pm$ 1.84 & 18.34 $\pm$ 0.55 & 9.48 $\pm$ 0.45 \\
    +R+C+E+PRE & 9.20 $\pm$ 0.43 & 68.71 $\pm$ 3.21 & 24.38 $\pm$ 0.67 & 8.64 $\pm$ 0.84 \\
    +PNet & 1.07 $\pm$ 0.04 & 99.03 $\pm$ 0.00 & 34.43 $\pm$ 0.72 & 10.96 $\pm$ 0.49 \\
    +ResNet-PNet & 1.08 $\pm$ 0.03 & 99.03 $\pm$ 0.00 & 43.81 $\pm$ 0.88 & 18.76 $\pm$ 0.78 \\
    +MOSAIC (ours) & \textbf{55.36 $\pm$ 0.52} & \textbf{12.80 $\pm$ 0.91} & 56.05 $\pm$ 1.76 & 35.38 $\pm$ 1.28 \\
    \end{tabular}
    \end{center}
\end{table}

\begin{table}[htbp]
    \caption{\textbf{Omniglot-EvenOdd, SL, 40-alphabet split.} Same protocol as Table~\ref{tab:omniglot-ccn-40alpha-irs}, using SL as the NeSy layer.}
    \label{tab:omniglot-sl-40alpha-irs}
    \begin{center}
    \begin{tabular}{lcccc}
    \multicolumn{1}{c}{\bf Model/Mitigation} & \multicolumn{1}{c}{\bf Purity\%$\uparrow$} & \multicolumn{1}{c}{\bf MEnt-rate\%$\downarrow$} & \multicolumn{1}{c}{\bf C-MEnt\%} & \multicolumn{1}{c}{\bf CY-MEnt\%} \\ \hline \\
    Baseline & 6.12 $\pm$ 0.27 & 77.50 $\pm$ 2.19 & 18.67 $\pm$ 4.07 & 13.15 $\pm$ 3.35 \\
    +C & 3.16 $\pm$ 3.72 & 90.68 $\pm$ 11.44 & 12.72 $\pm$ 3.31 & 6.87 $\pm$ 2.35 \\
    +E & 0.39 $\pm$ 0.59 & 99.58 $\pm$ 0.90 & 11.56 $\pm$ 3.39 & 5.16 $\pm$ 1.64 \\
    +PRE & 5.77 $\pm$ 0.26 & 77.77 $\pm$ 1.05 & 19.47 $\pm$ 0.42 & 13.07 $\pm$ 0.36 \\
    +C+E & 3.47 $\pm$ 4.09 & 90.27 $\pm$ 13.19 & 15.78 $\pm$ 5.26 & 9.26 $\pm$ 3.49 \\
    +C+PRE & 6.47 $\pm$ 0.58 & 79.99 $\pm$ 2.36 & 15.72 $\pm$ 3.60 & 9.77 $\pm$ 2.88 \\
    +E+PRE & 6.38 $\pm$ 0.20 & 74.78 $\pm$ 2.63 & 16.15 $\pm$ 4.80 & 10.58 $\pm$ 3.96 \\
    +C+E+PRE & 9.01 $\pm$ 0.35 & 69.47 $\pm$ 1.24 & 25.75 $\pm$ 0.86 & 17.79 $\pm$ 1.02 \\
    +R & 0.73 $\pm$ 0.73 & 99.12 $\pm$ 1.20 & 12.21 $\pm$ 3.51 & 5.30 $\pm$ 2.18 \\
    +R+C & 1.10 $\pm$ 2.28 & 96.95 $\pm$ 8.27 & 12.68 $\pm$ 2.94 & 7.35 $\pm$ 1.19 \\
    +R+E & 0.43 $\pm$ 0.71 & 99.44 $\pm$ 1.34 & 12.86 $\pm$ 3.36 & 5.63 $\pm$ 1.67 \\
    +R+PRE & 5.88 $\pm$ 0.25 & 77.23 $\pm$ 2.16 & 18.60 $\pm$ 0.57 & 12.50 $\pm$ 0.54 \\
    +R+C+E & 0.96 $\pm$ 2.30 & 97.68 $\pm$ 6.62 & 12.36 $\pm$ 3.35 & 7.19 $\pm$ 1.31 \\
    +R+C+PRE & 6.76 $\pm$ 0.53 & 79.06 $\pm$ 1.90 & 24.68 $\pm$ 1.09 & 17.07 $\pm$ 0.74 \\
    +R+E+PRE & 6.44 $\pm$ 0.15 & 73.14 $\pm$ 2.04 & 18.50 $\pm$ 0.87 & 12.43 $\pm$ 0.68 \\
    +R+C+E+PRE & 9.09 $\pm$ 0.23 & 69.11 $\pm$ 0.86 & 25.93 $\pm$ 0.61 & 18.01 $\pm$ 0.60 \\
    +PNet & 1.03 $\pm$ 0.03 & 99.03 $\pm$ 0.00 & 45.44 $\pm$ 0.81 & 20.07 $\pm$ 0.73 \\
    +ResNet-PNet & 1.08 $\pm$ 0.01 & 99.03 $\pm$ 0.00 & 64.46 $\pm$ 1.09 & 41.42 $\pm$ 1.42 \\
    +MOSAIC (ours) & \textbf{55.14 $\pm$ 0.32} & \textbf{12.67 $\pm$ 1.55} & 57.11 $\pm$ 1.83 & 35.72 $\pm$ 1.09 \\
    \end{tabular}
    \end{center}
\end{table}

\begin{table}[htbp]
    \caption{\textbf{Omniglot-EvenOdd, Scallop, 40-alphabet split.} Same protocol as Table~\ref{tab:omniglot-ccn-40alpha-irs}, using Scallop as the NeSy layer.}
    \label{tab:omniglot-scallop-40alpha-irs}
    \begin{center}
    \begin{tabular}{lcccc}
    \multicolumn{1}{c}{\bf Model/Mitigation} & \multicolumn{1}{c}{\bf Purity\%$\uparrow$} & \multicolumn{1}{c}{\bf MEnt-rate\%$\downarrow$} & \multicolumn{1}{c}{\bf C-MEnt\%} & \multicolumn{1}{c}{\bf CY-MEnt\%} \\ \hline \\
    Baseline & 2.93 $\pm$ 1.98 & 92.33 $\pm$ 6.88 & 7.39 $\pm$ 1.16 & 2.18 $\pm$ 1.58 \\
    +C & 1.89 $\pm$ 1.71 & 96.55 $\pm$ 5.08 & 9.37 $\pm$ 2.40 & 3.02 $\pm$ 2.59 \\
    +E & 4.44 $\pm$ 2.48 & 86.28 $\pm$ 9.88 & 8.28 $\pm$ 1.55 & 1.64 $\pm$ 1.42 \\
    +PRE & 5.50 $\pm$ 0.27 & 81.25 $\pm$ 1.69 & 18.58 $\pm$ 0.56 & 9.55 $\pm$ 0.65 \\
    +C+E & 7.71 $\pm$ 3.69 & 74.23 $\pm$ 13.46 & 24.07 $\pm$ 6.55 & 8.59 $\pm$ 2.54 \\
    +C+PRE & 4.57 $\pm$ 1.36 & 88.48 $\pm$ 4.96 & 11.52 $\pm$ 5.20 & 4.42 $\pm$ 3.85 \\
    +E+PRE & 6.67 $\pm$ 0.12 & 75.23 $\pm$ 1.23 & 18.57 $\pm$ 0.52 & 9.61 $\pm$ 0.52 \\
    +C+E+PRE & 10.99 $\pm$ 0.85 & 62.75 $\pm$ 3.31 & 34.70 $\pm$ 4.39 & 13.16 $\pm$ 3.03 \\
    +R & 3.12 $\pm$ 1.87 & 91.59 $\pm$ 6.70 & 7.82 $\pm$ 1.42 & 2.14 $\pm$ 2.09 \\
    +R+C & 0.59 $\pm$ 0.53 & 99.47 $\pm$ 0.67 & 10.71 $\pm$ 3.80 & 3.47 $\pm$ 3.46 \\
    +R+E & 4.28 $\pm$ 2.38 & 87.61 $\pm$ 10.29 & 7.19 $\pm$ 1.04 & 2.07 $\pm$ 1.78 \\
    +R+PRE & 5.23 $\pm$ 0.43 & 82.99 $\pm$ 2.44 & 18.32 $\pm$ 0.58 & 9.40 $\pm$ 0.52 \\
    +R+C+E & 8.65 $\pm$ 0.63 & 72.54 $\pm$ 3.80 & 24.47 $\pm$ 4.57 & 10.17 $\pm$ 4.32 \\
    +R+C+PRE & 2.86 $\pm$ 0.67 & 95.22 $\pm$ 2.18 & 17.61 $\pm$ 0.50 & 7.07 $\pm$ 1.01 \\
    +R+E+PRE & 6.46 $\pm$ 0.17 & 75.57 $\pm$ 1.80 & 18.52 $\pm$ 0.48 & 9.53 $\pm$ 0.43 \\
    +R+C+E+PRE & 8.70 $\pm$ 0.49 & 71.69 $\pm$ 3.01 & 23.15 $\pm$ 0.90 & 7.02 $\pm$ 1.23 \\
    +PNet & 1.04 $\pm$ 0.04 & 99.03 $\pm$ 0.00 & 45.72 $\pm$ 0.85 & 20.28 $\pm$ 0.78 \\
    +ResNet-PNet & 1.09 $\pm$ 0.02 & 99.03 $\pm$ 0.00 & 64.27 $\pm$ 0.72 & 41.10 $\pm$ 0.90 \\
    +MOSAIC (ours) & \textbf{55.29 $\pm$ 0.32} & \textbf{12.05 $\pm$ 0.70} & 55.15 $\pm$ 1.60 & 34.68 $\pm$ 1.03 \\
    \end{tabular}
    \end{center}
\end{table}

\begin{table}[htbp]
    \caption{\textbf{Omniglot-EvenOdd, CTSketch, 40-alphabet split.} Same protocol as Table~\ref{tab:omniglot-ccn-40alpha-irs}, using CTSketch as the NeSy layer.}
    \label{tab:omniglot-ctsketch-40alpha-irs}
    \begin{center}
    \begin{tabular}{lcccc}
    \multicolumn{1}{c}{\bf Model/Mitigation} & \multicolumn{1}{c}{\bf Purity\%$\uparrow$} & \multicolumn{1}{c}{\bf MEnt-rate\%$\downarrow$} & \multicolumn{1}{c}{\bf C-MEnt\%} & \multicolumn{1}{c}{\bf CY-MEnt\%} \\ \hline \\
    Baseline & 1.34 $\pm$ 1.43 & 97.65 $\pm$ 5.04 & 15.23 $\pm$ 2.39 & 4.25 $\pm$ 2.77 \\
    +C & 0.45 $\pm$ 0.65 & 99.45 $\pm$ 1.04 & 10.09 $\pm$ 2.65 & 1.53 $\pm$ 2.56 \\
    +E & 3.21 $\pm$ 1.12 & 92.43 $\pm$ 3.70 & 14.56 $\pm$ 2.47 & 5.08 $\pm$ 1.36 \\
    +PRE & 5.28 $\pm$ 0.45 & 82.24 $\pm$ 2.81 & 18.52 $\pm$ 0.61 & 9.49 $\pm$ 0.61 \\
    +C+E & 10.08 $\pm$ 0.83 & 67.14 $\pm$ 4.32 & 30.31 $\pm$ 3.99 & 10.27 $\pm$ 3.24 \\
    +C+PRE & 3.21 $\pm$ 1.22 & 93.33 $\pm$ 4.70 & 17.24 $\pm$ 0.83 & 8.05 $\pm$ 1.35 \\
    +E+PRE & 6.66 $\pm$ 0.11 & 75.03 $\pm$ 0.98 & 18.40 $\pm$ 0.17 & 9.44 $\pm$ 0.30 \\
    +C+E+PRE & 11.82 $\pm$ 1.13 & 60.97 $\pm$ 3.47 & 38.17 $\pm$ 5.52 & 15.12 $\pm$ 3.92 \\
    +R & 0.73 $\pm$ 0.36 & 99.37 $\pm$ 0.49 & 15.48 $\pm$ 0.19 & 4.12 $\pm$ 1.47 \\
    +R+C & 0.60 $\pm$ 0.46 & 99.48 $\pm$ 0.53 & 15.85 $\pm$ 0.48 & 4.20 $\pm$ 1.47 \\
    +R+E & 2.56 $\pm$ 0.25 & 94.81 $\pm$ 0.82 & 14.70 $\pm$ 2.24 & 4.01 $\pm$ 1.68 \\
    +R+PRE & 5.08 $\pm$ 0.37 & 83.71 $\pm$ 2.46 & 18.01 $\pm$ 0.53 & 9.18 $\pm$ 0.43 \\
    +R+C+E & 8.99 $\pm$ 2.03 & 70.89 $\pm$ 8.29 & 23.45 $\pm$ 3.38 & 8.35 $\pm$ 1.74 \\
    +R+C+PRE & 2.74 $\pm$ 0.44 & 95.64 $\pm$ 1.16 & 17.58 $\pm$ 0.41 & 6.88 $\pm$ 0.96 \\
    +R+E+PRE & 6.49 $\pm$ 0.13 & 75.58 $\pm$ 1.74 & 18.63 $\pm$ 0.40 & 9.76 $\pm$ 0.42 \\
    +R+C+E+PRE & 9.17 $\pm$ 0.39 & 68.77 $\pm$ 2.87 & 23.92 $\pm$ 0.77 & 8.16 $\pm$ 0.90 \\
    +PNet & 1.02 $\pm$ 0.02 & 99.03 $\pm$ 0.00 & 45.46 $\pm$ 0.57 & 20.13 $\pm$ 0.46 \\
    +ResNet-PNet & 1.09 $\pm$ 0.02 & 99.03 $\pm$ 0.00 & 64.41 $\pm$ 0.70 & 41.27 $\pm$ 0.94 \\
    +MOSAIC (ours) & \textbf{55.52 $\pm$ 0.31} & \textbf{12.25 $\pm$ 0.90} & 55.89 $\pm$ 1.58 & 34.80 $\pm$ 1.08 \\
    \end{tabular}
    \end{center}
\end{table}


\begin{table}[htbp]
  \caption{\textbf{BDD-OIA, MOSAIC (CCN+ and DPL) vs. mode-blind predictors} --- mode usage.
  BDD-OIA carries no ground-truth mode/character identity, so mode purity and MEnt-rate are not computable. We instead report
  \textbf{top-1 share} as the mass on the most-used prototype and \textbf{entropy ratio} that normalizes usage entropy by the logarithm over the number of maintained prototypes, so 0\% means all
  mass on one prototype and 100\% means uniform usage. We also report the number of \textbf{effective prototypes} $\exp(H(p))$, i.e.\ the number of prototypes weighted by how much the test data
  uses them, where $p$ is the usage distribution obtained by assigning each test scene to its nearest prototype among those with the same concept value. Values are averaged over the 21 concepts
  $\times$ 2 values (absent/present), mean $\pm$ standard deviation over 5 runs. Mode-blind predictors (e.g.\ PNet) map every concept value onto a single prototype, so their values hold by
  construction. All entries are computed wrt. a support size of 20 annotations.}
  \label{tab:bddoia-mode-usage}
  \begin{center}
  \begin{tabular}{lccc}
  \multicolumn{1}{c}{\bf Model} & \multicolumn{1}{c}{\bf Top-1 share\%$\downarrow$} & \multicolumn{1}{c}{\bf Entropy ratio\%$\uparrow$} & \multicolumn{1}{c}{\bf Effective prototypes $\exp(H)$} \\
  \hline \\
  CCN+ + MOSAIC & \textbf{42.33 $\pm$ 13.42} & \textbf{59.99 $\pm$ 13.43} & 49.73 $\pm$ 13.01 \\
  DPL + MOSAIC  & \textbf{49.44 $\pm$ 6.25} & \textbf{53.34 $\pm$ 6.34} & 44.28 $\pm$ 7.88 \\
  \hdashline \\
  Mode-blind & 100 & 0 & 1 \\
  \end{tabular}
  \end{center}
\end{table}

\subsection{RQ.2: How does MOSAIC compare with other mitigation strategies?}\label{app:rq2}

Tables~\ref{tab:omniglot-dpl-10alpha}--\ref{tab:omniglot-ctsketch-allalpha}
and~\ref{tab:bddoia-ccnplus-s5}--\ref{tab:bddoia-dpl-s20} report every mitigation strategy and combination
thereof, including the mode-level \emph{reconstruction loss} (R) omitted from Table~\ref{tab:rq2-main} for space, while Tables~\ref{tab:omniglot-ccn-10alpha-irs}--\ref{tab:omniglot-ctsketch-40alpha-irs} report their mode purity and mode entanglement. As in the main text, C and PRE act at the concept level, while E and R act at the mode level on \texttt{Omniglot-EvenOdd}, where the backbones of the NeSy baselines have one output slot per ground-truth mode (Appendix~\ref{app:task-details}).

Adding R has no consistent effect on \texttt{Omniglot-EvenOdd}. Compared with the corresponding R-free configuration, it lowers F1(C) in $18$ of the $40$ cases ($8$ settings $\times$ $5$ reasoning layers) on the 10-alphabet split, and in $25$ of $40$ on the 40-alphabet split. R alone never lifts F1(C) above $8.48\%$ and leaves Cls(C) between $0.67$ and $0.85$. Moreover, its interaction with the other mitigations is hard to predict: with DPL, Scallop and CTSketch on the 10-alphabet split, R raises the F1(C) of +C+PRE from below $10\%$ to $\approx\!34\%$, but it reduces that of the strongest combination, +C+E+PRE, from $\approx\!49$--$52\%$ to below $9\%$ (e.g., from $50.76\%$ to $7.64\%$ with DPL). With SL and CCN+, instead, adding R to +C+E+PRE leaves F1(C) essentially unchanged ($37.17\%$ and $14.52\%$, against $37.92\%$ and $14.74\%$).

On the 10-alphabet split, the only configuration that pushes F1(C) past $45\%$ is the full C+E+PRE
stack, and with DPL, Scallop and CTSketch it pays for it on the task labels. With DPL, F1(C) rises from $3.72\%$ to $50.76\%$, while Acc(Y) drops from $59.17\%$ to $45.74\%$ and F1(Y) from $36.37\%$ to $8.64\%$; with Scallop, F1(C) rises from $3.03\%$ to $48.94\%$ while Acc(Y) drops from $53.23\%$ to $45.94\%$; with CTSketch, from $3.70\%$ to $51.94\%$ while Acc(Y) drops from $58.55\%$ to $46.37\%$. The mitigations thus spread the concept predictions of these models only by abandoning the shortcut they were using to fit $\rmY$.
Conversely, MOSAIC is the only entry of the DPL, CCN+, Scallop and CTSketch tables that is best on both F1(C) and Acc(Y), with F1(C) above $76.8\%$ and Acc(Y) above $64.0\%$.
Only on a single reasoning head, SL, does the strongest mitigation improve both axes over the unmitigated baseline, and even there it reaches less than half of the F1(C) of MOSAIC ($37.92\%$ with +C+E+PRE, against $77.85\%$), while consuming the dense concept annotations of C (all images of the digits $4$ and $9$) on top of encoder pretraining, against the two labelled images per character used by MOSAIC.

Moving from the 10- to the 40-alphabet split multiplies the number of modes realising each concept. The best mitigation loses between $34\%$ and $42\%$ of its F1(C): +C+E+PRE drops from $50.76\%$ to $33.33\%$ with DPL, from $48.94\%$ to $28.57\%$ with Scallop, and from $51.94\%$ to $33.58\%$ with CTSketch. On the contrary, MOSAIC retains $\approx\!80\%$ of its score on every reasoning layer (e.g., from $77.47\%$ to $62.01\%$ with DPL). The strategies of~\citet{not-all-neuro-symbolic-concepts} were designed for benchmarks in which each concept has a single appearance, and their efficacy decays precisely in the multi-mode regime our setting stress-tests.

The mitigation strategies are also unreliable across seeds. For instance, on the 10-alphabet split +C+PRE reports an F1(C) of $23.73 \pm 9.89\%$ with SL, +E+PRE $15.03 \pm 8.29\%$ with Scallop and +PRE $11.83 \pm 7.74\%$ with CCN+, while on the 40-alphabet split +R+C+PRE reports $15.95 \pm 8.50\%$ with CCN+. Conversely, the standard deviation of the F1(C) of MOSAIC never exceeds $1.80$ points on \texttt{Omniglot-EvenOdd}, across both splits and all five reasoning layers.

On \texttt{BDD-OIA}, the strongest mitigations are those exploiting the same annotated pool consumed by the prototypical predictors, namely C(S), i.e., cross-entropy on the support pool, and PRE. With CCN+ and $S=20$, they raise F1(C) from $31.98\%$ to $53.00\%$ (+C(S)) and $53.73\%$ (+PRE+C(S)), while MOSAIC reaches $56.95\%$, the highest F1(C) of the table, and the closest to the $62.45\%$ ceiling of full supervision (Table~\ref{tab:bddoia-linear-probe}). With DPL, MOSAIC is best on both concept metrics ($78.99\%$ Acc(C) and $56.32\%$ F1(C)), ahead of +C(S) ($77.15\%$ and $52.33\%$). Hence, the efficacy of the mitigations depends on the reasoning layer, as the best of them closes $71\%$ of the gap to the fully supervised probe with CCN+ but only $57\%$ with DPL (Table~\ref{tab:bddoia-linear-probe}), whereas the F1(C) of MOSAIC differs by only $0.63$ points between the two layers. Finally, E keeps Cls(C) at most $0.03$ in every configuration and support size on \texttt{BDD-OIA}, but no configuration including E exceeds $70\%$ Acc(C): entropy regularisation spreads the concept predictions without making them correct.

Tables~\ref{tab:omniglot-ccn-10alpha-irs}--\ref{tab:omniglot-ctsketch-40alpha-irs} complement this comparison at the level of the modes. Differently from the prototypical predictors, the NeSy baselines on \texttt{Omniglot-EvenOdd} have one output slot per ground-truth mode, hence they are not bound by the floor of Corollary~\ref{cor:unidentifiability}: indeed, some unmitigated baselines already have an MEnt-rate below it (e.g., $83.60\%$ for DPL on the 10-alphabet split). Nevertheless, no mitigation strategy, alone or combined, disentangles the modes. On the 10-alphabet split, across the $16$ configurations of each of the five reasoning layers (the unmitigated baseline and its $15$ mitigated variants), the MEnt-rate never drops below $56.34\%$ and the mode purity never exceeds $16.06\%$, against at most $7.14\%$ and at least $68.74\%$ for MOSAIC. Similarly, on the 40-alphabet split the MEnt-rate of the mitigations never drops below $60.75\%$ and their purity never exceeds $11.82\%$, against at most $12.80\%$ and at least $55.14\%$ for MOSAIC.

Moreover, the mitigation strategies improve the concepts far more than the modes. On the 10-alphabet split, the strongest combination, +C+E+PRE, raises C-MEnt from $9.08\%$ to $63.09\%$ with DPL, and to $61.66\%$ and $63.45\%$ with Scallop and CTSketch, while more than half of the modes still collide (MEnt-rate between $56.34\%$ and $57.54\%$). For these images, the standard concept metrics score the prediction as correct while the underlying characters are conflated, so the residual mode entanglement remains invisible to them.

\subsection{RQ.3: How robust is MOSAIC's mode discovery to incomplete mode coverage?}\label{app:rq3}
\begin{figure}[t]
    \centering
    \includegraphics[width=0.75\linewidth]{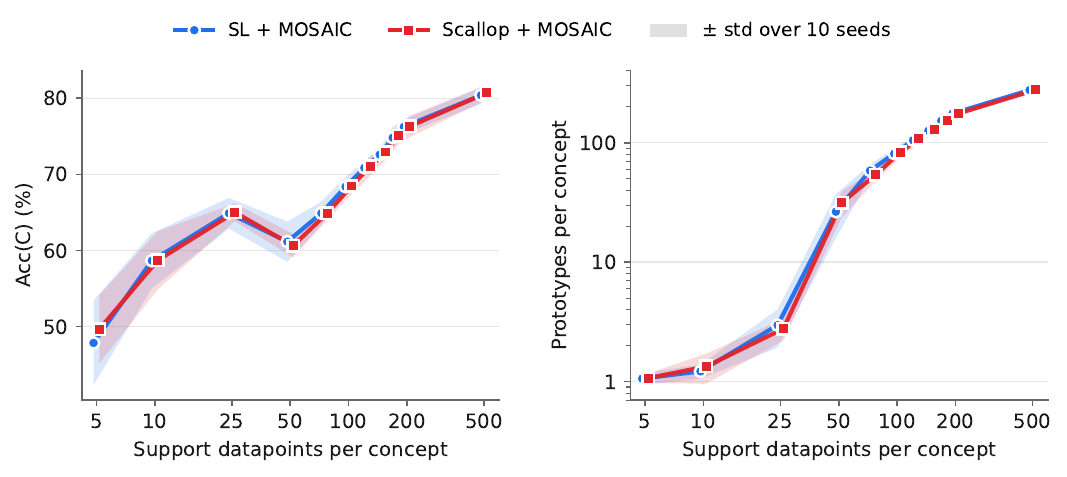}
    \caption{Concept accuracy (left) and number of prototypes per concept (right) at increasing support set size in \texttt{Omniglot-EvenOdd} (10 alphabets split) for SL+MOSAIC and Scallop+MOSAIC.}
    \label{fig:omniglot-acc-no-prototypes-support-size}
\end{figure}
\begin{figure}[htbp]
    \centering
    \subfigure[5]{%
        \includegraphics[width=0.18\textwidth]{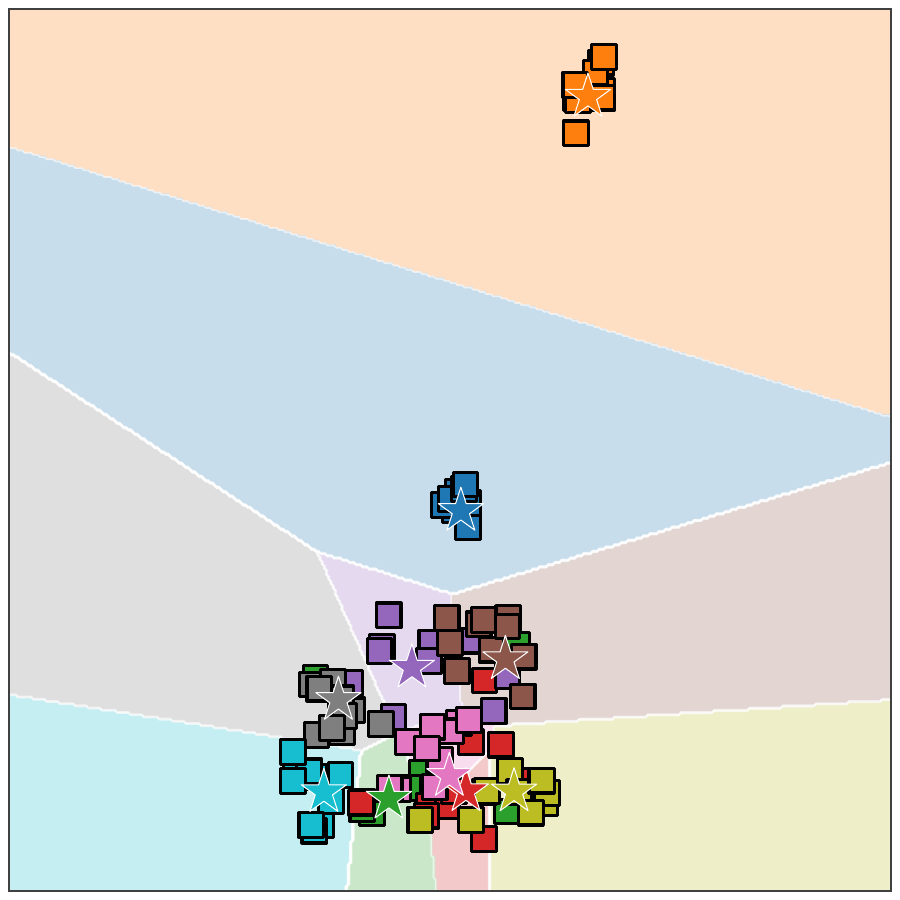}%
    }
    \subfigure[10]{%
        \includegraphics[width=0.18\textwidth]{images/prototypical-collapse/IMP_scallop_Phase2_NeSy_Padded_SupportSize10.pdf}%
    }
    \subfigure[25]{%
        \includegraphics[width=0.18\textwidth]{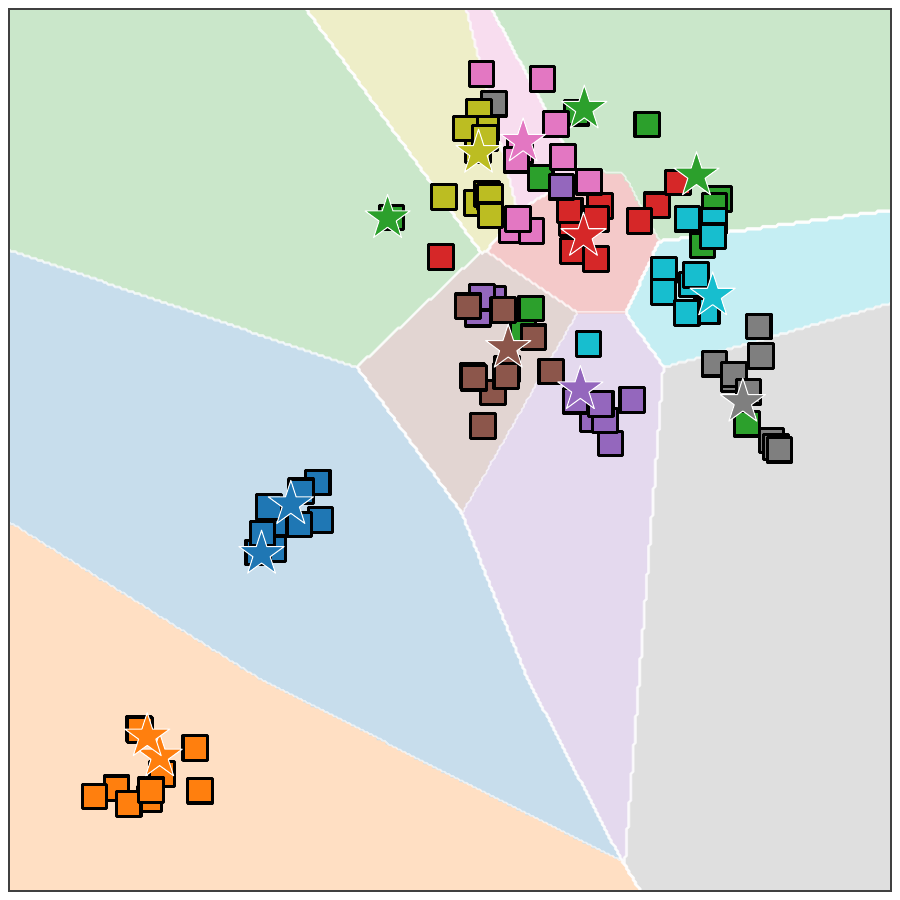}%
    }
    \subfigure[50]{%
        \includegraphics[width=0.18\textwidth]{images/prototypical-collapse/IMP_scallop_Phase2_NeSy_Padded_SupportSize50.pdf}%
    }
    \subfigure[75]{%
        \includegraphics[width=0.18\textwidth]{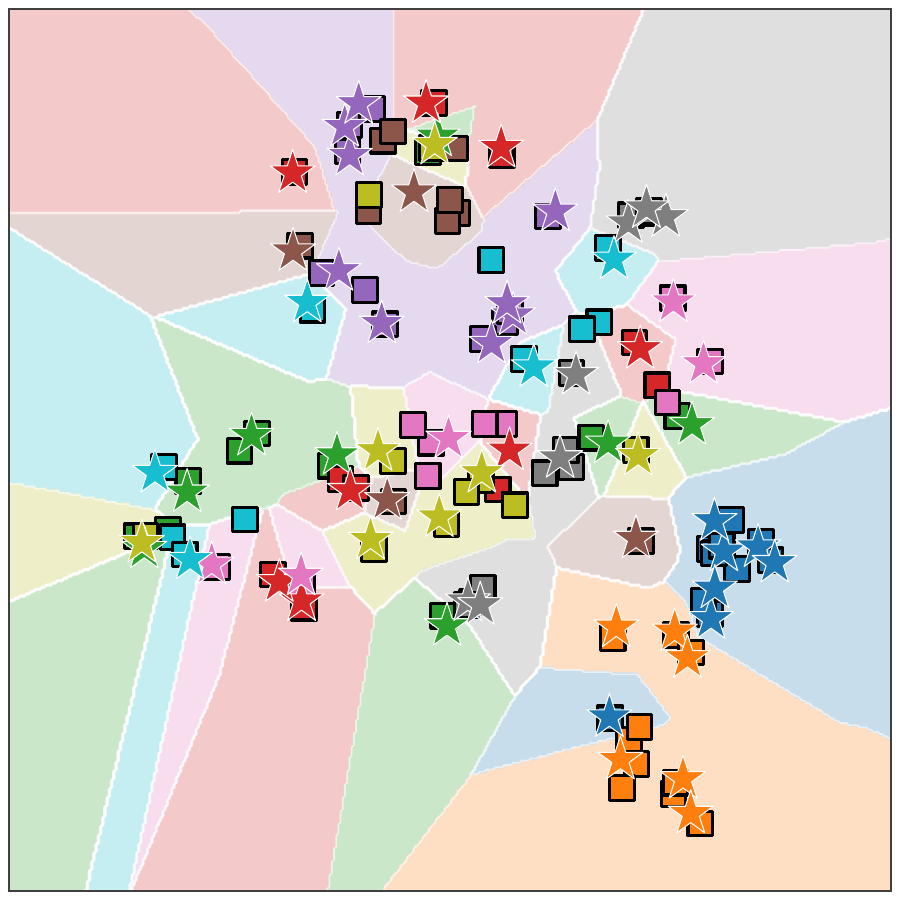}%
    }

    \vspace{0.5em}

    \subfigure[100]{%
        \includegraphics[width=0.18\textwidth]{images/prototypical-collapse/IMP_scallop_Phase2_NeSy_Padded_SupportSize100.pdf}%
    }
    \subfigure[125]{%
        \includegraphics[width=0.18\textwidth]{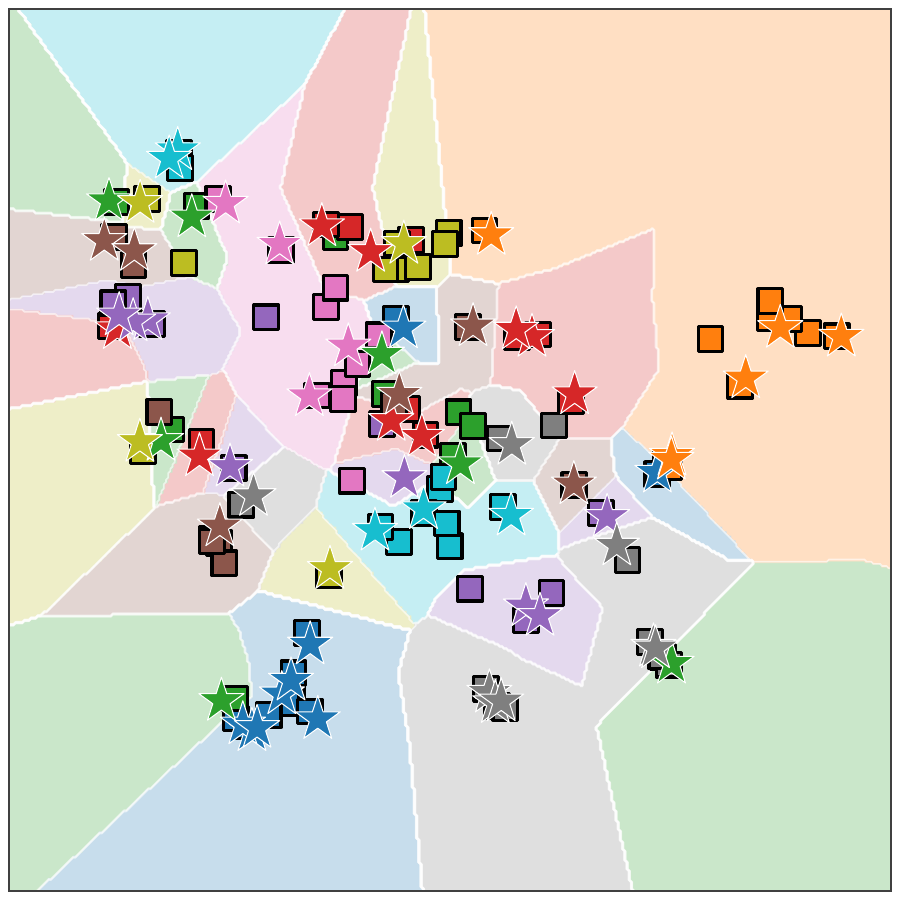}%
    }
    \subfigure[150]{%
        \includegraphics[width=0.18\textwidth]{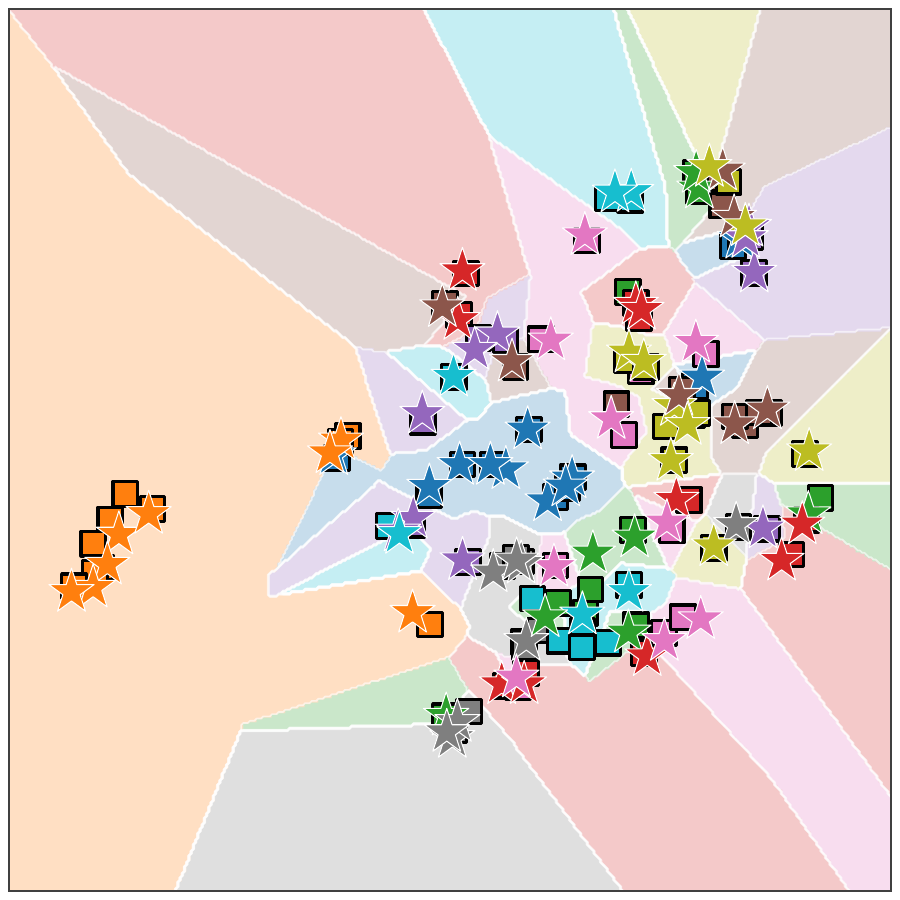}%
    }
    \subfigure[175]{%
        \includegraphics[width=0.18\textwidth]{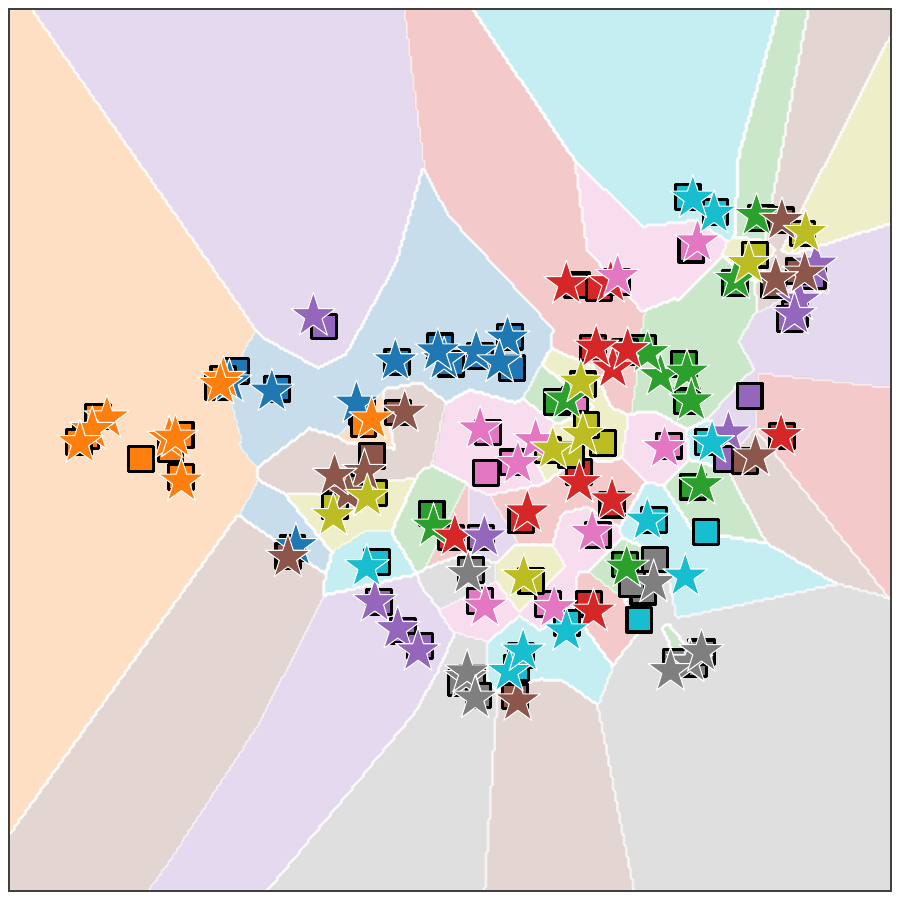}%
    }
    \subfigure[200]{%
        \includegraphics[width=0.18\textwidth]{images/prototypical-collapse/IMP_scallop_Phase2_NeSy_Padded_SupportSize200.pdf}%
    }

    \vspace{0.5em}

    \subfigure[500]{%
        \includegraphics[width=0.18\textwidth]{images/prototypical-collapse/IMP_scallop_Phase2_NeSy_Padded_SupportSize500.pdf}%
    }
    \caption{Prototypes and query assignments for increasing numbers of support datapoints per class.}
    \label{fig:collapse-all}
\end{figure}
Figure~\ref{fig:collapse-all} extends Figure~\ref{fig:rq3-collapse} to the full sweep of
$5, 10, 25, 50, 75, 100, 125, 150, 175, 200$ and $500$ supports per concept, while Figure~\ref{fig:omniglot-acc-no-prototypes-support-size} reports the corresponding concept accuracy and number of prototypes per concept for SL and Scallop with MOSAIC. We stress that the CRP concentration is fixed to $\upsilon = 0.1$ across the whole sweep: the number of prototypes is not tuned per setting, but is the response of the CRP to the data. Hence, what the figures show is the support set becoming large enough to \emph{expose} the modes (cf.\ Definition~\ref{def:mode-coverage}).
With $5$ and $10$ supports per concept, MOSAIC maintains about one prototype per concept and behaves as a mode-blind predictor, with Acc(C) below $60\%$. As the support grows, the number of prototypes increases monotonically, and so does Acc(C), from $\approx\!50\%$ with $5$ supports to $\approx\!80\%$ with $500$, with the only exception of $50$ supports, where Acc(C) drops by $\approx\!4$ points. Recall that the rotation augmentation defines new modes (Appendix~\ref{app:task-details}), which MOSAIC discovers as the support set exposes them. The transition from one collapsed region per concept to one region per mode is thus gradual in the support size. This is the expected, and in our view desirable, behaviour: complete mode coverage is an assumption on the \emph{data}, not on the model, and when it is violated MOSAIC has no evidence for the unobserved modes. Crucially, MOSAIC then degrades gracefully onto PNet, keeping a single component per concept rather than instantiating spurious prototypes. The same limit is reached from the model side in Appendix~\ref{app:rq5} by setting $\upsilon = 0$.

For \texttt{BDD-OIA}, Tables~\ref{tab:bddoia-ccnplus-s5}--\ref{tab:bddoia-dpl-s20} vary the support set size $S \in \{5, 10, 15, 20\}$, i.e., $\approx\!0.4\%$, $0.8\%$, $1.2\%$ and $1.6\%$ of the possible concept annotations. MOSAIC improves monotonically with $S$ on both concept metrics and with both reasoning layers. With CCN+, its Acc(C) grows from $72.90\%$ to $80.03\%$ and its F1(C) from $51.99\%$ to $56.95\%$, while the Acc(C) of PNet is non-monotone in $S$ ($72.52\%$, $71.65\%$, $75.08\%$ and $74.52\%$). With few annotations the two predictors are comparable, whereas at $S=20$ MOSAIC is ahead by $+5.51$ Acc(C) and $+5.47$ Acc(Y) points, with the highest F1(C) of the table. With DPL, MOSAIC grows from $71.80\%$ to $78.99\%$ Acc(C) and from $51.79\%$ to $56.32\%$ F1(C), ending $+3.94$ Acc(C) points above PNet. This is consistent with Corollary~\ref{cor:unidentifiability}: a single centroid averages over all the modes present in the support, so supports drawn from new modes can make it \emph{less} representative of each of them, whereas a mixture instantiates a new component instead.

\subsection{RQ.4: Can encoder capacity alone improve concept grounding?}\label{app:rq4}\label{rq:4}
Encoder capacity alone cannot resolve MEnt per se, as one prototype per concept still collapses its modes (Corollary~\ref{cor:unidentifiability}).
However, in this RQ we test whether in our minimally supervised regime greater backbone capacity can improve concept grounding, while still maintaining a single prototype.
To do so, we replace in PNet the four-convolutional stack from~\citet{proto-origin} with a ResNet encoder, and compare with MOSAIC still using the former,
in the same settings as the previous RQs.
\begin{table}[ht]
  \centering
  \caption{F1(C) comparison of CCN+ MOSAIC vs. ResNet-PNet over \texttt{Omniglot-EvenOdd} (10-alphabet split) and
  \texttt{BDD-OIA}.}
  \label{tab:rq3}
  \begin{tabular}{lcc}
  \toprule
  \multicolumn{1}{c}{\bf Model} & \multicolumn{1}{c}{\bf Omniglot} & \multicolumn{1}{c}{\bf BDD-OIA} \\ \midrule
  ResNet-PNet & $74.48 \msmall{\pm 0.83}$ & $37.12 \msmall{\pm 8.51}$ \\
   MOSAIC & $\textbf{77.40 \msmall{\pm 1.80}}$ & $\textbf{56.95 \msmall{\pm 1.48}}$ \\
   \bottomrule
  \end{tabular}
\end{table}
The results for CCN+ are shown in Table~\ref{tab:rq3} and for the other NeSy models in the remainder of this section.
On \texttt{Omniglot-EvenOdd}, ResNet12 improves F1(C) by ${\approx}10$ points over the standard backbone ($64.24\%\to74.48\%$), yet remains ${\approx}3$ points below MOSAIC. Conversely, on \texttt{BDD-OIA} it overfits the limited concepts annotations: F1(C) drops from $55.76\%$ to $37.12\%$.

The ResNet-PNet rows of Tables~\ref{tab:omniglot-dpl-10alpha}--\ref{tab:omniglot-ctsketch-allalpha}
and~\ref{tab:bddoia-ccnplus-s5}--\ref{tab:bddoia-dpl-s20} report the full encoder-capacity ablation, in which the mode-blind prototypes use a ResNet12 encoder, while MOSAIC retains the four-block convolutional extractor of~\citet{proto-origin} throughout.

On the 10-alphabet split of \texttt{Omniglot-EvenOdd}, the ResNet12 encoder improves the F1(C) of PNet by $+9.0$ to $+10.2$ points with SL, Scallop, CTSketch and CCN+, but only by $+3.4$ points with DPL (from $57.09\%$ to $60.52\%$), and it remains below MOSAIC with every reasoning layer: by $2.1$ to $3.6$ points on the former, and by $17.0$ points with DPL. On the 40-alphabet split, the concept grounding of ResNet-PNet depends even more strongly on the reasoning layer, with F1(C) ranging from $42.44\%$ with DPL to $63.38\%$ with SL, and a standard deviation of up to $5.37$ points with CCN+. Conversely, MOSAIC is consistent across all five reasoning layers, with F1(C) between $61.59\%$ and $62.22\%$ and a standard deviation of at most $0.86$ points. Hence, the benefit of capacity alone is unstable across reasoning layers, whereas mode-awareness delivers it consistently.

Moreover, capacity cannot change what is structurally non-identifiable. ResNet-PNet still maintains one prototype per concept, so $|\mathrm{im}(\hat\gamma_i)| \leq h_i = 10$ regardless of the encoder, and its MEnt-rate stays at the floor $1 - h_i/m_i$ of Corollary~\ref{cor:unidentifiability} on both splits ($97.14\%$ and $99.03\%$), with a mode purity of $\approx\!3\%$ and $\approx\!1\%$, resp. (Tables~\ref{tab:omniglot-ccn-10alpha-irs}--\ref{tab:omniglot-ctsketch-40alpha-irs}). In particular, on the 40-alphabet split its MEnt-rate is $99.03\%$ with every reasoning layer, against $11.08\%$--$12.80\%$ for MOSAIC, while it still predicts the correct concept on up to $64.46\%$ of its mode-entangled images. A larger encoder can tighten the embedding cloud of each concept, but it cannot make a single centroid represent several visually disjoint modes: whatever it gains in concept grounding comes with no gain in mode disentanglement, and the resulting mode entanglement is hidden from the standard metrics.

On \texttt{BDD-OIA}, greater capacity becomes harmful. With $S=20$, ResNet-PNet scores Acc(C) $50.62 \pm 6.08\%$ and F1(C) $39.58 \pm 4.74\%$ with DPL, and $47.15 \pm 11.65\%$ and $37.12 \pm 8.51\%$ with CCN+, against $75.05\%$ and $55.81\%$, resp.\ $74.52\%$ and $55.76\%$, for PNet, and $78.99\%$ and $56.32\%$, resp.\ $80.03\%$ and $56.95\%$, for MOSAIC. Notably, ResNet-PNet falls below even the unmitigated DPL on Acc(C) ($59.21\%$), and its Cls(C) rises from $0.00$ to $0.06$--$0.10$: capacity \emph{re-introduces} the concept collapse that prototypical inference had removed. With DPL, its Acc(Y) is also pinned at $\approx\!47.4\%$ for every support size.
Moreover, ResNet-PNet benefits little from additional annotations: with DPL its F1(C) only moves from $37.24\%$ to $39.58\%$ as $S$ grows from $5$ to $20$, and with CCN+ it is non-monotone in $S$, with standard deviations up to $8.51$ points. Over the same range, MOSAIC improves from $51.79\%$ to $56.32\%$ with DPL and from $51.99\%$ to $56.95\%$ with CCN+. With only $\approx\!1.63\%$ of the concept labels, the larger encoder overfits the support pool, while the mode-aware mixture on a smaller encoder makes better use of the same annotations.

\subsection{RQ.5: Can MOSAIC recover mode-blind prototypical predictors under complete mode coverage?}\label{app:rq5}

This additional ablation, not reported in the main text, tests whether MOSAIC reduces to the mode-blind PNet predictor of~\citet{r4rr} whenever a single prototype per concept is the correct choice. We consider two such cases: (i) the threshold $\lambda$ is arbitrarily large, so that no new mode is ever created, and (ii) the task features a single mode per concept.
To test (i), we train MOSAIC on \texttt{Omniglot-EvenOdd} with $\upsilon = 0$ in Eq.~\eqref{eq:lambda} and compare it with PNet.
To test (ii), we run MOSAIC and PNet on the RS benchmark \texttt{MNIST-EvenOdd}~\citep{rs-bench}, where each concept in $\{0,\cdots,9\}$ is realised by MNIST digits only, and pairs thereof are labelled with their sum. The results are reported in Tables~\ref{tab:omniglot-MOSAIC-alpha0-vs-pnet-sl-10alpha},
~\ref{tab:omniglot-MOSAIC-alpha0-vs-pnet-ccnplus-10alpha},~\ref{tab:mnist-MOSAIC-vs-pnet-sl} and~\ref{tab:mnist-MOSAIC-vs-pnet-scallop}: in both settings, MOSAIC recovers the mode-blind predictor.

Tables~\ref{tab:omniglot-MOSAIC-alpha0-vs-pnet-sl-10alpha} and~\ref{tab:omniglot-MOSAIC-alpha0-vs-pnet-ccnplus-10alpha} compare MOSAIC with $\upsilon = 0$ against PNet on \texttt{Omniglot-EvenOdd}. With SL, MOSAIC scores $69.13\%$ Acc(C) and $65.67\%$ F1(C), against $68.74\%$ and $65.17\%$ for PNet; with CCN+, $68.30\%$ and $64.74\%$, against $67.86\%$ and $64.24\%$. All four differences are at most $0.50$ points, i.e., smaller than the seed standard deviations of both models ($0.73$ to $1.07$ points). As expected, with $\upsilon = 0$ the CRP never opens a second component, the update of Algorithm~\ref{alg:mosaic-training} reduces to the mode-blind one, and MOSAIC matches PNet up to seed noise. Cls(C) remains $0.00$ throughout.

Tables~\ref{tab:mnist-MOSAIC-vs-pnet-sl} and~\ref{tab:mnist-MOSAIC-vs-pnet-scallop} test the complementary condition, with MOSAIC run at its default $\upsilon$ and hence free to create new modes. With SL, MOSAIC attains $97.64\%$ Acc(C) and $97.54\%$ F1(C), against $97.07\%$ and $96.87\%$ for PNet; with Scallop, $97.68\%$ and $97.56\%$, against $96.46\%$ and $96.22\%$. Thus, the CRP prior does not hurt on benchmarks where a single mode per concept is the correct choice. Interestingly, MOSAIC is also marginally above PNet on all four metrics with both layers, with Cls(C)$\,=0.00$ for both models, and it more than halves the seed standard deviation ($\pm 0.54$ against $\pm 1.31$ Acc(C) points with SL, $\pm 0.61$ against $\pm 1.54$ with Scallop): even when the mixture is redundant, it is the better-conditioned of the two estimators.

\texttt{MNIST-EvenOdd} also calibrates the discussion of F1(Y) in Appendix~\ref{app:rq1}. Although MOSAIC predicts $97.68\%$ of the concepts and $95.40\%$ of the sums correctly, i.e., nineteen sums in twenty, it records an F1(Y) of only $20.76\%$, i.e., $\approx\!4/19 \approx 21\%$, the fraction of sum values the restricted digit pairs of the benchmark actually realise.

Overall, this ablation shows that MOSAIC generalises the mode-blind predictor of~\citet{r4rr}: it matches PNet, up to seed noise, in both regimes in which a single prototype per concept is correct, and outperforms it by $11.25$ to $29.89$ F1(C) points on \texttt{Omniglot-EvenOdd} (Tables~\ref{tab:omniglot-dpl-10alpha}--\ref{tab:omniglot-ctsketch-allalpha}) when it is not. Mode-awareness is therefore not a choice the practitioner has to make in advance, but a property inferred from the data.

\begin{table}[htbp]
  \caption{\textbf{Omniglot-EvenOdd, MOSAIC (single-mode ablation, $\upsilon$=0) vs. PNet, SL, 10-alphabet split.} Comparison of MOSAIC with extreme $\lambda$ threshold at $\upsilon$=0 against the
  single-prototype PNet baseline, under Semantic Loss as the NeSy layer. Both models share a fixed annotation budget of 2 labeled images per character, corresponding to 2.16\% of the full Omniglot
  dataset (1,623 characters / 32,460 images).}
  \label{tab:omniglot-MOSAIC-alpha0-vs-pnet-sl-10alpha}
  \begin{center}
  \begin{tabular}{lccccc}
  \multicolumn{1}{c}{\bf Model} & \multicolumn{1}{c}{\bf Acc(C)\%$\uparrow$} & \multicolumn{1}{c}{\bf F1(C)\%$\uparrow$} & \multicolumn{1}{c}{\bf Acc(Y)\%$\uparrow$} & \multicolumn{1}{c}{\bf
  F1(Y)\%$\uparrow$} & \multicolumn{1}{c}{\bf Cls(C)$\downarrow$} \\ \hline \\
  MOSAIC ($\upsilon$=0) & \textbf{69.13 $\pm$ 0.74} & \textbf{65.67 $\pm$ 0.86} & \textbf{48.25 $\pm$ 0.97} & \textbf{9.61 $\pm$ 0.22} & \textbf{0.00 $\pm$ 0.00} \\
  PNet & 68.74 $\pm$ 0.73 & 65.17 $\pm$ 0.74 & 47.85 $\pm$ 0.98 & 9.47 $\pm$ 0.26 & \textbf{0.00 $\pm$ 0.00} \\
  \end{tabular}
  \end{center}
\end{table}

\begin{table}[htbp]
  \caption{\textbf{Omniglot-EvenOdd, MOSAIC (single-mode ablation, $\upsilon$=0) vs. PNet, CCN+, 10-alphabet split.} Comparison of MOSAIC with
  extreme $\lambda$ threshold at $\upsilon$=0 against the single-prototype PNet baseline, under CCN+ as the NeSy layer. Both models share a fixed annotation budget of 2 labeled images per
  character, corresponding to 2.16\% of the full Omniglot dataset (1,623 characters / 32,460 images).}
  \label{tab:omniglot-MOSAIC-alpha0-vs-pnet-ccnplus-10alpha}
  \begin{center}
  \begin{tabular}{lccccc}
  \multicolumn{1}{c}{\bf Model} & \multicolumn{1}{c}{\bf Acc(C)\%$\uparrow$} & \multicolumn{1}{c}{\bf F1(C)\%$\uparrow$} & \multicolumn{1}{c}{\bf Acc(Y)\%$\uparrow$} & \multicolumn{1}{c}{\bf
  F1(Y)\%$\uparrow$} & \multicolumn{1}{c}{\bf Cls(C)$\downarrow$} \\ \hline \\
  MOSAIC ($\upsilon$=0) & \textbf{68.30 $\pm$ 0.84} & \textbf{64.74 $\pm$ 0.95} & \textbf{47.26 $\pm$ 1.16} & \textbf{9.69 $\pm$ 0.39} & \textbf{0.00 $\pm$ 0.00} \\
  PNet & 67.86 $\pm$ 0.82 & 64.24 $\pm$ 1.07 & 46.69 $\pm$ 1.06 & 9.68 $\pm$ 0.19 & \textbf{0.00 $\pm$ 0.00} \\
  \end{tabular}
  \end{center}
\end{table}

\begin{table}[htbp]
    \caption{\textbf{MNIST-EvenOdd, MOSAIC vs. PNet, SL.} In-distribution comparison of MOSAIC against the single-prototype PNet baseline, under Semantic Loss as the NeSy layer. Models are trained with a fixed annotation budget of 2 labeled digit images per digit.}
    \label{tab:mnist-MOSAIC-vs-pnet-sl}
    \begin{center}
    \begin{tabular}{lccccc}
    \multicolumn{1}{c}{\bf Model} & \multicolumn{1}{c}{\bf Acc(C)\%$\uparrow$} & \multicolumn{1}{c}{\bf F1(C)\%$\uparrow$} & \multicolumn{1}{c}{\bf Acc(Y)\%$\uparrow$} & \multicolumn{1}{c}{\bf F1(Y)\%$\uparrow$} & \multicolumn{1}{c}{\bf Cls(C)$\downarrow$} \\ \hline \\
    MOSAIC & \textbf{97.64 $\pm$ 0.54} & \textbf{97.54 $\pm$ 0.58} & \textbf{95.30 $\pm$ 1.06} & \textbf{20.41 $\pm$ 2.08} & \textbf{0.00 $\pm$ 0.00} \\
    PNet & 97.07 $\pm$ 1.31 & 96.87 $\pm$ 1.53 & 94.20 $\pm$ 2.53 & 20.07 $\pm$ 1.99 & \textbf{0.00 $\pm$ 0.00} \\
    \end{tabular}
    \end{center}
\end{table}

\begin{table}[htbp]
    \caption{\textbf{MNIST-EvenOdd, MOSAIC vs. PNet, Scallop.} In-distribution comparison of MOSAIC against the single-prototype PNet baseline, under Scallop as the NeSy layer, both with the standard conv4 backbone. As in Omniglot, models are trained with a fixed annotation budget of 2 labeled digit images per digit.}
    \label{tab:mnist-MOSAIC-vs-pnet-scallop}
    \begin{center}
    \begin{tabular}{lccccc}
    \multicolumn{1}{c}{\bf Model} & \multicolumn{1}{c}{\bf Acc(C)\%$\uparrow$} & \multicolumn{1}{c}{\bf F1(C)\%$\uparrow$} & \multicolumn{1}{c}{\bf Acc(Y)\%$\uparrow$} & \multicolumn{1}{c}{\bf F1(Y)\%$\uparrow$} & \multicolumn{1}{c}{\bf Cls(C)$\downarrow$} \\ \hline \\
    MOSAIC & \textbf{97.68 $\pm$ 0.61} & \textbf{97.56 $\pm$ 0.68} & \textbf{95.40 $\pm$ 1.14} & \textbf{20.76 $\pm$ 1.50} & \textbf{0.00 $\pm$ 0.00} \\
    PNet & 96.46 $\pm$ 1.54 & 96.22 $\pm$ 1.81 & 93.08 $\pm$ 2.90 & 19.55 $\pm$ 1.46 & \textbf{0.00 $\pm$ 0.00} \\
    \end{tabular}
    \end{center}
\end{table}

\end{document}